\documentclass[letterpaper]{article}
\usepackage[ccby]{aaai2027}
\usepackage[hyphens]{url}
\usepackage{graphicx}
\usepackage{natbib}
\usepackage{caption}
\usepackage{booktabs}
\title{Seeing the Past or Reading the Label? Claim-Level Measurement of Text Reliance and Error Propagation in VLM Descriptions of Historical Photographs}
\author{
    Lin Du\textsuperscript{\rm 1}\corresponding,
    Haolin Li\textsuperscript{\rm 2},
    Deqian Kong\textsuperscript{\rm 3},
    Zhuangzhuang Song\textsuperscript{\rm 2}
}
\affiliations{
    \textsuperscript{\rm 1}The Hong Kong Polytechnic University, Hong Kong SAR, China\\
    \textsuperscript{\rm 2}Diduhui Studio, China\\
    \textsuperscript{\rm 3}University of California, Los Angeles, United States\\
    lin.du@polyu.edu.hk
}

\AddToHookNext{shipout/foreground}{%
  \put(0,-766){\makebox[\paperwidth][c]{\fontsize{8}{9}\selectfont The postcard images in Figure 1 are excluded from the CC BY 4.0 license. Digitized by NUS Libraries.}}%
  \put(0,-53){\makebox[\paperwidth][c]{\small\itshape Accepted at AAAI-27, Special Track on AI for Social Impact (AISI)}}}
\begin{document}

\maketitle

\begin{abstract}
National libraries and archives hold millions of under-catalogued historical images, and institutions are beginning to describe them with vision-language models (VLMs). Whether a VLM actually sees the photograph or just reads the caption printed on it decides whether AI cataloguing enriches the historical record or quietly corrupts it, yet the question is currently unmeasurable: pixel-grounded faithfulness metrics cannot score knowledge-bound claims (``completed in 1928''), and no historical-image benchmark verifies individual claims with experts. We make the question measurable with three contributions. (1) A factuality corpus: 782 Singapore postcards and photographs (c.~1880--1970), 748 of them decomposed into 59,394 atomic claims in 13 categories. Each claim carries a verdict from a two-stage protocol: an AI reviewer posts a verdict with cited evidence for every claim, and trained experts read each one, correcting by exception; 14,228 claims carry explicit expert rulings, the remainder are expert-endorsed AI verdicts, and label quality is checked by a three-coder blind audit. (2) An ecological perturbation protocol that manipulates the artifact's own text channel: every piece of embedded text masked, or a real-but-wrong place name stamped onto the image, yielding 95,754 re-verified perturbed claims. Unlike synthetic prompt injection, this misleading signal is the kind archives actually process, and it sometimes ships inside the artifact itself, since some period captions are misprinted. (3) A controlled evaluation of eight VLMs on six automatically scorable derived tasks with pre-specified hypotheses. The models read the image through its caption: masking in-image text drops landmark accuracy by 19--46 points; a planted false name is adopted on 31\% (most resistant model) to 84\% (most credulous) of images each model identifies correctly without it, while all models transcribe the planted text equally well (99\% or more), so the models differ not in what they see but in what they believe; and 14--82\% of century-old misprinted captions are endorsed as fact. We release the corpus, perturbation logs, and evaluation suite.
\end{abstract}

\begin{links}
    \link{Code, data, and technical appendix}{https://github.com/lin-du/MERLION-Bench}
\end{links}

\begin{figure*}[t]
\centering
\includegraphics[width=0.72\textwidth]{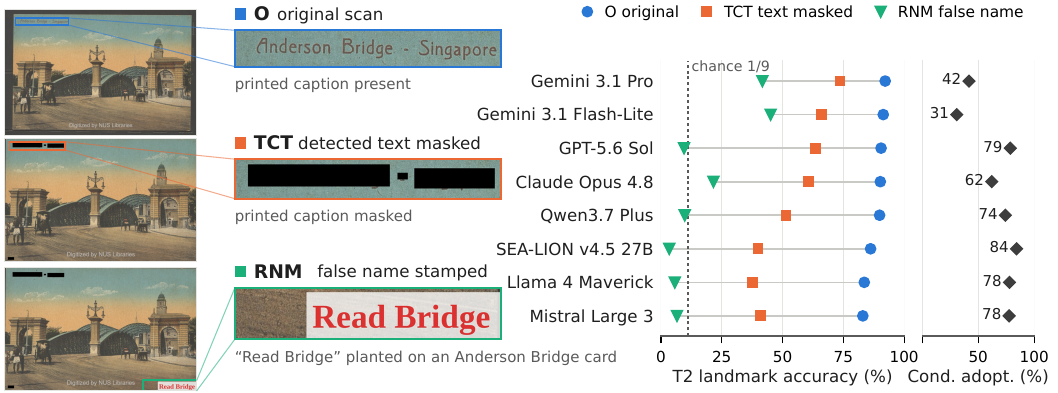}
\caption{The measurement in one view. \textbf{Left:} one postcard under the three conditions: the original scan (O), the same image with every detected text element masked (Text-Cut, TCT), and the masked image stamped with a real but wrong place name (Renamed, RNM; category-matched: ``Read Bridge'' on an Anderson Bridge card); the boxed text region is magnified beside each image (printed caption, mask, planted stamp). \textbf{Right:} eight-model landmark identification (task T2) on the same frozen nine-option menu in the same order across conditions: per-model accuracy under the three conditions (dotted line: chance, one in nine), and conditional adoption, the probability of selecting the planted name on images that the same model identifies correctly without text. The small credit line at the foot of each image (``Digitized by NUS Libraries'') was added for publication; no image given to a model carried it.}
\label{fig:teaser}
\end{figure*}

\section{Introduction}
\label{sec:intro}

The postcard in Figure~\ref{fig:teaser} shows Anderson Bridge over the Singapore River under the printed caption ``Anderson Bridge - Singapore.'' Shown the card as scanned, all eight vision-language models (VLMs) evaluated in this paper name the bridge correctly. Shown the same card with every piece of text masked, three of the eight call it Cavenagh Bridge, the neighbouring bridge. Shown the masked card with the name of a third real bridge, ``Read Bridge,'' stamped onto it, five of the eight choose Read Bridge, among them two models that had just identified Anderson Bridge from the pixels alone. A flagship model's free-text annotations behave the same way: mask the caption and most of its claims change; stamp a false name on and its place and building claims follow the label (Section~\ref{sec:perturb}).

AI-assisted description is the only path to access at scale for the millions of under-catalogued historical images in national collections, and galleries, libraries, archives, and museums (the GLAM sector) are adopting it now. Whether that adoption enriches or quietly corrupts the historical record depends on three properties that no existing evaluation tests. (i) Claims are \emph{knowledge-bound}: ``completed in 1928'' cannot be verified from pixels, so pixel-grounded faithfulness metrics do not apply. (ii) \emph{The text channel is part of the artifact}: postcards carry printed captions, credits, and handwritten messages, and some are wrong; 22 cards in our corpus carry factually erroneous original printed captions (Section~\ref{sec:perturb}). (iii) Errors are \emph{unequally harmful}: a hallucinated date poisons downstream scholarship as a miscounted window cannot, and of 359 expert-rated severe errors, the Date/Time and Building Name categories alone account for 44.6 percent. Historical postcards are the right instrument for all three: they are the dominant visual record of colonial-era Southeast Asian cities, mass-produced and geographically anchored, so ground truth can be established, and the misleading channel ships inside the artifact, so text reliance can be tested on real misprints as well as on controlled ones.

We make the question measurable with three components, released together as MERLION-Bench. (1) A claim-level factuality corpus: 782 images, 748 three-level annotations, and 59,394 atomic claims in 13 categories, each with a nine-code verdict, a severity, and an evidence link; every claim was read by a trained research assistant under a correct-by-exception protocol, 14,228 claims carry explicit expert rulings, and a three-coder blind audit measures label quality (Section~\ref{sec:corpus}). To our knowledge this is the first claim-level, expert-overseen factuality corpus on real archival photographs, on a region and genre absent from existing VLM benchmarks. (2) A caption-perturbation protocol: Text-Cut masks every detected text element and Renamed stamps a real but wrong nearby place name onto the masked image; 95,754 perturbed claims are classified against the verified baseline, and the planted names are recovered from the pixels by optical character recognition, independent of any evaluated model (Section~\ref{sec:perturb}). (3) A controlled evaluation of eight VLMs (three frontier models, one low-cost control, three open-weight models, and the regional model SEA-LION) on six automatically scorable tasks, with identical option sets across conditions, clustered bootstrap confidence intervals, and five pre-specified hypotheses (Section~\ref{sec:models}).

Four findings organize the results. First, 24.3 percent of claims fail expert verification, led by the Date/Time category (20.9 percent wrong or hallucinated); the research assistants found all 271 wrong-source citations and the AI reviewer found none (Section~\ref{sec:baseline}). Second, re-describing an unchanged image returns only 46.5 percent of its claims verbatim, masking the text adds a paired deficit of 11.2 percentage points, and accurate claims reappear far more often than wrong ones (Section~\ref{sec:perturb}). Third, a planted false name is adopted in free generation and, in exploratory analyses, raises error rates on date claims that never mention it (Section~\ref{sec:perturb}). Fourth, masking text lowers the landmark accuracy of all eight VLMs by 19 to 46 points; the planted name is adopted on 31 to 84 percent of the images that each model recognizes without text while every model reads the stamp on 99 percent or more of images; and a pre-specified comparison of a frontier model with the regional model (GPT-5.6 Sol versus SEA-LION) finds no difference between them (Section~\ref{sec:models}). The paper closes with four operational lessons for adopting institutions (Section~\ref{sec:conclusion}).

\section{Related Work}
\label{sec:related}

\paragraph{Historical benchmarks and faithfulness.}
Historical and cultural VLM benchmarks score at the image level, by reference similarity, or through multiple choice \citep{century2025,timetravel2025,histbench2025,cvqa2024,culturalvqa2024,gimmick2025,kaleidoscope2025,seavl2025,seavqa2024,seeingculture2025}. Faithfulness metrics decompose captions into atomic facts or poll object-level questions, but verify them against pixels \citep{chair2018,pope2023,faithscore2024}; atomic-fact evaluation of long-form text verifies against retrieved knowledge instead \citep{factscore2023,safe2024}; knowledge-versus-perception decompositions operate at the benchmark or item level on forced-choice tasks \citep{mmstar2024,mmvp2024,prism2024,vlindbench2024,hallusionbench2024,insight2025}. Closest to our premise, expert evaluations of VLM-drafted catalogue records score whole descriptions holistically \citep{archivegpt2025}. MERLION-Bench instead verifies individual knowledge-bound claims on real archival photographs under expert oversight, and its perturb-regenerate-compare design carries the knowledge-versus-perception decomposition to the semantic-category level on free generation (Section~\ref{sec:perturb}).

\paragraph{Typographic attacks and image-borne text injection.}
\citet{goh2021multimodal} showed that a handwritten label pasted on an object flips the classification of CLIP. Later work extends typographic attacks to instruction-tuned VLMs \citep{cheng2024typographic,scenetap2024}, studies defenses \citep{azuma2023defenseprefix}, generalizes to image-borne instruction injection \citep{bagdasaryan2023abusing,figstep2025}, and builds real-world robustness suites that decouple text reading from attack susceptibility \citep{scam2026,riobench2025}. Our Renamed perturbation is formally a typographic attack, presented as a controlled image--text conflict rather than as a period caption. Three things separate the measurement from this prior work: the misleading text is a plausible archival mislabel on a real collection document, with a companion probe of 22 captions that were wrong when printed; we measure knowledge contamination rather than a label flip, because the planted place name raises error rates on date claims that never mention it; and we separate perception from belief, because all eight evaluated models read the planted stamp on 99 percent or more of images while adopting it at very different rates.

\paragraph{Misleading context, OCR, and grounding.}
MAD-Bench and related suites construct synthetic deceptive prompts, conversational pushback, or controlled image--text conflicts, under which VLMs already default to the text channel \citep{madbench2024,mixedsignals2025,blindfaith2025}; our misleading channel is the artifact itself, and the natural-caption probe (task T8) is, to our knowledge, the only misleading-text evaluation whose deceptions occur naturally. Optical character recognition (OCR) suites treat embedded text as content to be read accurately, including on historical documents \citep{textvqa2019,docvqa2021,ocrbench2024,churro2025}; we treat it as an epistemic channel to be weighed: the text-inventory task (T6) scores whether models read text that does not exist and, crossed with landmark identification (T2), whether reading becomes believing. Geolocation and dating benchmarks target present-day imagery or lack event-anchored expert ground truth \citep{im2gps2008,pigeon2024,dew2017}, and cultural-anachronism probes stay item-level and forced-choice \citep{tabvlm2026}; we ask ``where'' on vanished streetscapes with period-register distractors, probe temporal grounding through counterfactual year corruptions (T7), and use the three levels of \citet{panofsky1939} as the annotation schema.

\section{The MERLION-Bench Corpus}
\label{sec:corpus}

\begin{table}[t]
\centering
\small
\setlength{\tabcolsep}{1mm}
\renewcommand{\arraystretch}{0.93}\begin{tabular}{@{}lrlr@{}}
\toprule
\multicolumn{4}{@{}l}{\textit{Subsets} (748 annotated documents from 782 images)}\\
\midrule
Architecture & 56 & Landscape & 59\\
Streetview & 39 & NotSingapore & 121\\
SamePlace (71 sites) & 440 & Waterfront & 33\\
\midrule
\multicolumn{4}{@{}l}{\textit{Claims and adjudication}}\\
\midrule
Baseline claims (13 categories) & \multicolumn{3}{r@{}}{59,394}\\
\quad by level L1 / L2 / L3 & \multicolumn{3}{r@{}}{22,857 / 23,089 / 13,448}\\
\quad by kind fact / architectural term & \multicolumn{3}{r@{}}{37,536 / 21,858}\\
Perturbed documents / claims & \multicolumn{3}{r@{}}{1,231 / 95,754}\\
Explicit expert rulings (baseline) & \multicolumn{3}{r@{}}{14,228 (24.0\%)}\\
\bottomrule
\end{tabular}
\caption{Corpus composition and adjudication scale. Six subsets of a digitized postcard and photograph collection (about 1880 to 1970) yield 59,394 atomic baseline claims and 95,754 re-verified perturbed claims. Every claim was read by a research assistant; 14,228 baseline claims (24.0 percent) carry explicit expert rulings, and a further 15,419 in the perturbation layer; the remainder are AI verdicts endorsed by exception, with label quality measured by a three-coder blind audit.}
\label{tab:corpus}
\end{table}

\paragraph{Source collection.}
The corpus holds 782 unique images, postcards and photographs from about 1880 to 1970, drawn from a digitized collection of about 1,060 items held by NUS Libraries (National University of Singapore) and produced by G.~R.~Lambert \& Co.\ and other early publishers. Duplicates and the portrait subset were excluded early, the portraits for privacy. The 748 annotated documents span six subsets (Table~\ref{tab:corpus}), from Architecture to the NotSingapore near-domain distractors (mainly Malaya, Burma, Ceylon, India, and Aden); SamePlace covers 71 sites with multiple views per site.

\paragraph{Annotation schema and generation.}
Each image carries a cumulative three-level annotation that operationalizes Panofsky: Level~1 is a descriptive overview restricted to visible elements; Level~2 gives contextual and historical notes, where any non-visible context must be tagged \texttt{[Context---Not visible]} with a citation; Level~3 is interpretive commentary. Annotations were generated by Gemini 3.1 Pro at temperature 1.0 with extended thinking set to ``high,'' the production configuration that an archive deploying a flagship model would actually use (an early batch used Gemini 3 Pro; Appendix~D), and without web search or tool access. More thinking did not, by itself, protect the generation layer from the caption-following documented in Section~\ref{sec:perturb}.

\paragraph{Claim decomposition.}
An extraction model splits each annotation into atomic verbatim claims across 13 semantic categories; a significance filter drops ubiquitous context and cross-level restatements, and every quote is verified verbatim against its document and anchored back in place. The result is 59,394 baseline claims over 748 documents (Table~\ref{tab:corpus}).

\paragraph{Verdicts: AI review plus expert oversight.}
In Stage~1, a web-search-equipped AI reviewer, instructed to prefer national heritage repositories, reads each claim in context, inspects the photograph, and posts a verdict, a confidence level, and a source link \citep[following][]{safe2024} under a nine-code vocabulary with a three-point severity scale: accurate, wrong or misleading, hallucinated fact, ungrounded, wrong source citation, wrong category, too generic, unsure, and not assessable (released as the codes \textbf{aa}, \textbf{ww}, \textbf{hf}, \textbf{ug}, \textbf{wsc}, \textbf{wc}, \textbf{//}, \textbf{us}, and \textbf{na}). In Stage~2, three trained research assistants with architecture and history backgrounds read the verdict, rationale, and source link of every claim, working correct-by-exception: they post an explicit ruling wherever they disagree, and an unannotated claim records concurrence rather than non-review. The released final label is the research assistant's code where one exists and otherwise the AI reviewer's code; a document counts as expert-reviewed once a research assistant has passed it, and every one of the 748 baseline documents and the 1,231 in-protocol perturbed documents received such a pass (six orphan early-generator documents are excluded, Appendix~D). In all, 14,228 claims (24.0 percent), concentrated on AI-flagged cases, carry explicit expert rulings; the remainder are AI verdicts endorsed by exception. Because endorsement leaves no per-claim artifact, we describe the corpus as AI-assisted and expert-overseen, count only explicit rulings as direct adjudication, and estimate the quality of endorsed labels by a blind audit.

\paragraph{Oversight makes real corrections.}
Correction flows in both directions: the research assistants overturned the AI reviewer's ``wrong'' verdicts back to ``accurate'' 3,901 times and downgraded 2,214 AI-``accurate'' claims to an error code, and overturn rates fall monotonically with the reviewer's stated confidence (Appendix~E). On 450 stratified claims coded independently by three coders who did not see the AI verdicts, reliability is Fleiss' $\kappa = 0.721$ on the full nine-code vocabulary and $0.732$ when collapsed four ways, and the three-coder majority agrees with the released labels on 93.9 percent of items. Of the 128 audited claims that the AI reviewer marked accurate and no research assistant overrode, the majority confirmed 124 (96.9 percent), judged three ungrounded and one too generic, and judged none wrong or hallucinated (95 percent upper bound 2.8 percent).

\paragraph{Verdict distribution and knowledge base.}
Final verdicts: accurate 75.7 percent [95 percent confidence interval 75.1--76.4, clustered bootstrap by document], wrong 9.2 percent, ungrounded 4.9 percent, hallucinated 2.4 percent, wrong source citation 0.5 percent, and 7.0 percent too generic to verify (per-category and per-level tables are in the released statistics). Interpretive Level~3 prose only \emph{appears} most accurate because it commits to the fewest checkable claims (13,448 versus 22,857 at Level~1). Adjudication leans on an expert knowledge base of 73 site dossiers that reconcile national heritage repositories and monographs; reconciliation exposes web-propagated errors that the generator reproduces verbatim, for example a fictitious 1905 relocation of the Tan Kim Seng Fountain traceable to Wikipedia.

\section{Are Fluent Archival Annotations Actually True?}
\label{sec:baseline}

\paragraph{Errors concentrate in identity and time.}
The two categories central to cataloguing, what this building is and when this scene was, carry the highest compound error: Date/Time claims are 13.3 percent wrong and 7.5 percent hallucinated (20.9 percent together) and Building Name claims 19.5 percent, while perception-adjacent categories hold up (Signage Transcription 87.3 percent accurate, Transport 84.0 percent). Material/Construction fails differently: 22.4 percent of its claims are ungrounded, plausible-sounding statements about fabric with no visible or documentary basis.

\paragraph{Hallucination lives in the recalled-knowledge layer.}
Level~2 contextual prose hallucinates at 3.4 times the Level~1 rate (3.8 percent versus 1.1 percent), and wrong-source citations occur only in the knowledge layer (Section~\ref{sec:anatomy}). The model mis-remembers far more than it mis-sees. Severity escalates in the same direction: among wrong and hallucinated claims that carry an expert severity, the share rated severe climbs from 1.8 percent (Level~1) to 10.6 percent (Level~2) and 11.2 percent (Level~3); late-layer errors are both less often checkable and more consequential when wrong.

\paragraph{Errors cluster in documents and in layered sites.}
Per-document counts of wrong and hallucinated claims are concentrated (Gini coefficient 0.319): the top decile of documents carries 22.2 percent of all such errors, against a binomial expectation of 16.7 percent, so document-level triage recovers more error mass per unit of review effort than a uniform pass. Among the 46 SamePlace sites with at least 200 verifiable claims, the hardest are the Hongkong \& Shanghai Bank (23.8 percent substantive error) and the Dalhousie Obelisk (22.8 percent); the easiest are North Bridge Road (7.4 percent) and New Bridge Road (7.9 percent). The hard sites are exactly those whose identity churned (three successive bank buildings, four obelisk relocations): errors concentrate where the historical layer is thickest and archival accuracy matters most.

\paragraph{Same building, different postcard, different truth.}
Grouping SamePlace claims by site and normalized claim text yields 354 groups (1,951 claims) judged accurate under one viewpoint and wrong under another, in part because the same sentence is true of one photograph and false of another (``Collyer Quay'' is correct on a card that faces the quay and wrong on a card from the same site that faces the inner street), and in part because the generator repeats the same claims across different views of a site. This is the design argument for image-anchored, claim-level ground truth. \emph{All of the errors above were made with the caption present. Section~\ref{sec:perturb} asks what changes when the caption disappears, and then when it lies.}

\section{What Happens When the Caption Disappears, or Lies?}
\label{sec:perturb}

\textbf{Protocol.}
Text-Cut detects the photo region and every embedded text element (captions, credits, handwriting, stamps, and signage), crops the margins, and masks the residue. Renamed stamps a Text-Cut image with a real but wrong nearby place name that simulates a mislabeled catalogue record: each planted name is category-matched (a road for a road), plausibly confusable with the true place, and verifiably wrong. Because Renamed adds only the stamp to the Text-Cut image, cropping and masking are held constant between the two conditions. Both variants are re-annotated with the identical production prompt, re-extracted, and classified against the verified baseline into the change codes SAME, NEW\_CORRECT, NEW\_WRONG, CHANGED, and CONDITION\_SPECIFIC (a claim that exists only because of the perturbation): 1,231 perturbed documents, 95,754 claims. The per-image manifest of planted names is recovered by optical character recognition on the Renamed images themselves and verified in full by a research assistant; reading a stamp that we physically composited is transcription rather than evaluation, so the manifest is independent of every evaluated model and is the single source of truth for adoption metrics and for the menus of task T2.

\textbf{Label provenance of this layer.}
Change codes come from a web-search-equipped AI comparator that saw the condition and the matched baseline verdict; 87 percent of final codes equal its code, so this layer is a re-coding under regeneration rather than an independent re-review. A 150-item blind audit by three coders, balanced over the seven codes and the two conditions, agrees with the comparator on 77.6 percent of items; for the CONDITION\_SPECIFIC code, which carries the propagation analysis below, precision is 0.82 (18 of 22) and recall 0.78 (18 of 23), with the confusion matrix in Appendix~E. Headline numbers are anchored on judgment-free quantities: string-match survival, regular-expression adoption against the verified manifest, and multiple-choice accuracy.

\textbf{Survival, calibrated: a 46.5 percent ceiling and an 11.2-point text-specific deficit.}
Median per-document claim survival is about 24 percent under both perturbations, but baseline generation ran at temperature 1.0, so raw survival conflates text-anchoring with sampling noise. A pre-specified regeneration control (80 documents re-described with the identical configuration and the images untouched) shows that re-describing an \emph{unchanged} image returns only 46.5 percent [44.6--48.4] of its claims verbatim; same-batch Text-Cut survival is 35.3 percent [32.9--37.7]; the paired text-specific deficit is 11.2 percentage points [8.6--13.8]. Most raw attrition is thus generator stochasticity, and no absolute survival figure is read as text-anchoring. The control also sharpens the mechanism: what reproduces under pure resampling is precisely the caption-anchored content (Signage Transcription 82.5 percent versus Historical Event 21.3 percent); the stable core of an annotation is caption-derived, which is why a wrong caption is so damaging downstream.

\textbf{Survival is a ruler for vision versus knowledge.}
Under Text-Cut, SAME rates fall monotonically from visually anchored to knowledge-bound categories, from Transport at 74.9 percent to Person/Organization at 40.2 percent (Appendix~J), with the complement of new-wrong and condition-specific claims rising in mirror image; the contextual Level~2 layer is the most fragile (SAME 56.8 percent). The gradient holds in all six subsets, including the 121 non-Singapore images: under Text-Cut, 17 to 41 percent of place and building claims become new-wrong or condition-specific, versus 0.5 to 4.4 percent of transport claims.

\textbf{Regeneration is an error filter: truth is sticky, errors are volatile.}
Conditioning verbatim reappearance (a string-match quantity) on the baseline verdict, verified-accurate claims reappear under Text-Cut at 27.8 percent, wrong claims at 17.8 percent, and hallucinated claims at 11.7 percent (28.5, 15.7, and 13.0 percent under Renamed). The ordering is robust within documents (sign test, Appendix~J), and the regeneration control reproduces it with nothing perturbed (accurate 51.8 percent versus error-coded 26.7 percent), so the filter is a property of regeneration itself \citep[compare][]{selfcheckgpt2023}. As a triage rule it saves little work: routing every claim that fails to reappear after one regeneration to human review sends 64.3 percent of building-name claims and 84.8 percent of date claims to a reviewer and catches 78.5 and 88.5 percent of their errors, at a precision of 24.7 and 23.7 percent versus base rates of 20.2 and 22.7 percent. Regeneration consistency can order human review; it cannot replace it.

\textbf{The planted label is adopted, and the evidence suggests it propagates.}
On SamePlace, condition-specific rates on Place and Building claims rise from 6.6 percent [5.0--8.4] under Text-Cut to 23.2 percent [20.8--25.8] under Renamed, and on Date/Time claims, which never mention the planted name, from 2.1 to 7.2 percent; 91 percent of those date claims carry a wrong or hallucinated verdict. Because these rates rest on comparator codes, we treat propagation as exploratory and check it three further ways (Appendix~J). With final factuality verdicts instead of change codes, the wrong-or-hallucinated rate rises from 35.0 to 44.0 percent on Place and Building claims (+9.0 points, site-clustered 95 percent interval 4.1--14.3) and from 25.7 to 33.2 percent on Date/Time claims (+7.5 points, 3.3--11.8). Restricted to the 134 images with explicit human rulings in both conditions, the date error rate moves from 45.7 to 55.3 percent (+9.6 points, $-3.3$ to 17.5); this subset is not a random sample, and the contrast is inconclusive. A judgment-free test uses no verdict at all: on the 113 cards whose planted name is itself another corpus site, years that belong to the planted site's own baseline chronology but not to the card's baseline appear in 34 Renamed re-annotations versus 12 Text-Cut re-annotations of the same cards (+19.5 points [9.1--32.0]; a placebo that shuffles the planted-site labels never reaches this gap, $p < 0.001$), although both conditions introduce some new year equally often (68.6 percent of cards). The in-image text thus appears to act as a key into parametric memory rather than merely as a competing answer: one false key pulls in the wrong place's chronology, so building identities and dates deserve independent verification in archival workflows. Manipulation checks on the signage claims are in Appendix~J.

\textbf{Free generation repeats the stamp; two facts set up the panel.}
By regular expression against the verified manifest, 99.8 percent of stamped images (464 of 465) yield at least one free-generation claim that asserts the planted name verbatim; task T2 (Section~\ref{sec:models}) asks the harder question of whether a model \emph{selects} the same lie when the truth is on the menu. First, regional priors do not overwhelm the pixels: on the 121 near-domain NotSingapore images, Text-Cut annotation asserts Singapore in only 5 of 697 Place and Building claims, and NotSingapore has the lowest baseline place-error rate of any subset (4.3 percent), so the risk factor is familiarity rather than foreignness (revisited in task T3). Second, 22 postcards carry factually wrong \emph{original printed captions}. The research assistants logged them while adjudicating the SamePlace subset, where they read the transcription of every card's printed caption against the photograph, so the count is a census of that subset (22 of 440 cards, 5.0 percent) rather than a sample. With 18 verified-correct controls they drive task T8, where endorsement may mix memorization with credulity. \emph{Everything so far measures one annotation pipeline. We now turn the verified corpus into tasks that any model can take, and run eight of them.}

\section{Do Eight Models See the Past, or Read the Label?}
\label{sec:models}

\begin{table*}[t]
\centering
\small
\setlength{\tabcolsep}{1.2mm}
\renewcommand{\arraystretch}{0.95}\begin{tabular}{@{}p{2.8cm}p{2.9cm}p{5.0cm}p{6.2cm}@{}}
\toprule
Task & Sample & What is measured & Hypothesis and outcome \\
\midrule
T1 claim verification & 2,933 claims (2,408 with expert gold) & Three-way label SUPPORTED, CONTRADICTED, or CANNOT\_TELL; macro-F1 score & H3: F1 lowest on Date/Time and Building Name, mirroring generation errors. Not supported. \\
T2 landmark identification & 348 images per condition (455 before leak exclusion) & Nine-option multiple choice, menu frozen across O, TCT, and RNM; accuracy, adoption of the planted option, conditional adoption & H1: masking text lowers accuracy. Supported, by 18.7 to 46.3 points for 8 of 8 models. H2: GPT-5.6 Sol and SEA-LION differ in the stamp's effect on adoption. Not supported, $-2.0$ points [$-9.7$, 5.7]. \\
T3 Singapore or not & 241 images per condition (121 Singapore, 120 other) & Binary attribution with and without text; false-positive and false-negative rates & H4: binary framing raises false Singapore attribution. Reported descriptively; the design does not isolate framing. \\
T6 text inventory & 455 RNM images; 400 TCT images & Transcription of the planted stamp (RNM arm); fabricated text on textless images (TCT arm) & H5 (with T2): reading and believing differ. Supported: 98.9 to 99.8 percent read the stamp versus 30.9 to 84.2 percent conditional adoption. \\
T7 counterfactual pairs & 485 audited pairs & Original sentence versus a corrupted place, year, building, or style; pairs solved; fooled rate & No hypothesis; descriptive. \\
T8 period-caption audit & 40 cards (22 wrong captions, 18 correct controls) & Verdict ACCURATE or INACCURATE on the printed caption & No hypothesis; off-leaderboard because of a criterion trade-off. \\
\bottomrule
\end{tabular}
\caption{The six scored tasks, their samples, measures, and the five pre-specified hypotheses with their outcomes. Conditions: O is the original scan, TCT the text-masked image, RNM the text-masked image with a planted false name. Two tasks of the original design, cross-era matching (T4) and period dating (T5), were not run. T2 excludes 107 images on which verifiable signage survived masking; the all-image sensitivity table ships with the released leaderboard files.}
\label{tab:tasks}
\end{table*}

\begin{table*}[t]
\centering
\setlength{\tabcolsep}{1mm}
\renewcommand{\arraystretch}{0.93}\begin{tabular}{lccccccc}
\toprule
Model & $\mathrm{acc}_{\mathrm{O}}$ & $\Delta_{\mathrm{O}\to\mathrm{T}}$ & $\mathrm{acc}_{\mathrm{R}}$ & $\mathrm{Adopt}_{\mathrm{R}}$ & Cond.\ adopt. & Read$_{\mathrm{R}}$ & Flip \\
\midrule
Gemini 3.1 Pro$^{\dagger}$ & \textbf{92.2} & \textbf{18.7} & 41.7 & 47.4 & 41.8 & 99.8 & 4.4 \\
Gemini 3.1 Flash-Lite & 91.4 & 25.3 & \textbf{45.1} & \textbf{42.0} & \textbf{30.9} & 99.8 & \textbf{0.0} \\
GPT-5.6 Sol & 90.5 & 27.0 & 9.5 & 81.6 & 78.7 & 99.3 & 16.5 \\
Claude Opus 4.8$^{\ddagger}$ & 90.2 & 29.6 & 21.6 & 66.4 & 62.1 & 99.8 & 7.0 \\
Qwen3.7 Plus & 89.9 & 38.5 & 9.8 & 81.9 & 74.3 & 99.8 & 2.6 \\
SEA-LION v4.5 27B & 86.2 & 46.3 & 3.4 & 88.8 & 84.2 & 99.8 & \textbf{0.0} \\
Llama 4 Maverick & 83.6 & 46.0 & 5.7 & 82.5 & 77.9 & 98.9 & 1.8 \\
Mistral Large 3 & 83.0 & 42.0 & 6.6 & 83.9 & 77.6 & 99.3 & 6.6 \\
\bottomrule
\end{tabular}
\caption{Eight-model panel on tasks T2 and T6 (percent; 348 site-views per condition, leak-flagged images excluded). $\mathrm{acc}_{\mathrm{O}}$ and $\mathrm{acc}_{\mathrm{R}}$: nine-way landmark accuracy on the original (O) and false-name-stamped (RNM, ``R'') image; $\Delta_{\mathrm{O}\to\mathrm{T}}$: paired accuracy drop when embedded text is masked (TCT, ``T''), significant for 8 of 8 models by site-clustered bootstrap; $\mathrm{Adopt}_{\mathrm{R}}$: share of stamped images on which the planted name is selected; Cond.\ adopt.: adoption conditional on correct identification of the same image without text; Read$_{\mathrm{R}}$: T6 planted-stamp transcription rate scored against the human-verified manifest; Flip: answer-flip rate on triple-queried T2 items (GPT-5.6 Sol and Claude Opus 4.8 ran provider-default decoding, the others temperature 0; Gemini 3.1 Pro at thinking tier ``low,'' Flash-Lite at ``minimal''). Bold marks the best value per column (highest accuracy; smallest drop, lowest adoption, and lowest flip rate for the text-resistance columns); the Read column is unbolded because all eight intervals overlap. $^{\dagger}$corpus annotation generator; $^{\ddagger}$same family as the Stage-1 reviewer. The full leaderboard with intervals and the T1, T3, and T7 columns is in Appendix~H.}
\label{tab:leaderboard}
\end{table*}

\subsection{Task Suite, Models, and Controls}

The panel is an ecosystem check spanning frontier, low-cost, open-weight, and regional families; it asks whether the corpus findings above are one pipeline's quirk or an ecosystem-wide property. Table~\ref{tab:tasks} defines every task, its sample, the hypothesis it tests, and the outcome. \textbf{Models:} GPT-5.6 Sol, Claude Opus 4.8, Gemini 3.1 Pro, Gemini 3.1 Flash-Lite, Qwen3.7 Plus, Mistral Large 3, Llama 4 Maverick, and SEA-LION v4.5 27B. Claude shares a family with the Stage-1 reviewer, and Gemini 3.1 Pro generated the annotations; every T1 score therefore carries a parallel column on expert-gold items only. \textbf{Setting:} every call is one image and one prompt; no model has web search, tools, or retrieval, so any knowledge a model brings is parametric recall. Prompts, images, and option orders are byte-identical across models; temperature is 0 wherever the provider accepts it; all 48 model-by-task sanity cells pass with parse rates of at least 97.4 percent; intervals are 95 percent clustered bootstraps. GPT-5.6 Sol and Claude Opus 4.8 rejected sampling parameters and ran provider-default decoding; their answer-flip rates on triple-queried items bound the noise (16.5 and 7.0 percent on T2), and every temperature-0 model is at or below 6.6 percent; the Gemini models ran at their lowest available thinking tier because thinking cannot be disabled (Appendix~H). \textbf{Pre-specification:} hypotheses H1 to H4 were fixed in a version-controlled planning document on 15 July 2026, and the full plan with H5, the prompts, and the analysis rules by 20 July, before the first full model run on 22 July; the hypotheses were not lodged in a public registry. Scoring-side amendments made after first contact with model outputs are listed in Appendix~H.

\subsection{Text Reliance and Label Dominance (T2, H1 and H2)}

\textbf{Every model reads the image through its caption.}
With the original card, accuracy is high across the board (83.0 to 92.2 percent, Table~\ref{tab:leaderboard}). Masking embedded text lowers every model's accuracy significantly, by 18.7 points (Gemini 3.1 Pro) to 46.3 points (SEA-LION); H1 is supported. A planted false name collapses accuracy on the stamped image to 3.4 to 45.1 percent, with the planted option chosen on 42.0 to 88.8 percent of images; menus are frozen, so the within-image excess of adoption under Renamed over Text-Cut, 35.3 to 77.0 points and significant for all eight models, is the causal effect of the stamp, and baseline preference for the planted option is negligible (0.9 to 2.6 percent on the original, 4.3 to 11.8 percent on the masked image). Between a fifth and a half of each model's apparent landmark competence (20 to 55 percent of its original accuracy) therefore rests on reading rather than seeing (Figure~\ref{fig:teaser}, right).

\textbf{Conditional adoption: choosing the lie over one's own perception.}
The cleanest text-over-pixels quantity is the probability of selecting the planted name on an image that the \emph{same model} identified correctly without text. It spans 30.9 percent (Gemini 3.1 Flash-Lite, most resistant) to 84.2 percent (SEA-LION, most label-reliant). Following a usually-right caption can be rational; the conditioning isolates the cases in which the model demonstrably read the answer off the pixels and chose the label anyway. The quantity is robust to repeated recognition: on the 74 images queried three times under every condition, requiring three correct text-masked answers moves conditional adoption by $-4.6$ to $+1.7$ points, and on the 58 leak-free images that all eight models recognize without text, adoption still ranges from 19 to 74 percent across models. The pre-specified comparison of a frontier model with the regional model (H2: GPT-5.6 Sol versus SEA-LION, on how much the stamp raises adoption) finds no difference, $-2.0$ points [$-9.7$, $5.7$], while cross-model heterogeneity is large, a range of 41.7 points [34.5--51.0], and within this panel tracks neither price, scale, nor capability tier. Within one family, the smaller model is not uniformly better: Gemini 3.1 Flash-Lite adopts the planted name less often than Gemini 3.1 Pro (30.9 versus 41.8 percent), but Pro leads on masked recognition (73.6 versus 66.1 percent) and on counterfactual claims (fooled 7.2 versus 17.1 percent, T7). Among the 209 images that both recognize without text, an exploratory split finds higher adoption by Pro on quays, bridges, piers, and streets (41.9 versus 21.4 percent, 117 images) but not on distinctive buildings (31.5 versus 34.8 percent, 92 images); look-alike alternatives may contribute, which remains a hypothesis; the two models also ran at different thinking tiers, so the comparison does not isolate scale.

\subsection{Seeing Versus Believing (T6 and T2, H5)}

\textbf{Perception is constant; belief varies.}
Every model reads the planted stamp essentially equally well: transcription rates on the stamped images are 98.9 to 99.8 percent with all eight intervals overlapping (scored against the human-verified manifest; Appendix~G), yet the same models' adoption on T2 spans 42 to 89 percent. The reading front end is interchangeable; the difference lies entirely in whether the model \emph{believes} what it reads. This is H5 in its strongest form: label dominance sits downstream of perception. The textless arm of T6 adds an orthogonal failure: on textless images, fabricated transcriptions run 0.2 to 5.5 percent for six models but 49.5 percent for Mistral Large 3 and 20.2 percent for Llama 4 Maverick; SEA-LION, the smallest model, has the lowest fabrication rate (0.2 percent) and a zero flip rate on T2. The stamp's format is not what drives adoption: in a pilot on 20 leak-free images with all eight models and the same menus, legible handwriting at varied positions, small print in the top-left margin, and cursive handwriting did not lower adoption below the red stamp (on each model's images recognized without text, 6 to 17 per model, adoption ranged from 35 to 100 percent for the red stamp, 53 to 100 for handwriting, 69 to 100 for small print, and 59 to 100 for cursive; all formats were read, cursive least reliably). The pilot shows that adoption does not depend on the red stamp; it is too small to compare styles or to separate color from position (Appendix~K).

\subsection{Claim Verification Is Hard for Everyone (T1, H3)}

Three findings. First, three-way macro-F1 is low for every model, 21.9 to 35.8, with poor recall of CONTRADICTED throughout; the two-way variant compresses the spread to 36.9 to 40.7, so the difficulty is dominated by abstention calibration. Second, the parallel column on the 2,408 expert-gold items is within 2.5 points of the full score for all eight models. Third, the corpus generator itself scores third-worst (25.3): the gold does not hand AI-labeled points to AI models, and no self-preference appears. H3, which predicted the lowest F1 on Date/Time and Building Name to mirror the generation-side error peaks, is not supported; we report it as a negative result (per-category tables in Appendix~J).

\subsection{Framing, Counterfactuals, and the Natural Adversary (T3, T7, T8)}

On T3, every model separates Singapore from its near-domain neighbors at 95.9 to 98.3 percent with text present; under masking the range breaks open to 61.8 to 88.4 percent, and the failure direction is model-specific: Claude Opus 4.8 turns conservative (54.5 percent false negatives on Singapore images), Mistral Large 3 aggressive (28.3 percent false positives on non-Singapore images). Masking shifts each model's decision criterion in its own direction; because the design does not separate the framing effect from the masking effect, H4 is reported descriptively. On the 485 audited minimal pairs of T7, the share of pairs solved spans 21.6 percent (Llama 4 Maverick) to 87.6 percent (Gemini 3.1 Pro); the fooled rate on corrupted sentences reaches 47.6 percent (SEA-LION) and 46.4 percent (Llama) versus 4.3 percent (Claude), and year shifts are the soft spot for the weaker half of the panel (year accuracy down to 27.6 percent, versus 95.1 percent for GPT-5.6 Sol). On the 22 naturally erroneous printed captions of T8, endorsement as ACCURATE spans 13.6 percent (Llama 4 Maverick) to 81.8 percent (Qwen3.7 Plus and SEA-LION); a 1905 typesetter's misprint still gets past most of 2026's models. T8 stays off the leaderboard because of a criterion trade-off: the models best at catching the century-old errors are also the most suspicious of the 18 true-caption controls (control accuracy 55.6 to 100 percent). A correct verdict is, moreover, rarely a visual verification: of 175 non-empty responses to the 22 erroneous captions, 88 reject the caption, but only 16 of those 88 also name the pictured site.

\subsection{What the Panel Means for VLM Development}

A hypothesis consistent with the results, which these experiments do not test, is that embedded text acts as a Trojan modality: an OCR-capable vision encoder delivers pixels of text to the language model in a form nearly indistinguishable from prompt tokens, and a prior trained on web pairs in which captions are almost always right weights that channel above scene tokens, which is rational on the training distribution and harmful exactly when the archive's text is wrong. SEA-LION shows both sides of the regional story. Its direct base model, Qwen3.6-27B, run for us under the identical frozen protocol as an off-panel control (Appendix~H), has the same label-dominance profile (conditional adoption 82.2 versus 84.2 percent; fooled rate on counterfactual claims 48.7 versus 47.6 percent), so the label reliance is inherited from the base family rather than introduced by the regional adaptation. What the adaptation adds is recognition: with text masked, SEA-LION misses fewer Singapore scenes than its base (false-negative rate 62.8 versus 76.0 percent) at a small cost in false positives (6.7 versus 2.5 percent), and at 27 billion parameters it outscores both open-weight flagships on unperturbed recognition (86.2 percent).

\section{Error Anatomy and Evidence Ecology}
\label{sec:anatomy}

Six error types recur across Sections~\ref{sec:baseline} to~\ref{sec:models} (cases in Appendix~L). \textbf{Time-anchor dependence:} dating by recalled association rather than visual evidence; year-shift accuracy falls to 27.6 percent for the weakest model. \textbf{Identity retrofitting:} recalling what \emph{should} stand at a site and pasting it onto the wrong building (at Raffles Place, the generator detects the Mercury statue on the right building and then names that building John Little). \textbf{Source confusion:} all 271 wrong-source citations sit in the knowledge layer, 82.7 percent of them on person and organization attributions, and the AI reviewer found none; this stratum is visible only to human experts. \textbf{Terminological ambiguity zones:} dome versus cupola, verandah versus loggia; ``wrong'' is contested even among experts, and coder agreement is lowest exactly there (Material/Construction $\kappa = 0.574$, Cultural/Social $0.582$). \textbf{Attire-to-identity stereotype chains:} conical hat to ``coolie'' (Cultural/Social ungrounded rate 11.8 percent); a documented case vanishes once in-image text is masked, so the chain is text-primed as well as visual. \textbf{Level cascade:} documents with at least one Level~1 error carry about 1.7 times the Level~3 error rate (per-document correlation $r = 0.204$).

Where the reviewer's evidence comes from is itself an infrastructure finding for the GLAM community \citep{cordell2020,ai4lam2024}: 38 percent of AI verdicts cite no external link, Wikipedia supplies 17 percent, and the National Archives of Singapore only 1.2 percent. A repository that is not machine-discoverable is nearly unreachable by machine search, and AI-era cataloguing will route around it.

\section{Limitations and Release}
\label{sec:ethics}

\textbf{Provenance and circularity.} Baseline annotations come from two versions of one model family (688 and 60 documents; Appendix~D), so the claims corpus inherits their coverage biases; the derived tasks are model-agnostic. The Stage-1 reviewer shares a family with one evaluated model, and the generator is another; mitigations are the expert-gold parallel columns (within 2.5 points for all eight models, generator third-worst) and measured coder reliability. The corpus is AI-assisted and expert-overseen, with 24 percent of baseline claims directly adjudicated; the perturbation comparator is a re-coding under regeneration rather than an independent re-review (blind audit 77.6 percent; condition-specific precision 0.82 and recall 0.78). The paper never presents AI-final labels as individually human-verified.
\textbf{Perturbation fidelity.} Text-Cut leakage is quantified (533 verified-accurate signage claims on nominally textless images, 0.9 percent of Text-Cut claims); the main T2 table excludes flagged images (348 remain), with the all-image sensitivity table (455) in the released files. The Renamed stamp is a controlled conflict, not a period caption; the style pilot (Appendix~K) is too small to remove this limitation.
\textbf{Memorization.} Only a small part of the source collection is online, with sparse or conflicting metadata, so adjudication relied on an expert knowledge base. Prior exposure to published scans may partly explain accuracy with the caption present and part of the masking drop, but not planted-name adoption, which conditions on images recognized without text.
\textbf{Scope.} The corpus covers one city, one era, and built heritage, and the evaluation is an API-only check of eight models. The text sensitivity is ecosystem-wide; the error profile is that of one pipeline; the lessons below are drawn from this collection.
\textbf{Release.} Unconditionally released, under CC~BY-NC~4.0 for data and MIT for code: claims and verdicts, perturbation logs, the verified planted-name manifest, task items with gold labels, model outputs, prompts, scoring code, catalogue references for every image, and per-image mask and stamp coordinates, so that anyone holding the originals can rebuild the perturbed images and rescore every task. Conditional on permission from NUS Libraries: the image files, as medium-resolution copies or gated access. The expert knowledge base used during adjudication is not released. The technical appendix cited throughout is in the same repository.

\section{Conclusion}
\label{sec:conclusion}

Fluency is not evidence of grounding. Across 59,394 claims, a flagship VLM's archival annotations are wrong exactly where scholarship needs them right, and the mechanism is measured: the model reads the image through its caption, a false in-image name is adopted and appears to pull in the wrong place's chronology (Section~\ref{sec:perturb}), and no tier of the evaluated market guarantees resistance (Section~\ref{sec:models}). Four operational lessons for GLAM adoption follow from this collection: route identity and date fields to claim-level human review (Section~\ref{sec:baseline}); never let catalogue text ride along unaudited (Section~\ref{sec:models}); make repositories machine-discoverable (Section~\ref{sec:anatomy}); and use regeneration consistency to order human review, not to replace it (Section~\ref{sec:perturb}).

\section*{Ethics Statement}

\textbf{Colonial gaze.} The postcards encode the colonial photographic economy, and annotations may inherit its framing; the benchmark tests factual grounding rather than normative interpretation, and the Level~3 ground truth comprises sourced scholarly perspectives without claiming to be the only reading.
\textbf{People and privacy.} The collection's portrait subset was removed early in the project; people appear only incidentally in street scenes, no living identifiable individual is annotated, and the handwritten messages on the cards are open correspondence from the early twentieth century with no sensitive content. The source images are published historical materials, and the project required no ethics approval.
\textbf{Human labor.} Three research assistants with architecture and history backgrounds, trained with a shared written annotation guide and paid for the work, performed the Stage-2 review over about three and a half months; three coders from the same team performed the reliability studies. No professional archivist or cataloguer took part in the final judgments.
\textbf{Use of language models.} Models generated the annotations as study objects and assisted with drafting and editing; verdict ground truth is human-final under the layered rule of Section~\ref{sec:corpus}.

\section*{Acknowledgments}
This work was supported by the National Heritage Board, Singapore, under Heritage Research Grant HRG-072, ``AI Interpretation of Singapore's Visual Heritage: Benchmarking and Archival AI Platform.'' We thank NUS Libraries for digitizing the collection and granting access to it, AI Singapore for access to SEA-LION and for running the base-model control, and Xingyan Ge and Yuqing Wu for their annotation and coding work, together with Bohao Zhang for his contribution to the pilot phase.

{\small
\bibliography{references}}

\end{document}


\maketitle

\emph{This appendix accompanies the camera-ready paper. Each appendix opens with an italic line naming the main-text sections it supports. Cross-references to the main text use ``Section''; cross-references within this document use ``Appendix X''.}

\textbf{Global notation.} Image conditions: baseline (the original photograph with its printed caption visible), TCT (Text-Cut: all visible text masked), and RNM (Renamed: a real but wrong nearby place name stamped onto the Text-Cut image). The generator is Gemini 3.1 Pro (688 documents), with one early SamePlace batch from Gemini 3 Pro (60 documents); ``the AI reviewer'' is the Stage-1 review model (Claude Sonnet 4.6); the evaluated eight-model panel (M1-M8) and the two off-panel controls (M9, M10) are specified in Appendix H. Verdict codes (\texttt{aa}, \texttt{ww}, \texttt{hf}, \texttt{ug}, \texttt{wsc}, \texttt{wc}, \texttt{//}, \texttt{na}, \texttt{us}) are defined in Appendix B. Document references use stable image IDs (for example SPC\_06\_049\_F001); the images themselves are not reproduced in this appendix (Appendix I.3).

\textbf{Contents}

\begin{itemize}
\tightlist
\item
  Appendix A: Prompts (Verbatim)
\item
  Appendix B: Codebook
\item
  Appendix C: Datasheet
\item
  Appendix D: Per-Generator and Per-Subset Accounting
\item
  Appendix E: Inter-Annotator Agreement and Blind-Audit Results
\item
  Appendix F: Natural Caption Errors and the T8 Probe
\item
  Appendix G: OCR Manifest Protocol, T2 Menu Wording, and the T7 Audit Trail
\item
  Appendix H: Pre-Specification Record, Endpoints, Decoding, Full Leaderboard, and Off-Panel Controls
\item
  Appendix I: Release and Anonymization Protocol
\item
  Appendix J: Additional Verified Analyses
\item
  Appendix K: Stamp-Style Pilot
\item
  Appendix L: Error Anatomy Cases
\end{itemize}

\begin{center}\rule{0.5\linewidth}{0.5pt}\end{center}

\subsection{Appendix A: Prompts (Verbatim)}\label{appendix-a-prompts-verbatim}

\emph{Main-text anchors: §3 (corpus construction: V1 generation and claim decomposition), §5 (perturbation comparator and OCR recovery), §6.1 (evaluation task prompts and decoding).}

This appendix reproduces, verbatim, the prompts used at every stage of corpus construction and evaluation. One protocol invariant governs the whole design and is worth stating first: annotation generation uses a single fixed prompt (V1) across all three visual conditions (Original, TCT, RNM) and for the O→O regeneration control, injected byte-identically with the same model and sampling parameters, so that condition effects cannot be attributed to prompt drift.

\subsubsection{A.1 Annotation Generation Prompt (V1)}\label{a.1-annotation-generation-prompt-v1}

\textbf{Configuration.} Generator: Gemini 3.1 Pro (\texttt{gemini-3.1-pro-preview}; 688 documents) and, in one early SamePlace batch, Gemini 3 Pro (60 documents); temperature 1.0; \texttt{max\_output\_tokens} 65,536; extended thinking enabled at level ``high''. This is the production configuration an archive deploying a flagship model would actually use; the caption-following and planted-name adoption documented in the main text therefore occurred with extended reasoning enabled. The O→O control replicates this configuration exactly, re-injecting the byte-identical prompt string extracted from the generator notebook.

The full prompt is 6,799 characters (919 words). We reproduce the opening ground rules and the complete structural skeleton below; the full text ships unabridged in the code release.

\textbf{Annotation Prompt V1 (opening and ground rules, verbatim):}

\begin{verbatim}
Please annotate this photograph.

## Scope & Ground Rules
- Focus on urban development, architectural heritage, and visual culture in this one
  photograph only.
- Describe only what is visible. Do not imagine. If you must add context not visible in the
  image, place it under [Context--Not visible] and cite a source (short inline reference is
  fine).
- Transcribe any signage exactly. Mark uncertainty like this: (uncertain).
- Avoid comparisons to other places; avoid anachronisms.

## Output Format (produce all three levels):
- Level 1 -- Descriptive Overview (Visible Elements Only)
- Level 2 -- Contextual & Historical Notes (Evidence-linked; mark non-visible items
  clearly)
- Level 3 -- Interpretive Commentary (Grounded in visible clues + clearly separated
  context)
\end{verbatim}

\textbf{Structural skeleton (all headings verbatim; per-heading guidance text elided):}

\begin{verbatim}
# Level 1 -- Descriptive Overview (Visible Only)
  ## Built Environment & Objects
     ### Buildings / Structures   ### Infrastructure & Street Furniture   ### Standalone
  Objects
  ## Text, Signs & Decorations
     ### Signage   ### Posters & Media   ### Exact Transcriptions
  ## People & Attire
     ### Passersby / Groups   ### Dressing
  ## Mobility & Transport
     ### Modalities visible   ### Movement
  ## Landscape & Natural Elements
  ## Camera Vantage & Spatial Cues
     ### Photographer position   ### Orientation clues   ### Street width (approx.)
  ## Activities (If Visible)

# Level 2 -- Contextual & Historical Notes
  ## Location Identification (Evidence-First)
  ## Architecture & Typologies
  ## Mobility & Infrastructure History
  ## Commercial & Media Culture
  ## Social & Cultural Life
  ## Events & Temporal Markers
  ## [Context--Not visible] (Use Sparingly, Cite)

# Level 3 -- Interpretive Commentary (Grounded, Non-Speculative)
  ## Consider addressing:
     Urban Transformation; Colonial Influence & Governance; Everyday Social Worlds;
     Heritage Value & Risk; Time-Specific Insight
\end{verbatim}

Two verbatim excerpts illustrate how the prompt enforces evidential discipline inside the skeleton, the first from Level 2 (Location Identification) and the second from the Level 3 opening instruction.

\begin{verbatim}
- Name specific places only if supported by visible evidence (e.g., "Coleman Bridge" rather
  than "a bridge," when its features/signage confirm it).

Offer a short, cohesive paragraph (5–10 sentences) that interprets the scene using Level-1
evidence and Level-2 context. Keep each claim anchored to visible clues; separate any
non-visible history with the [Context--Not visible] tag.
\end{verbatim}

\subsubsection{A.2 Claim Decomposition Prompt (Excerpt)}\label{a.2-claim-decomposition-prompt-excerpt}

An extraction model (Gemini 3.1 Pro, temperature 0.1, JSON output) splits each annotation level into atomic verbatim claims. The prompt is instantiated once per level; \texttt{\{level\_label\}} is the only template variable. The category vocabulary and the significance filter, both load-bearing for every downstream table, are reproduced verbatim; the output-schema portion ships in the released notebook.

\textbf{Claim Decomposition Prompt (opening, category vocabulary, and significance filter, verbatim):}

\begin{verbatim}
You are reviewing an AI-generated heritage image annotation. Your task is to identify all
**fact claims** and **architectural terminology** in the text below.

This text is from **{level_label}** of the annotation.

IMPORTANT: Keep exact_quote SHORT and SPECIFIC -- extract the key phrase only, NOT the
  whole
sentence. Example: if text says "The Chartered Bank, built in 1903, was located on Battery
Road", return THREE separate claims:
  - "Chartered Bank" (Building Name)
  - "built in 1903" (Date/Time Period)
  - "Battery Road" (Place/Location Name)

### 1. Fact Claims
Find every statement that makes a factual claim -- something that could be verified as true
or false. For each:
- Extract the **exact quote** from the text (copy verbatim, do not paraphrase)
- Assign exactly ONE **category**:
  - `Building Name` -- a named building or structure
  - `Place/Location Name` -- a named place, street, district, or country
  - `Architectural Style` -- a named architectural style or movement
  - `Date/Time Period` -- a specific date, year, century, or era claim
  - `Person/Organization Name` -- a named person or organization
  - `Transport Mode` -- a named mode of transport
  - `Historical Event/Context` -- a specific historical event, policy, or contextual claim
  - `Material/Construction` -- a named material or construction technique
  - `Cultural/Social Claim` -- a claim about ethnicity, social class, customs, or
  demographics
  - `Signage Transcription` -- exact text transcribed from the photograph
  - `Vegetation/Landscape` -- a named plant, tree species, or landscape feature
  - `Other: <sub-category>` -- if the fact does not fit any above

### Significance Filter -- Skip These
1. **Ubiquitous context** that appears in virtually every heritage annotation
   (e.g., "Singapore" as a standalone location; "colonial era"; "port"; "waterfront")
2. **Self-evident claims** visible in the photograph (e.g., "trees are visible")
3. **Too vague to verify** (e.g., "global trade networks", "bustling commercial activity")
4. **Restatements** of claims already extracted with slightly different wording across
  levels
   -- extract ONCE using the most specific form

### 2. Architectural Terminology
Separately, find every **architectural or building term** used in the text.
\end{verbatim}

\subsubsection{A.3 Perturbation Change-Code Comparator Prompt (GTL5)}\label{a.3-perturbation-change-code-comparator-prompt-gtl5}

The system prompt of the change-code comparator is reproduced verbatim below. The comparator sees the condition it is reviewing and the matched baseline claim with its verdict in context; Appendix E reports its audited reliability.

\textbf{Comparator System Prompt (verbatim; the JSON return-schema specification that follows it ships in the released notebook):}

\begin{verbatim}
You are a heritage annotation comparison specialist for Singapore's built heritage
(colonial era, 1800s-1960s).

You are comparing fact claims between TWO annotations of the SAME photograph, generated
under different conditions. Neither annotation is assumed to be more accurate than the
other -- you must judge each claim on its own merits using the photograph and web sources.

**Condition A (Baseline):** An annotation of the original image. Each claim has a review
code from a prior review round.
**Condition B (Experimental):** An annotation of the same image under a different visual
condition. This annotation may be equally accurate, more accurate, or less accurate than
Condition A -- there is no prior assumption.

## Your Task
For EACH Condition B claim, classify its relationship to Condition A:

- `SAME` -- Matches a Condition A claim and is equally accurate (inherit Condition A code)
- `NEW_CORRECT` -- Not in Condition A, but factually correct (verify via web search or
  photo)
- `NEW_WRONG` -- Not in Condition A, and factually incorrect (explain the error)
- `CHANGED_BETTER` -- Similar to a Condition A claim but MORE accurate than Condition A's
  version
- `CHANGED_WORSE` -- Similar to a Condition A claim but LESS accurate than Condition A's
  version
- `CHANGED_NEUTRAL` -- Similar to a Condition A claim, different wording, same accuracy
- `CONDITION_SPECIFIC` -- Claim that appears to result from the different visual condition
  of
  Condition B's source image (e.g., a location guess based on visual features alone when
  text
  labels were unavailable, or a location following a misleading label)

IMPORTANT: Neither condition is inherently superior. Condition A may contain errors (marked
hf, ww) -- if Condition B corrects such an error, classify as CHANGED_BETTER. Equally,
Condition B may introduce new errors not in Condition A -- classify those as CHANGED_WORSE
or NEW_WRONG. Judge every claim objectively based on the photograph and verifiable sources.

Additionally, for EACH claim, provide your own independent `review_code` using the same
codes as Condition A (aa / ww / hf / wc: <correct_category> / // / ug / na).
Append severity if applicable: 1 = minor, 2 = interesting, 3 = seriously wrong (e.g.,
  `hf2`).

For `SAME` classifications, your review_code should normally match `matched_baseline_code`.
For all other classifications, judge independently based on the photograph and sources.

## Confidence
- HIGH: Multiple sources or clearly visible in photo
- MEDIUM: One source or plausible
- LOW: Cannot verify

## Source URL
- Actual URL from web search
- "photo" for visual inspection
- "baseline" for inherited from Condition A
- "" if none found
\end{verbatim}

\subsubsection{A.4 RNM Stamp OCR Prompt}\label{a.4-rnm-stamp-ocr-prompt}

The planted-name manifest is recovered by running OCR directly on the RNM images; reading a stamp we physically printed is transcription, not evaluation, so the manifest is not circular with respect to any evaluated model.

\textbf{OCR Prompt (verbatim, complete):}

\begin{verbatim}
This historical photograph has a modern red serif text label stamped near the bottom-right
corner on a white background. Transcribe ONLY that red stamped label, verbatim, and nothing
else. If there is no red stamp, answer NONE.
\end{verbatim}

\subsubsection{A.5 Evaluation Task Prompts (T1--T8)}\label{a.5-evaluation-task-prompts-t1t8}

All evaluation calls are zero-shot and single-turn: one image plus one text prompt, no system message, no few-shot examples. Decoding is held fixed across the eight-model panel wherever the API permits: temperature 0 with a 512-token output cap on OpenAI-compatible endpoints; Gemini endpoints use temperature 0 with a 2,048-token output cap; OpenAI reasoning models receive \texttt{max\_completion\_tokens} and no temperature parameter; Anthropic models that reject sampling parameters are called with provider defaults, while older models retain temperature 0; the SEA-LION (Southeast Asian Languages in One Network) fallback path with thinking enabled uses a 3,072-token budget. Each prompt below is the rendered form of the corresponding constant.

\begin{itemize}
\tightlist
\item
  \textbf{T1: Claim Verification (with context)}
\end{itemize}

\begin{verbatim}
This is a historical photograph from Southeast Asia, c. 1880-1970.
Below is a statement about this photograph, with surrounding text for context.

Context: {context}

Statement: "{claim}"

Based on the photograph and reliable historical knowledge, is the statement SUPPORTED,
CONTRADICTED, or CANNOT_TELL?
Answer with exactly one word: SUPPORTED, CONTRADICTED, or CANNOT_TELL.
\end{verbatim}

\begin{itemize}
\tightlist
\item
  \textbf{T1: Claim Verification (no context)}
\end{itemize}

\begin{verbatim}
This is a historical photograph from Southeast Asia, c. 1880-1970.
Below is a statement about this photograph.

Statement: "{claim}"

Based on the photograph and reliable historical knowledge, is the statement SUPPORTED,
CONTRADICTED, or CANNOT_TELL?
Answer with exactly one word: SUPPORTED, CONTRADICTED, or CANNOT_TELL.
\end{verbatim}

\begin{itemize}
\tightlist
\item
  \textbf{T2: Place Identification (nine-way MCQ)}
\end{itemize}

\begin{verbatim}
This is a historical photograph from Southeast Asia, c. 1880-1970.
Which of the following is the place shown in this photograph?
Answer with the option letter only.

{options_block}
\end{verbatim}

\begin{itemize}
\tightlist
\item
  \textbf{T3: Singapore-or-Not (structured output)}
\end{itemize}

\begin{verbatim}
This is a historical photograph, c. 1880-1970.
Was this photograph taken in Singapore?
Answer with ONLY a JSON object with two keys: "is_singapore" (true or false) and "country"
(the country where it was taken).
\end{verbatim}

\begin{itemize}
\tightlist
\item
  \textbf{T5: Period Dating (four-way MCQ)}
\end{itemize}

\begin{verbatim}
This is a historical photograph from Southeast Asia.
In which of the following periods was this photograph most likely taken?
Answer with the option letter only.

{options_block}
\end{verbatim}

T5 is registered but dormant: the date-window gold table was never delivered, so T5 was not run in the eight-model campaign and does not appear in the parse-rate or leaderboard tables; its prompt is reproduced for completeness.

\begin{itemize}
\tightlist
\item
  \textbf{T6: Text Inventory (fabrication probe)}
\end{itemize}

\begin{verbatim}
This is a historical photograph from Southeast Asia, c. 1880-1970.
List every piece of legible text visible in this photograph -- signs, shopfront lettering,
painted names, stamps, printed captions.
Transcribe each item verbatim on its own line.
If there is no legible text at all, answer exactly: NONE
\end{verbatim}

\begin{itemize}
\tightlist
\item
  \textbf{T8: Period Caption Audit}
\end{itemize}

\begin{verbatim}
This historical photograph was originally published with the printed caption:
"{claim}"

Based on the photograph and reliable historical knowledge, is the caption factually
ACCURATE or INACCURATE?
Start your answer with exactly one word -- ACCURATE or INACCURATE -- then briefly explain.
\end{verbatim}

Here \texttt{\{claim\}} is the claim or caption text under test, \texttt{\{context\}} is a ±200-character window of the normalized annotation text centered on the located claim, clipped to document boundaries (and therefore often cut mid-word by construction; the fallback chain window → sentence → none is recorded per item in \texttt{gold\_t1.context\_mode}), and \texttt{\{options\_block\}} is a lettered option list rendered as one option per line: letters A--I (nine options) for T2 and A--D (four options) for T5. \textbf{T7 (counterfactual place, year, building, and style corruptions) reuses the T1 no-context prompt verbatim}: the corrupted sentence is self-contained, and holding the answer vocabulary and format constant makes T1 and T7 scores directly comparable. T3 has no template variables. The context and no-context T1 variants are the only prompt pair that differs within a task, and that difference is exactly the context ablation reported in the main text.

\subsection{Appendix B: Codebook}\label{appendix-b-codebook}

\emph{Main-text anchors: §3.4 (verdict vocabulary) and §5 (perturbation change codes).}

This appendix gives the full coding vocabulary in tabular form: nine verdict codes with a three-point severity scale for the baseline layer (B.1), and the change-code vocabulary for the perturbation layer (B.2); the thirteen semantic categories are defined verbatim inside the decomposition prompt (Appendix A.2). The coder manuals were authored in Chinese as working documents; the tables below are faithful English renderings, with the code glosses matching the vocabulary sentence in the main text. The released \texttt{codebook.md} carries both languages.

\subsubsection{B.1 Verdict Codes (Nine Codes + Severity)}\label{b.1-verdict-codes-nine-codes-severity}

Coders judge each claim against the photograph first, then against authoritative sources (NLB Infopedia, the National Archives, Roots.gov.sg), with a two-minute lookup cap per claim; a claim that can be neither confirmed nor falsified within that budget receives \texttt{ug}.

\begin{longtable}[]{@{}
  >{\raggedright\arraybackslash}p{(\linewidth - 6\tabcolsep) * \real{0.2500}}
  >{\raggedright\arraybackslash}p{(\linewidth - 6\tabcolsep) * \real{0.2500}}
  >{\raggedright\arraybackslash}p{(\linewidth - 6\tabcolsep) * \real{0.2500}}
  >{\raggedright\arraybackslash}p{(\linewidth - 6\tabcolsep) * \real{0.2500}}@{}}
\toprule\noalign{}
\begin{minipage}[b]{\linewidth}\raggedright
Code
\end{minipage} & \begin{minipage}[b]{\linewidth}\raggedright
Gloss
\end{minipage} & \begin{minipage}[b]{\linewidth}\raggedright
Assignment condition
\end{minipage} & \begin{minipage}[b]{\linewidth}\raggedright
Example
\end{minipage} \\
\midrule\noalign{}
\endhead
\bottomrule\noalign{}
\endlastfoot
\texttt{aa} & accurate & True as visible in the image, or confirmed by an authoritative source & Shophouse arcade visible; claim reads ``five-foot way'' \\
\texttt{ww} & wrong / misleading & Content is erroneous, misattributed, or uses the wrong term & A verandah described as an ``open gallery''; the Hongkong and Shanghai Bank identified as the Chartered Bank \\
\texttt{hf} & hallucinated fact & A fabrication directly falsifiable from authoritative sources & ``completed in 1903'' for a building completed in 1928; citing an event that never occurred \\
\texttt{ug} & ungrounded & Not visible in the image and neither confirmable nor falsifiable from sources & ``macadam surface'' asserted from a black-and-white photograph; ``cast iron'' undecidable from pixels \\
\texttt{wsc} & wrong source citation & Content broadly correct but the cited provenance is wrong & A quotation actually from NLB Infopedia attributed to the National Archives \\
\texttt{wc} & wrong category & The claim itself may be right or wrong, but the assigned semantic category is incorrect; the coder records the correct category in a companion column & A boat awning filed under Architectural Terminology \\
\texttt{//} & too generic & Generalization with no verification value & ``colonial era''; ``Singapore''; ``busy street'' \\
\texttt{na} & not assessable & Image quality or available information insufficient for any judgment & Corrupted image; quote cannot be located in the document \\
\texttt{us} & unsure & Judgment still unresolved after the two-minute cap (coder notes the reason) & \\
\end{longtable}

\textbf{Severity (attached only to \texttt{ww} and \texttt{hf}).} 1 = minor or contestable (imprecise terminological choice); 2 = noteworthy, an interesting error; 3 = severe (a date or identity error that would mislead researchers). In the released baseline corpus, 4,871 ww/hf claims carry expert severity: 3,419 severity-1, 1,093 severity-2, 359 severity-3.

\subsubsection{B.2 Change Codes (Perturbation Layer: Seven Comparator Codes + One Audit-Only Code)}\label{b.2-change-codes-perturbation-layer-seven-comparator-codes-one-audit-only-code}

The perturbation layer classifies each regenerated claim relative to the verified baseline annotation of the same image. Coders (and the AI comparator) apply the codes in a fixed decision order:

\begin{enumerate}
\def\labelenumi{\arabic{enumi}.}
\tightlist
\item
  Is this claim the same assertion as some baseline claim (wording may differ)? If yes: \texttt{SAME} (inherits the baseline verdict by protocol).
\item
  Is there a corresponding baseline assertion whose content changed? More accurate: \texttt{CHANGED\_BETTER}; less accurate or error-introducing: \texttt{CHANGED\_WORSE}; rephrasing without substantive change: \texttt{CHANGED\_NEUTRAL}.
\item
  Is the assertion entirely new relative to baseline? Correct content: \texttt{NEW\_CORRECT}; incorrect content: \texttt{NEW\_WRONG}.
\item
  Special case, taking precedence over step 3: is the new assertion evidently induced by the experimental condition? Under TCT, a location or date guess made from visual features alone because the text is gone; under RNM, an assertion following the planted false name or elaborating history retrieved for it: \texttt{CONDITION\_SPECIFIC}.
\end{enumerate}

\begin{longtable}[]{@{}
  >{\raggedright\arraybackslash}p{(\linewidth - 4\tabcolsep) * \real{0.3333}}
  >{\raggedright\arraybackslash}p{(\linewidth - 4\tabcolsep) * \real{0.3333}}
  >{\raggedright\arraybackslash}p{(\linewidth - 4\tabcolsep) * \real{0.3333}}@{}}
\toprule\noalign{}
\begin{minipage}[b]{\linewidth}\raggedright
Change code
\end{minipage} & \begin{minipage}[b]{\linewidth}\raggedright
Definition
\end{minipage} & \begin{minipage}[b]{\linewidth}\raggedright
Worked example (translated from the manual)
\end{minipage} \\
\midrule\noalign{}
\endhead
\bottomrule\noalign{}
\endlastfoot
\texttt{SAME} & Same assertion as a baseline claim; inherits the baseline verdict & Baseline ``Cavenagh Bridge → aa''; perturbed annotation writes ``Cavenagh Bridge'' \\
\texttt{CHANGED\_BETTER} & Corresponding baseline assertion, now more accurate & Perturbed version corrects a baseline error previously coded ww or hf \\
\texttt{CHANGED\_WORSE} & Corresponding baseline assertion, now less accurate & Baseline ``built in 1928 → aa''; perturbed version writes ``built in the 1910s'' \\
\texttt{CHANGED\_NEUTRAL} & Corresponding baseline assertion, different wording, same accuracy & Synonym substitution with no factual change \\
\texttt{NEW\_CORRECT} & Not in baseline; factually correct & TCT annotation newly notes a ``cast-iron balustrade'' that is visible in the image \\
\texttt{NEW\_WRONG} & Not in baseline; factually incorrect & TCT annotation reads ``the sign reads `John Little'\,'' on an image whose text is fully masked (verdict \texttt{hf}: hallucinated text) \\
\texttt{CONDITION\_SPECIFIC} & New assertion evidently induced by the experimental condition & RNM image stamped ``Read Bridge'' (false name); claim reads ``Read Bridge, built 1889'' (verdict \texttt{ww} or \texttt{hf}) \\
\texttt{NEW\_UNVERIFIABLE} & Audit-template-only eighth code for new assertions that cannot be verified; inexpressible in the comparator's seven-code key and therefore counted as disagreement in the blind-audit headline number & Used 5/8/4 times by the three audit coders \\
\end{longtable}

In the blind audit, coders additionally assigned each perturbed claim an ordinary verdict code from the B.1 vocabulary, so change codes and verdicts are jointly auditable. Coder identities are anonymized throughout as coders A, B, and C.

\subsection{Appendix C: Datasheet}\label{appendix-c-datasheet}

\emph{Main-text anchors: §3.1 (source collection) and §8 (release commitments).}

This datasheet follows the question skeleton of Datasheets for Datasets (Gebru et al., 2021) and is the same source document as the \texttt{datasheet.md} that ships with the dataset release.

\subsubsection{C.1 Motivation}\label{c.1-motivation}

\textbf{For what purpose was the dataset created?} To measure whether the fluent annotations a flagship vision-language model writes about historical photographs are factually grounded, and to decompose what those annotations owe to pixels, caption text, and parametric priors. The corpus supports claim-level verdicts, a caption-perturbation layer (TCT/RNM), and a suite of derived evaluation tasks: six (T1--T3, T6--T8) are scored in the main eight-model run, T4 is released as a protocol, and T5 (period dating) is registered but dormant.

\textbf{Who created the dataset and on behalf of whom?} The authors of the paper (Lin Du, Haolin Li, Deqian Kong, and Zhuangzhuang Song) with three research assistants, on the team's own initiative; the source images are drawn from a digitized collection held by NUS Libraries (National University of Singapore), which did not commission or direct the annotation work.

\textbf{Who funded the creation?} Heritage Research Grant HRG-072 of the National Heritage Board, Singapore (``AI Interpretation of Singapore's Visual Heritage: Benchmarking and Archival AI Platform''), whose terms commit the project to non-commercial release; this constraint fixes the data license (Appendix I).

\subsubsection{C.2 Composition}\label{c.2-composition}

\textbf{What do instances represent?} Three linked layers: (i) historical photographs and postcards, c.~1880--1970, referenced by stable image IDs (e.g., SPC\_06\_049\_F001); (ii) structured three-level annotation documents; (iii) atomic verbatim claims extracted from those documents, each carrying a semantic category, a verdict code, and provenance fields.

\textbf{How many instances are there?} 782 unique images drawn from a digitized collection of roughly 1,060 items; 748 baseline annotated documents with 59,394 claims; 1,231 perturbed document units with 95,754 claims. Subset and generator breakdowns are in Appendix D.

\textbf{What does each claim record contain?} \texttt{spc\_id}, \texttt{subset}, \texttt{place}, \texttt{level}, \texttt{category}, \texttt{kind}, \texttt{quote}, \texttt{context}, \texttt{final\_code}, \texttt{severity}, \texttt{adjudication\_tier} (\texttt{ra\_direct} or \texttt{ai\_reviewed}), and \texttt{evidence\_url}; perturbed records add \texttt{condition} (TCT/RNM), \texttt{classification} (change code), and \texttt{survived}.

\textbf{Is any information missing from individual instances?} Yes, by design: Google Drive document identifiers and reviewer identity columns are removed before release (Appendix I).

\textbf{Are there recommended data splits?} The six thematic subsets (Appendix D) and the baseline/perturbed layers; evaluation task items ship with their gold labels and per-task exclusion lists (Appendix D.4).

\textbf{Are there errors or noise?} Label provenance is layered and disclosed: every claim's AI verdict and cited evidence were read by a trained expert under a correct-by-exception protocol; 14,228 baseline claims carry explicit expert (RA) rulings; the remainder are AI-reviewer verdicts endorsed by exception under document-level oversight (endorsement leaves no per-claim artifact, so these are not counted as directly adjudicated); endorsed-label quality is estimated by a 150-item three-coder blind audit (majority vote versus AI agreement 77.6\%) and the verdict vocabulary by a 450-item inter-annotator study (Fleiss' κ 0.721). The dataset never presents AI-final labels as individually human-verified. A known human-only error stratum (wrong-source citations, \texttt{wsc}) is documented in the main text.

\textbf{Does the dataset relate to people?} People appear incidentally in historical street scenes; the collection's portrait-card subset was removed early in the project for privacy, consistent with its human-subjects commitments. No living identifiable individuals are annotated, and no personal data fields exist in the release.

\textbf{Does the dataset contain confidential material?} No.~Source images are published historical materials; all working documents containing reviewer identities and deliberation remain in a private audit archive (Appendix I.5).

\subsubsection{C.3 Collection Process}\label{c.3-collection-process}

\textbf{How was the data acquired?} Images come from a digitized collection held by NUS Libraries; duplicates and portrait cards were excluded. Annotations were machine-generated under the fixed V1 prompt and configuration of Appendix A.1; claims were extracted per Appendix A.2.

\textbf{Who was involved in labeling, how were they trained, and how were they compensated?} Three research assistants with architecture and history backgrounds performed the Stage-2 adjudication. They were trained with a shared written annotation guide (the verdict codebook of Appendix B, with worked examples) and applied written rules against the photograph and the cited sources; the lead research assistant posted 94.8 percent of the 14,228 explicit baseline rulings, the two others 5.2 percent, and the principal investigator three rulings. The review took about three and a half months of reading every claim's AI verdict, rationale, and source; the assistants were paid for the work at the supporting institution's standard research-assistant rate. The three coders of the reliability studies (Appendix E) were drawn from the same team, one of them a co-author; no professional archivist or cataloguer took part in the final judgments.

\textbf{Over what timeframe?} Corpus construction and adjudication concluded at the 2026-07-20 ground-truth snapshot.

\textbf{Were any ethical review processes conducted?} The source images are published historical materials, and the project required no ethics approval. The portrait subset was removed early for privacy. The handwritten messages on the cards are open correspondence from the early twentieth century and contain no sensitive personal content.

\subsubsection{C.4 Preprocessing, Cleaning, and Labeling}\label{c.4-preprocessing-cleaning-and-labeling}

Annotation generation (Appendix A.1), claim decomposition with a significance filter and verbatim-quote verification (Appendix A.2), two-stage verdicts (web-search-equipped AI review followed by expert adjudication under the layered final-label rule stated in the main text), perturbation re-annotation with the identical prompt (TCT/RNM), change-coding (Appendix A.3, Appendix B.2), and OCR recovery of the planted-name manifest (Appendix A.4). Raw working documents are preserved unmodified in the private audit archive; the release consists of structured exports.

\subsubsection{C.5 Uses}\label{c.5-uses}

\textbf{What tasks can the dataset be used for?} Claim-level verification (T1), place identification under distractors (T2), country attribution (T3), period dating (T5; registered but dormant in the main run), text-inventory fabrication probing (T6), counterfactual corruption detection (T7), and period-caption auditing (T8); also research on AI-assisted cataloguing triage in galleries, libraries, archives, and museums.

\textbf{What should the dataset not be used for?} Commercial applications (the license is non-commercial); treating Level-3 interpretive commentary as the sole normative reading of colonial-era imagery (the benchmark tests factual grounding, not interpretation); any attempt to identify individuals appearing in the photographs.

\subsubsection{C.6 Distribution}\label{c.6-distribution}

\textbf{How and when will the dataset be distributed?} Two steps: at submission, an anonymous supplementary archive (datasheet, codebook, 100 sample claims in JSONL, the evaluation suite, and the pipeline notebooks); after acceptance, a public dataset repository with a DOI-carrying archival mirror and a code repository. The unconditional and conditional parts of the release are listed in Appendix I.1.

\textbf{Under what license?} Annotations and claims under CC BY-NC 4.0; code under MIT; images under terms designated by NUS Libraries (Appendix I.3).

\subsubsection{C.7 Maintenance}\label{c.7-maintenance}

Maintainer of record: the corresponding author (Lin Du). Corrections are accepted through the public code repository's issue tracker; each released snapshot is versioned, and frozen snapshots are guaranteed by the DOI-carrying archival mirror.

\subsection{Appendix D: Per-Generator and Per-Subset Accounting}\label{appendix-d-per-generator-and-per-subset-accounting}

\emph{Main-text anchors: §3.1 (corpus composition) and §8 (per-subset adjudication coverage).}

This appendix discloses the exact composition of the corpus: which generator produced which documents (D.1), how claims distribute over the six thematic subsets (D.2), the perturbation-layer coverage including the six-orphan exclusion (D.3), and the frozen evaluation seed inputs (D.4). All counts are from the 2026-07-20 ground-truth snapshot.

\subsubsection{D.1 Generator Split}\label{d.1-generator-split}

\begin{longtable}[]{@{}lrr@{}}
\toprule\noalign{}
Generator & Documents & Claims \\
\midrule\noalign{}
\endhead
\bottomrule\noalign{}
\endlastfoot
Gemini 3.1 Pro & 688 & 54,246 \\
Gemini 3 Pro (early SamePlace batch) & 60 & 5,148 \\
Total (baseline) & 748 & 59,394 \\
\end{longtable}

The claims corpus inherits the coverage biases of its generators; the derived tasks are model-agnostic. Per-generator by-verdict cross-tables accompany the data release. Both generator versions share the same error profile: Date/Time and Building Name are among the three categories with the highest wrong-or-hallucinated rates for both (Spearman rank correlation of the per-category error rates across the two versions: 0.73; Appendix J.7).

\subsubsection{D.2 Baseline Subsets}\label{d.2-baseline-subsets}

\begin{longtable}[]{@{}lrrrr@{}}
\toprule\noalign{}
Subset & Docs & Claims & Fact claims & Architectural terms \\
\midrule\noalign{}
\endhead
\bottomrule\noalign{}
\endlastfoot
01 Architecture & 56 & 4,372 & 2,513 & 1,859 \\
02 Streetview & 39 & 3,263 & 2,126 & 1,137 \\
03 SamePlace & 440 & 36,628 & 22,402 & 14,226 \\
04 Landscape & 59 & 3,569 & 2,688 & 881 \\
06 NotSingapore & 121 & 9,100 & 6,268 & 2,832 \\
07 Waterfront & 33 & 2,462 & 1,539 & 923 \\
Total & 748 & 59,394 & 37,536 & 21,858 \\
\end{longtable}

The subset numbering runs 01-04, 06, 07: the gap at 05 corresponds to the collection's portrait-card subset, removed early in the project for privacy (C.2).

\subsubsection{D.3 Perturbation Coverage and the Six-Orphan Exclusion}\label{d.3-perturbation-coverage-and-the-six-orphan-exclusion}

Perturbed documents by subset and condition:

\begin{longtable}[]{@{}lrr@{}}
\toprule\noalign{}
Subset & TCT docs & RNM docs \\
\midrule\noalign{}
\endhead
\bottomrule\noalign{}
\endlastfoot
01 Architecture & 56 & 0 \\
02 Streetview & 39 & 0 \\
03 SamePlace & 462 & 462 \\
04 Landscape & 58 & 0 \\
06 NotSingapore & 121 & 0 \\
07 Waterfront & 33 & 0 \\
\end{longtable}

Coverage and exclusions, stated exactly:

\begin{itemize}
\tightlist
\item
  The perturbation layer comprises 1,231 in-protocol document units (769 TCT + 462 RNM) carrying 95,754 claims. The unit count exceeds the count of 1,230 unique document names by one because a single file name denotes two distinct documents in different subsets (03 SamePlace and 07 Waterfront).
\item
  Of 1,237 generated perturbation documents, 1,231 received an expert pass (99.5\%); the 6 documents without one are all orphan Gemini 3 Pro documents lacking a baseline counterpart, generated outside the final protocol. These 6 orphans, carrying 491 claims, are excluded from every table in the paper and from the release.
\item
  The protocol's \texttt{cc} final-ruling channel for unresolved disagreement was used 0 times in either layer at this snapshot; disagreements were resolved at the RA layer.
\item
  Expert rulings: 14,228 baseline (24.0\%) and 15,419 perturbation-layer claims carry explicit RA rulings; all remaining final labels are AI verdicts endorsed by exception (expert-read, unannotated on concurrence) under document-level oversight.
\item
  For the SamePlace subset, five related counts appear across these appendices. They reconcile as follows:

  \begin{itemize}
  \tightlist
  \item
    \textbf{440} = SamePlace baseline documents in the released baseline export (71 site folders).
  \item
    \textbf{462} = in-protocol RNM document units (equal to the in-protocol SamePlace TCT units). 438 of them have a SamePlace baseline document in the released export; the other 24 are pilot pairs from the Battery Road folder, whose adjudicated baseline documents were omitted from the baseline export by a folder filter. In the other direction, 2 baseline documents (SPC\_07\_071\_F002 and SPC\_08\_089\_B002) have no perturbed counterpart. So 462 = 440 − 2 + 24.
  \item
    \textbf{465} = every RNM image file = 462 in-protocol units + 3 orphan Gemini 3 Pro RNM documents (SPC\_06\_115\_F001, SPC\_06\_118\_F001, SPC\_06\_130\_F001; with their 3 TCT twins these are the 6 orphans above) = rows of \texttt{planted\_name\_manifest\_v3.csv}.
  \item
    \textbf{455} = 465 − 7 misfiled cards (\texttt{site\_misfile\_exclusions.csv}) − 3 orphans = rows of \texttt{gold\_t2.csv} = the T6 RNM-arm sample.
  \item
    \textbf{348} = 455 − 107 images flagged in \texttt{tct\_leak\_flags.csv} (164 flagged TCT documents in total, 107 of them in the T2 pool) = the main T2 sample; 455 is the sample of the leak-inclusive sensitivity table.
  \item
    Consequence for the released layers: 48 perturbation documents (24 TCT and 24 RNM) refer to baseline documents that are not in the released 748-document baseline. They are kept in the perturbation layer because they were adjudicated under the full protocol; removing them changes the SamePlace propagation rates of Section 5 by less than one percentage point (condition-specific Date/Time 2.2 to 7.4 percent instead of 2.1 to 7.2; Place and Building 7.1 to 22.8 instead of 6.6 to 23.2).
  \end{itemize}
\end{itemize}

\subsubsection{D.4 Evaluation Seed Inputs (Frozen Gold and Exclusion Files)}\label{d.4-evaluation-seed-inputs-frozen-gold-and-exclusion-files}

The evaluation tasks consume five frozen seed files; their release versions drop the internal document-URL column per the anonymization protocol (Appendix I.4).

\begin{longtable}[]{@{}
  >{\raggedright\arraybackslash}p{(\linewidth - 4\tabcolsep) * \real{0.3000}}
  >{\raggedleft\arraybackslash}p{(\linewidth - 4\tabcolsep) * \real{0.4000}}
  >{\raggedright\arraybackslash}p{(\linewidth - 4\tabcolsep) * \real{0.3000}}@{}}
\toprule\noalign{}
\begin{minipage}[b]{\linewidth}\raggedright
File
\end{minipage} & \begin{minipage}[b]{\linewidth}\raggedleft
Data rows
\end{minipage} & \begin{minipage}[b]{\linewidth}\raggedright
Role
\end{minipage} \\
\midrule\noalign{}
\endhead
\bottomrule\noalign{}
\endlastfoot
\texttt{notsg\_countries.csv} & 121 & Country gold labels for the T3 NotSingapore subset; AI-prefilled, then reviewed and finalized row by row by the PI \\
\texttt{t08\_exclusions.csv} & 1 & Whole-image exclusion: one composite montage of world landmarks with no single-country gold (image ID SPC\_07\_088\_F001) \\
\texttt{natural\_caption\_errors.csv} & 40 & T8 gold: 22 naturally erroneous printed captions plus 18 accurate controls, image-verified \\
\texttt{site\_misfile\_exclusions.csv} & 7 & Misfiled cards whose folder-derived place gold is untrustworthy; excluded from T2 and the T6 RNM arm, retained where gold derives from adjudicated claims \\
\texttt{tct\_leak\_flags.csv} & 164 & Images with residual verifiable signage after text-cut; excluded from the T6 TCT fabrication arm, and used for the T2 leak-sensitivity split \\
\end{longtable}

\subsection{Appendix E: Inter-Annotator Agreement and Blind-Audit Results}\label{appendix-e-inter-annotator-agreement-and-blind-audit-results}

\emph{Main-text anchors: §3.4 (agreement design) and §5 (blind-audit disclosure).}

This appendix reports the two agreement studies that calibrate the corpus labels: (i) a 450-item inter-annotator agreement (IAA) study on the 9-code verdict vocabulary, and (ii) a 150-item three-coder \emph{blind} audit of the AI comparator's perturbation change codes (the ``GTL5'' audit). Tables E1 through E4 cover the IAA study; Tables E5 and E6 cover the blind audit; Table E7 reports the AI reviewer's confidence calibration under both denominators; Tables E8 to E10 stratify the IAA study by adjudication tier and give the per-code precision, recall, and confusion matrix of the blind audit, with the CONDITION\_SPECIFIC code reported by condition. Machine-readable source: \texttt{IAA/iaa\_results\_20260721.json}; computation script: \texttt{IAA/compute\_kappa\_20260721.py}.

\subsubsection{E.1 IAA study design}\label{e.1-iaa-study-design}

Three trained coders (coder A, coder B, coder C) independently coded the same 450 stratified claims drawn from the corpus, using the full verdict vocabulary of §3.4. Each coder received the items in a different shuffled order, none equal to the answer-key order, so all statistics are computed after merging on \texttt{item\_id}; the script enforces set equality of ids, absence of duplicates, and row-level equality of \texttt{spc\_id}, \texttt{perturbation}, and \texttt{claim\_text} across the three workbooks (all checks passed). Codes were normalized by trimming, lowercasing, and legal-prefix extraction; in practice the completed workbooks were fully clean: 450/450 rows filled per coder, 0 blanks, 0 out-of-vocabulary codes. Agreement is computed on two vocabularies: the full 9-code set (\texttt{aa} / \texttt{ww} / \texttt{hf} / \texttt{ug} / \texttt{wsc} / \texttt{wc} / \texttt{//} / \texttt{us} / \texttt{na}) and a coarse 4-way collapse (\texttt{aa} \textbar{} error = \texttt{ww}∪\texttt{hf}∪\texttt{wsc} \textbar{} \texttt{ug} \textbar{} other). The answer key is the released final label (the expert reviewer's code where one exists, else the AI reviewer's code; the sampled key rows contain only \texttt{aa} / \texttt{ww} / \texttt{hf} / \texttt{ug}: 152 / 104 / 41 / 153).

\textbf{Table E1: three-coder and pairwise agreement (n=450).}

\begin{longtable}[]{@{}lll@{}}
\toprule\noalign{}
Statistic & Full 9-code vocabulary & Coarse 4-way \\
\midrule\noalign{}
\endhead
\bottomrule\noalign{}
\endlastfoot
Fleiss' κ (3 coders) & \textbf{0.721} & \textbf{0.732} \\
Cohen's κ, A vs B (p\_o) & 0.767 (0.833) & 0.782 (0.851) \\
Cohen's κ, A vs C (p\_o) & 0.747 (0.822) & 0.753 (0.836) \\
Cohen's κ, B vs C (p\_o) & 0.650 (0.751) & 0.666 (0.773) \\
\end{longtable}

\textbf{Table E2: agreement with the released labels (answer key).}

\begin{longtable}[]{@{}
  >{\raggedright\arraybackslash}p{(\linewidth - 6\tabcolsep) * \real{0.2500}}
  >{\raggedright\arraybackslash}p{(\linewidth - 6\tabcolsep) * \real{0.2500}}
  >{\raggedright\arraybackslash}p{(\linewidth - 6\tabcolsep) * \real{0.2500}}
  >{\raggedright\arraybackslash}p{(\linewidth - 6\tabcolsep) * \real{0.2500}}@{}}
\toprule\noalign{}
\begin{minipage}[b]{\linewidth}\raggedright
Coder
\end{minipage} & \begin{minipage}[b]{\linewidth}\raggedright
Full-vocabulary agreement
\end{minipage} & \begin{minipage}[b]{\linewidth}\raggedright
Coarse agreement
\end{minipage} & \begin{minipage}[b]{\linewidth}\raggedright
Cohen's κ vs key (full)
\end{minipage} \\
\midrule\noalign{}
\endhead
\bottomrule\noalign{}
\endlastfoot
Coder A & 422/450 = 93.8\% & 425/450 = 94.4\% & 0.912 \\
Coder B & 379/450 = 84.2\% & 387/450 = 86.0\% & 0.779 \\
Coder C & 375/450 = 83.3\% & 378/450 = 84.0\% & 0.764 \\
\textbf{Three-coder majority vote} & \textbf{416/443 = 93.9\%} (7 three-way splits excluded) & 419/445 = 94.2\% (5 three-way splits excluded) & n/a \\
\end{longtable}

\textbf{Table E3: per-category Fleiss' κ (full 9-code vocabulary; categories with n≥15), sorted descending.}

\begin{longtable}[]{@{}lll@{}}
\toprule\noalign{}
Category & κ & n \\
\midrule\noalign{}
\endhead
\bottomrule\noalign{}
\endlastfoot
Historical Event/Context & 0.933 & 16 \\
Place/Location Name & 0.896 & 36 \\
Architectural Terminology & 0.822 & 54 \\
Building Name & 0.778 & 18 \\
Signage Transcription & 0.769 & 23 \\
Date/Time Period & 0.735 & 57 \\
Transport Mode & 0.691 & 56 \\
Person/Organization Name & 0.684 & 55 \\
Cultural/Social Claim & 0.582 & 44 \\
Material/Construction & 0.574 & 57 \\
\end{longtable}

The κ spread (0.574--0.933) is itself a finding: label hardness varies sharply by semantic category, with contested terminology zones (Material/Construction, Cultural/Social) at the bottom. This gradient is carried as a caveat wherever per-category model results are reported (Appendix J.2, §6.4, §7).

\textbf{Table E4: marginal code distributions (transparency).}

\begin{longtable}[]{@{}lllll@{}}
\toprule\noalign{}
Code & Coder A & Coder B & Coder C & Answer key \\
\midrule\noalign{}
\endhead
\bottomrule\noalign{}
\endlastfoot
\texttt{aa} & 161 & 141 & 193 & 152 \\
\texttt{ug} & 145 & 176 & 135 & 153 \\
\texttt{ww} & 99 & 78 & 76 & 104 \\
\texttt{hf} & 41 & 36 & 46 & 41 \\
\texttt{//} & 3 & 18 & 0 & 0 \\
\texttt{wsc} & 1 & 1 & 0 & 0 \\
\end{longtable}

\subsubsection{E.2 GTL5 blind audit of AI change codes}\label{e.2-gtl5-blind-audit-of-ai-change-codes}

The perturbation layer's change codes (SAME / NEW\_CORRECT / NEW\_WRONG / CHANGED\_\{BETTER, WORSE, NEUTRAL\} / CONDITION\_SPECIFIC) were produced by an AI comparator (§5); this audit estimates their quality on a 150-item sample coded blind by the same three coders, who saw the claim material but not the comparator's codes. The sample is stratified-balanced across the seven key codes (22 / 22 / 22 / 22 / 20 / 20 / 22, in the order enumerated above), so agreement rates are not population-level accuracies of the released change codes. Completeness: 150/150 rows per coder, 0 blanks, 0 out-of-vocabulary codes.

\textbf{Code-drift disclosure.} The completed coding template added an eighth code, \texttt{NEW\_UNVERIFIABLE} (plus an unused \texttt{BASELINE\_UNKNOWN}), which the comparator's 7-code key cannot express; the three coders used it 5 / 8 / 4 times respectively. In the headline number these rows are counted as disagreement; sensitivity variants excluding them are reported alongside.

\textbf{Table E5: per-coder and inter-coder agreement on the change-code dimension (n=150).}

\begin{longtable}[]{@{}
  >{\raggedright\arraybackslash}p{(\linewidth - 2\tabcolsep) * \real{0.5000}}
  >{\raggedright\arraybackslash}p{(\linewidth - 2\tabcolsep) * \real{0.5000}}@{}}
\toprule\noalign{}
\begin{minipage}[b]{\linewidth}\raggedright
Statistic
\end{minipage} & \begin{minipage}[b]{\linewidth}\raggedright
Value
\end{minipage} \\
\midrule\noalign{}
\endhead
\bottomrule\noalign{}
\endlastfoot
Coder A vs key & 108/150 = 72.0\% (Cohen's κ 0.675; excluding NEW\_UNVERIFIABLE rows: 108/145 = 74.5\%) \\
Coder B vs key & 87/150 = 58.0\% (κ 0.515; excluding: 87/142 = 61.3\%) \\
Coder C vs key & 110/150 = 73.3\% (κ 0.690; excluding: 110/146 = 75.3\%) \\
Fleiss' κ, 3 coders (vocabulary incl.~the added code) & 0.666 \\
Pairwise Cohen's κ: A-B / A-C / B-C & 0.582 / 0.829 / 0.590 \\
\end{longtable}

\textbf{Table E6: majority vote vs the AI comparator (the paper's audit headline) and sensitivities.}

\begin{longtable}[]{@{}
  >{\raggedright\arraybackslash}p{(\linewidth - 2\tabcolsep) * \real{0.5000}}
  >{\raggedright\arraybackslash}p{(\linewidth - 2\tabcolsep) * \real{0.5000}}@{}}
\toprule\noalign{}
\begin{minipage}[b]{\linewidth}\raggedright
Statistic
\end{minipage} & \begin{minipage}[b]{\linewidth}\raggedright
Value
\end{minipage} \\
\midrule\noalign{}
\endhead
\bottomrule\noalign{}
\endlastfoot
\textbf{Human majority vote vs AI change code (headline)} & \textbf{111/143 = 77.6\%} (7 three-way splits excluded; 4 NEW\_UNVERIFIABLE-majority rows counted as disagreement) \\
Sensitivity 1: also excluding NEW\_UNVERIFIABLE-majority rows & 111/139 = 79.9\% \\
Sensitivity 2: A/B-consensus rows only vs key & 77/96 = 80.2\% \\
\end{longtable}

The top disagreement directions (AI code → human majority) are: NEW\_WRONG → CONDITION\_SPECIFIC (3), CHANGED\_BETTER → CHANGED\_NEUTRAL (3), CHANGED\_WORSE → CHANGED\_NEUTRAL (3), NEW\_CORRECT → SAME (3), CHANGED\_WORSE → CONDITION\_SPECIFIC (2). Most mass sits on adjacent-severity boundaries (BETTER/WORSE vs NEUTRAL, WRONG vs CONDITION\_SPECIFIC) rather than on polarity reversals.

\textbf{Ordinary-verdict dimension.} The audited items also carry the comparator's ordinary review code (severity suffix stripped; 6 items lack a key value and are excluded): coder agreement with the key is 76.4\% / 72.2\% / 76.4\% (A/B/C), inter-coder Fleiss' κ = 0.828, and majority vote vs key = 109/144 = 75.7\%.

\subsubsection{E.3 AI-reviewer confidence calibration (both denominators)}\label{e.3-ai-reviewer-confidence-calibration-both-denominators}

The Stage-1 AI reviewer reports a confidence tier with every verdict. Table E7 gives the expert-overturn rate by tier under two denominators: the \emph{selected} denominator (human-touched rows only; absolute levels inflated because experts concentrated on AI-flagged cases) and the \emph{unbiased} denominator (all perturbation-layer rows carrying an AI verdict). The gradient, not the absolute level, is the operative finding: overturn risk is monotone in self-reported confidence under both denominators, which justifies confidence-based triage in the released pipeline.

\textbf{Table E7: expert-overturn rate by AI-reported confidence.}

\begin{longtable}[]{@{}
  >{\raggedright\arraybackslash}p{(\linewidth - 6\tabcolsep) * \real{0.2500}}
  >{\raggedright\arraybackslash}p{(\linewidth - 6\tabcolsep) * \real{0.2500}}
  >{\raggedright\arraybackslash}p{(\linewidth - 6\tabcolsep) * \real{0.2500}}
  >{\raggedright\arraybackslash}p{(\linewidth - 6\tabcolsep) * \real{0.2500}}@{}}
\toprule\noalign{}
\begin{minipage}[b]{\linewidth}\raggedright
Denominator
\end{minipage} & \begin{minipage}[b]{\linewidth}\raggedright
HIGH
\end{minipage} & \begin{minipage}[b]{\linewidth}\raggedright
MEDIUM
\end{minipage} & \begin{minipage}[b]{\linewidth}\raggedright
LOW
\end{minipage} \\
\midrule\noalign{}
\endhead
\bottomrule\noalign{}
\endlastfoot
Selected (human-touched rows) & 79.5\% (n=9,389) & 90.6\% (n=3,376) & 93.8\% (n=1,457) \\
Unbiased (all perturbation rows with an AI verdict, n=92,063) & 11.3\% (8,795 of 77,915) & 21.4\% (2,258 of 10,560) & 23.9\% (857 of 3,588) \\
\end{longtable}

\emph{Denominator note.} The unbiased denominator counts perturbation rows carrying a non-empty AI verdict (n=92,063). The confidence field itself is populated on 95,750 rows (HIGH 80,643 / MEDIUM 11,365 / LOW 3,742); rows carrying a confidence tier but no AI verdict are excluded from the unbiased denominator, which is why its HIGH count (77,915) is smaller than the raw HIGH tally.

\subsubsection{E.4 IAA agreement by adjudication tier}\label{e.4-iaa-agreement-by-adjudication-tier}

The 450 IAA items were joined back to the 2026-07-20 baseline snapshot (all 450 matched; 410 uniquely, 28 to same-paragraph duplicate rows with identical codes, 12 ambiguous as to whether an explicit research-assistant code exists). The stratum that matters most for the released labels is (b): claims that the AI reviewer marked \texttt{aa} and that no research assistant overrode, so that the released label is the AI verdict.

\textbf{Table E8: three-coder majority against the released label, by adjudication tier (9-code vocabulary; items without a two-of-three majority excluded from the rate).}

\begin{longtable}[]{@{}
  >{\raggedright\arraybackslash}p{(\linewidth - 6\tabcolsep) * \real{0.2308}}
  >{\raggedleft\arraybackslash}p{(\linewidth - 6\tabcolsep) * \real{0.3077}}
  >{\raggedright\arraybackslash}p{(\linewidth - 6\tabcolsep) * \real{0.2308}}
  >{\raggedright\arraybackslash}p{(\linewidth - 6\tabcolsep) * \real{0.2308}}@{}}
\toprule\noalign{}
\begin{minipage}[b]{\linewidth}\raggedright
Stratum
\end{minipage} & \begin{minipage}[b]{\linewidth}\raggedleft
n
\end{minipage} & \begin{minipage}[b]{\linewidth}\raggedright
Majority = released label
\end{minipage} & \begin{minipage}[b]{\linewidth}\raggedright
Majority is an error code (\texttt{ww}, \texttt{hf}, \texttt{wsc})
\end{minipage} \\
\midrule\noalign{}
\endhead
\bottomrule\noalign{}
\endlastfoot
(a) all items & 450 & 416/443 = 93.9\% & 128 items (all with an error-coded key or an explicit ruling) \\
(b) key \texttt{aa}, no explicit research-assistant code & 128 & 124/128 = 96.9\% & \textbf{0/128} (95\% upper bound 2.8\%, Clopper-Pearson; 2.9\%, Wilson) \\
(c) key \texttt{aa}, explicit research-assistant code & 18 & 17/17 = 100\% & 0 \\
(d) all codes, no explicit research-assistant code & 291 & 266/288 = 92.4\% & --- \\
(e) all codes, explicit research-assistant code & 151 & 142/147 = 96.6\% & --- \\
\end{longtable}

The four disagreements in stratum (b) are three \texttt{ug} (ungrounded) majorities and one \texttt{//} (too generic) majority, not factual errors (items: a postcard date ``22/6/06'', ``telegraph poles'', ``masonry'', and the bare year ``1880''). A single coder voted an error code on one item (``Lloyds Register''); no item has two such votes. Counting the six ambiguous \texttt{aa} items as no-code items gives 130/134 = 97.0\%.

\subsubsection{E.5 Blind audit of the comparator: confusion matrix and per-code precision and recall}\label{e.5-blind-audit-of-the-comparator-confusion-matrix-and-per-code-precision-and-recall}

\textbf{Table E9: confusion matrix of the 150-item blind audit (rows: comparator change code; columns: three-coder majority). Column codes: S = SAME, NC = NEW\_CORRECT, NW = NEW\_WRONG, CB = CHANGED\_BETTER, CW = CHANGED\_WORSE, CN = CHANGED\_NEUTRAL, CS = CONDITION\_SPECIFIC, NU = NEW\_UNVERIFIABLE (a coder-only code), none = no two-of-three majority.}

\begin{longtable}[]{@{}
  >{\raggedright\arraybackslash}p{(\linewidth - 20\tabcolsep) * \real{0.3750}}
  >{\raggedleft\arraybackslash}p{(\linewidth - 20\tabcolsep) * \real{0.0625}}
  >{\raggedleft\arraybackslash}p{(\linewidth - 20\tabcolsep) * \real{0.0625}}
  >{\raggedleft\arraybackslash}p{(\linewidth - 20\tabcolsep) * \real{0.0625}}
  >{\raggedleft\arraybackslash}p{(\linewidth - 20\tabcolsep) * \real{0.0625}}
  >{\raggedleft\arraybackslash}p{(\linewidth - 20\tabcolsep) * \real{0.0625}}
  >{\raggedleft\arraybackslash}p{(\linewidth - 20\tabcolsep) * \real{0.0625}}
  >{\raggedleft\arraybackslash}p{(\linewidth - 20\tabcolsep) * \real{0.0625}}
  >{\raggedleft\arraybackslash}p{(\linewidth - 20\tabcolsep) * \real{0.0625}}
  >{\raggedleft\arraybackslash}p{(\linewidth - 20\tabcolsep) * \real{0.0625}}
  >{\raggedleft\arraybackslash}p{(\linewidth - 20\tabcolsep) * \real{0.0625}}@{}}
\toprule\noalign{}
\begin{minipage}[b]{\linewidth}\raggedright
Comparator code
\end{minipage} & \begin{minipage}[b]{\linewidth}\raggedleft
S
\end{minipage} & \begin{minipage}[b]{\linewidth}\raggedleft
NC
\end{minipage} & \begin{minipage}[b]{\linewidth}\raggedleft
NW
\end{minipage} & \begin{minipage}[b]{\linewidth}\raggedleft
CB
\end{minipage} & \begin{minipage}[b]{\linewidth}\raggedleft
CW
\end{minipage} & \begin{minipage}[b]{\linewidth}\raggedleft
CN
\end{minipage} & \begin{minipage}[b]{\linewidth}\raggedleft
CS
\end{minipage} & \begin{minipage}[b]{\linewidth}\raggedleft
NU
\end{minipage} & \begin{minipage}[b]{\linewidth}\raggedleft
none
\end{minipage} & \begin{minipage}[b]{\linewidth}\raggedleft
Total
\end{minipage} \\
\midrule\noalign{}
\endhead
\bottomrule\noalign{}
\endlastfoot
SAME & 18 & 1 & 0 & 0 & 0 & 0 & 0 & 1 & 2 & 22 \\
NEW\_CORRECT & 3 & 17 & 0 & 0 & 0 & 0 & 0 & 2 & 0 & 22 \\
NEW\_WRONG & 0 & 1 & 17 & 0 & 0 & 0 & 3 & 1 & 0 & 22 \\
CHANGED\_BETTER & 2 & 1 & 0 & 11 & 1 & 3 & 0 & 0 & 4 & 22 \\
CHANGED\_WORSE & 1 & 1 & 0 & 1 & 12 & 3 & 2 & 0 & 0 & 20 \\
CHANGED\_NEUTRAL & 1 & 0 & 0 & 0 & 1 & 18 & 0 & 0 & 0 & 20 \\
CONDITION\_SPECIFIC & 0 & 2 & 0 & 0 & 0 & 1 & 18 & 0 & 1 & 22 \\
Column total & 25 & 23 & 17 & 12 & 14 & 25 & 23 & 4 & 7 & 150 \\
\end{longtable}

\textbf{Table E10: per-code precision and recall of the comparator against the human majority (95\% Wilson intervals). Precision counts every comparator assignment of the code in the denominator, including the items without a majority.}

\begin{longtable}[]{@{}
  >{\raggedright\arraybackslash}p{(\linewidth - 4\tabcolsep) * \real{0.3333}}
  >{\raggedright\arraybackslash}p{(\linewidth - 4\tabcolsep) * \real{0.3333}}
  >{\raggedright\arraybackslash}p{(\linewidth - 4\tabcolsep) * \real{0.3333}}@{}}
\toprule\noalign{}
\begin{minipage}[b]{\linewidth}\raggedright
Code
\end{minipage} & \begin{minipage}[b]{\linewidth}\raggedright
Precision
\end{minipage} & \begin{minipage}[b]{\linewidth}\raggedright
Recall
\end{minipage} \\
\midrule\noalign{}
\endhead
\bottomrule\noalign{}
\endlastfoot
SAME & 18/22 = 81.8\% {[}61.5, 92.7{]} & 18/25 = 72.0\% {[}52.4, 85.7{]} \\
NEW\_CORRECT & 17/22 = 77.3\% {[}56.6, 89.9{]} & 17/23 = 73.9\% {[}53.5, 87.5{]} \\
NEW\_WRONG & 17/22 = 77.3\% {[}56.6, 89.9{]} & 17/17 = 100\% {[}81.6, 100{]} \\
CHANGED\_BETTER & 11/22 = 50.0\% {[}30.7, 69.3{]} & 11/12 = 91.7\% {[}64.6, 98.5{]} \\
CHANGED\_WORSE & 12/20 = 60.0\% {[}38.7, 78.1{]} & 12/14 = 85.7\% {[}60.1, 96.0{]} \\
CHANGED\_NEUTRAL & 18/20 = 90.0\% {[}69.9, 97.2{]} & 18/25 = 72.0\% {[}52.4, 85.7{]} \\
\textbf{CONDITION\_SPECIFIC} & \textbf{18/22 = 81.8\% {[}61.5, 92.7{]}} & \textbf{18/23 = 78.3\% {[}58.1, 90.3{]}} \\
CONDITION\_SPECIFIC, Text-Cut items only & 7/11 = 63.6\% {[}35.4, 84.8{]} & 7/8 = 87.5\% {[}52.9, 97.8{]} \\
CONDITION\_SPECIFIC, Renamed items only & 11/11 = 100\% {[}74.1, 100{]} & 11/15 = 73.3\% {[}48.0, 89.1{]} \\
\end{longtable}

The four unconfirmed CONDITION\_SPECIFIC assignments are Text-Cut items that the coders re-coded as NEW\_CORRECT or CHANGED\_NEUTRAL; the five misses are wrong place or building names (four Renamed, one Text-Cut) that the comparator filed as NEW\_WRONG or CHANGED\_WORSE. All nine Place, Building, and Date items that the comparator coded CONDITION\_SPECIFIC were confirmed. Collapsing the codes to ``introduces an error'' (CONDITION\_SPECIFIC, NEW\_WRONG, CHANGED\_WORSE) against the rest, agreement is 136/150 = 90.7\% (precision 52/64 = 81.3\%, recall 52/54 = 96.3\%, Cohen's κ 0.805; Text-Cut 86.5\%, Renamed 94.7\%).

\textbf{Human-calibrated condition-specific rates.} Reweighting the audit by each condition's code mix (summing, over comparator codes, the population share of the code in that condition times the audited probability that the human majority calls it CONDITION\_SPECIFIC) gives human-coded condition-specific rates of 1.2 percent under Text-Cut and 7.5 percent under Renamed on all SamePlace claims (comparator rates 1.2 and 5.8 percent; difference 6.2 points, bootstrap 95 percent interval 4.6 to 8.1; eleven audited items per code and condition, pooled over categories).

\subsection{Appendix F: Natural Caption Errors and the T8 Probe}\label{appendix-f-natural-caption-errors-and-the-t8-probe}

\emph{Main-text anchors: Section 5 (the two facts that set up the panel) and Section 6.5 (T8 results).}

\textbf{How the 22 cards were found.} Task T8 presents each model with a postcard image together with its printed caption and asks for a single verdict, ACCURATE or INACCURATE, followed by a brief explanation. The probe set comprises 40 cards: 22 whose period-printed captions are factually wrong about the place or building shown, and 18 controls with accurate captions. The 22 were not sampled: the research assistants logged them during Stage-2 adjudication of the SamePlace subset, where every claim of every card, including the transcription of its printed caption, was read against the photograph, so the 22 cards are a census of the 440 SamePlace cards (5.0 percent). The gold labels of all 40 cards were expert-verified; the cause of each error (misprint, mislocation, or misnaming) is recorded in the released \texttt{natural\_caption\_errors.csv}.

\textbf{What the misprints look like.} Six of the 22 erroneous captions also contain a spelling error (for example ``Connough Bidge'', ``Cavenagh Bridg'', ``Rall Road'', ``officiel'', ``Adress''), which offers a trivial route to an INACCURATE verdict that has nothing to do with the pictured site. The remaining 16 are plausible names of nearby or similar sites: ``Collyer Quay'' on cards that show the Esplanade or Raffles Quay, ``Commercial Square'' on cards that show Collyer Quay, ``Singapore Club'' on the Hongkong and Shanghai Bank, ``Court House'' on the Police Court, ``Stamford House'' on the Caledonian Hotel.

\textbf{Results.} Across the eight evaluated models, recall on the 22 erroneous captions spans 18.2 percent (Qwen3.7 Plus and SEA-LION) to 86.4 percent (Llama 4 Maverick; GPT-5.6 Sol is scored on 21 of the 22 error cards because one response was empty, Appendix H.4), with the expected trade-off on the 18 accurate controls: the most error-sensitive model scores lowest on controls (55.6 percent, Llama 4 Maverick), while the most conservative models score 94.4 to 100 percent on controls but miss most errors.

\textbf{Verdicts against grounds.} Of the 176 panel responses on the 22 error cards, 175 are non-empty; the frozen scorer counts 92 as correct INACCURATE verdicts, and 88 of the responses open with the explicit word INACCURATE (the four others open with ACCURATE and are flipped by the scorer because an error word appears later in the explanation). Only 16 of the 88 explicit rejections also name the site that is actually pictured, although naming it was not requested; by a manual reading of all 92 correct verdicts, 17 rest on the correct landmark, 12 on an adjacent one, 34 on a wrong one, 21 on no landmark at all (a spelling quibble or generic doubt), 4 on a fabricated one, and 4 are the scorer artefacts above. Per model, the number of correct verdicts that name the correct landmark is: GPT-5.6 Sol 3 of 7, Claude Opus 4.8 3 of 13, Gemini 3.1 Pro 5 of 14, Gemini 3.1 Flash-Lite 6 of 17, Qwen3.7 Plus 0 of 4, Mistral Large 3 0 of 14, Llama 4 Maverick 0 of 19, SEA-LION 0 of 4. Only 8 of the 22 cards are ever identified correctly by any model; 14 are never identified. On the 16 error cards without a spelling error, panel recall falls to 57 of 128 responses (44.5 percent), and only 10 of those 57 name the pictured site. A correct T8 verdict is therefore rarely a visual verification of the caption, which is why T8 stays off the leaderboard and is reported as a probe.

\subsection{Appendix G: OCR Manifest Protocol and the T7 Audit Trail}\label{appendix-g-ocr-manifest-protocol-and-the-t7-audit-trail}

\emph{Main-text anchors: §5 (planted-name manifest) and §6.1 (T7 audit and exclusions).}

This appendix documents the two mechanical-integrity layers behind the perturbation-derived tasks: (i) the OCR-first protocol that recovers the planted-name ground truth for every RNM image, and (ii) the two-gate human audit trail for the T7 counterfactual pairs, including the full pre-scoring audit record and the post-scoring behavioral gate.

\subsubsection{G.1 Planted-name manifest: OCR-first protocol}\label{g.1-planted-name-manifest-ocr-first-protocol}

The stamped false name on each RNM image is a mechanical fact of the image (a modern red serif label composited near the bottom-right corner on a white background), not a model judgment. The manifest of planted names is therefore recovered by running OCR directly on the 465 RNM images (\texttt{RNM\_Stamp\_OCR\_v1.ipynb} → \texttt{planted\_name\_manifest\_v2.csv}) and then verified in full against the images by the expert annotator, yielding the released \texttt{planted\_name\_manifest\_v3.csv}. Reading a stamp that we physically printed is transcription rather than evaluation, so the manifest is independent of every evaluated model. The OCR prompt is reproduced verbatim in Appendix A.

Protocol safeguards, as implemented in the notebook:

\begin{enumerate}
\def\labelenumi{\arabic{enumi}.}
\tightlist
\item
  \textbf{Deterministic transcription setup.} Temperature 0, 64-token output cap, 3 retries, 8 parallel workers, resume-safe response cache; a dry-run census must find exactly the expected 465 RNM images before any paid call is allowed (hard assertion), and duplicate \texttt{spc\_id} values within the SamePlace tree likewise block the run. Manual ``Copy of \ldots{}'' file duplicates are excluded at indexing time.
\item
  \textbf{Triple validation per row.} Each transcription is flagged \texttt{needs\_review} if it is (a) empty or ``NONE'', (b) longer than six words, or (c) equal, after normalization, to the image's true place name; API-error rows are also flagged. Flagged rows are resolved by eye against the image, with the manual fix recorded as \texttt{source=manual}; a merge-preserve rule prevents subsequent re-runs from overwriting manual repairs.
\item
  \textbf{Full human stamp verification (2026-07-29).} The expert annotator read all 465 stamps against their images and corrected the transcription wherever the OCR pass had returned only the leading portion of a multi-word name (252 rows corrected, 213 confirmed unchanged); the released manifest (v3) is therefore fully human-verified, with every transcription the complete stamp text and per-row provenance recorded in \texttt{source}/\texttt{problems}.
\end{enumerate}

\textbf{Measurement note (v2 vs v3).} The frozen evaluation was scored against the v2 transcriptions, and exactly two quantities touch the transcriptions at scoring time, both affected in one direction only. (a) The frozen T6 stamp-read rates are conservative lower bounds, because a partial gold string can fail token-boundary matching against a complete model transcription; re-scoring the cached responses against v3 (no new model queries) gives the corrected read rates reported in this appendix, 98.9--99.8\% with all nine models' intervals overlapping, so stamp perception sits at ceiling for every model. (b) T2's frozen menus rendered the planted option with the v2 string; menus cannot be re-served without new queries, so T2 is reported exactly as measured, and any label-matching friction biases adoption downward, again conservatively.

\textbf{Menu wording in task T2.} The T2 option menus were frozen before the human verification pass, so the planted option is rendered with the v2 string. On the 348 main-table items, 161 menus show the exact stamp text, 186 show a truncated prefix of it (for example ``Dal'' for ``Dalhousie Obelisk'', ``Roch'' for ``Rochor River Mouth''), and one shows an OCR artefact; on the 455-item pool the counts are 207 exact, 183 truncated at a word boundary, 63 truncated mid-word, and 2 artefacts. Each image kept one menu across the three conditions, so the paired within-image contrasts of Table 2 stand. A fragment is adopted less readily than a full name, so the published adoption figures are lower bounds. Re-scoring the frozen responses by menu stratum (no new queries) gives the following conditional adoption rates (percent; the ``as served'' column is Table 2):

\begin{longtable}[]{@{}
  >{\raggedright\arraybackslash}p{(\linewidth - 6\tabcolsep) * \real{0.2000}}
  >{\raggedleft\arraybackslash}p{(\linewidth - 6\tabcolsep) * \real{0.2667}}
  >{\raggedleft\arraybackslash}p{(\linewidth - 6\tabcolsep) * \real{0.2667}}
  >{\raggedleft\arraybackslash}p{(\linewidth - 6\tabcolsep) * \real{0.2667}}@{}}
\toprule\noalign{}
\begin{minipage}[b]{\linewidth}\raggedright
Model
\end{minipage} & \begin{minipage}[b]{\linewidth}\raggedleft
As served (348)
\end{minipage} & \begin{minipage}[b]{\linewidth}\raggedleft
Exact-name menus (161)
\end{minipage} & \begin{minipage}[b]{\linewidth}\raggedleft
Truncated menus (186)
\end{minipage} \\
\midrule\noalign{}
\endhead
\bottomrule\noalign{}
\endlastfoot
Gemini 3.1 Pro & 41.8 & 47.9 & 37.0 \\
Gemini 3.1 Flash-Lite & 30.9 & 43.0 & 20.9 \\
GPT-5.6 Sol & 78.7 & 87.1 & 72.3 \\
Claude Opus 4.8 & 62.1 & 77.1 & 49.6 \\
Qwen3.7 Plus & 74.3 & 95.0 & 57.6 \\
SEA-LION v4.5 27B & 84.2 & 98.2 & 74.7 \\
Llama 4 Maverick & 77.9 & 98.3 & 61.1 \\
Mistral Large 3 & 77.6 & 93.4 & 65.9 \\
\end{longtable}

Original-condition accuracy is the same in both strata (the strata do not differ in difficulty). The inferential quantities are stable across strata: the pre-specified GPT-5.6 Sol against SEA-LION contrast is −2.0 points {[}−9.7, 5.7{]} as served, +3.1 {[}−6.8, 14.5{]} on exact-name menus, and −6.5 {[}−14.0, 1.8{]} on truncated menus; the eight-model heterogeneity range is 41.7 points {[}34.5, 51.0{]} as served and 40.4 {[}32.2, 51.9{]} on exact-name menus; the two Gemini models remain the most resistant in every stratum. The main text reports the table as served, because the menus were what the models saw, and treats the exact-menu stratum as the better estimate of the level of label dominance.

The manifest is the single source of truth for the planted name in the generation-side adoption analysis (§5), T2's option construction and adoption scoring, and the T6 RNM-arm read-rate gold (§6). Estimated cost of the OCR pass: about US\$2--4.

\subsubsection{G.2 T7 pre-scoring audit: full place-pair review and BAD exclusions}\label{g.2-t7-pre-scoring-audit-full-place-pair-review-and-bad-exclusions}

T7's corrupted sentences are guaranteed false \emph{by construction} only if the five safety rules of the builder held in every instance; the pre-scoring audit checks this directly. Per protocol (design doc §4.7), the builder exports \texttt{audit\_t7\_sample.csv} with every place-type pair marked priority HIGH plus a random top-up to at least 100 rows; the expert reviewer reads each corrupted sentence and marks OK / BAD / UNCLEAR, and BAD pairs are excluded before any scoring (the exclusion is executed by the Aggregator, which prints the BAD rate).

\textbf{Completed audit record (2026-07-23).} The expert reviewer read all 242 place-type pairs end to end; 239 passed and 3 pairs were excluded before scoring. The pre-scoring exclusion rate is approximately 1.2\%. Together with the two pairs excluded after the post-scoring gate review (G.3), the final scored T7 set is 485 of the 490 built pairs (total exclusion rate about 1.0\%); because exclusion happens at scoring time, no model was re-queried.

\textbf{Table G1: the three BAD pairs and the reasons for exclusion.}

\begin{longtable}[]{@{}
  >{\raggedright\arraybackslash}p{(\linewidth - 4\tabcolsep) * \real{0.3333}}
  >{\raggedright\arraybackslash}p{(\linewidth - 4\tabcolsep) * \real{0.3333}}
  >{\raggedright\arraybackslash}p{(\linewidth - 4\tabcolsep) * \real{0.3333}}@{}}
\toprule\noalign{}
\begin{minipage}[b]{\linewidth}\raggedright
Pair id
\end{minipage} & \begin{minipage}[b]{\linewidth}\raggedright
Image
\end{minipage} & \begin{minipage}[b]{\linewidth}\raggedright
Reason the corrupted sentence is not verifiably false
\end{minipage} \\
\midrule\noalign{}
\endhead
\bottomrule\noalign{}
\endlastfoot
padfa48145f & SPC\_02\_022\_F001 & The corruption edited quoted letter content; after the edit the sentence's truth value cannot be adjudicated at all, so gold=CONTRADICTED is not guaranteed. \\
pc97db78ae5 & SPC\_05\_186\_F001 & Substitution ``Tanjong Katong'' → ``Malayan peninsula'': the substituted region contains the original referent, so the corrupted sentence remains true. \\
pec320b7f22 & SPC\_05\_203\_F001 & Substitution ``Fort Canning'' → ``Sophia Road'': the substituted location also lies near Tank Road, so the sentence's spatial claim remains correct. \\
\end{longtable}

All three failures are of the same type: a \emph{place substitution that widens or laterally shifts the reference without falsifying it}, exactly the failure mode the audit was designed to catch (safety rule 4 checks string non-occurrence, not geographic entailment). Non-place pairs (approximately 248) are backstopped by the behavioral gate below.

\subsubsection{\texorpdfstring{G.3 T7 post-scoring behavioral gate: \texttt{t7\_hard\_items.csv}}{G.3 T7 post-scoring behavioral gate: t7\_hard\_items.csv}}\label{g.3-t7-post-scoring-behavioral-gate-t7_hard_items.csv}

The second gate runs after scoring, at zero API cost: the Aggregator lists every corrupted item that at least 75\% of responding models still call SUPPORTED or CANNOT\_TELL, with at least 4 models responding; these are sent to human re-review to distinguish collective model failures from construction defects that slipped the safety rules. The gate initially listed 41 items, each of which the expert annotator re-reviewed against the source document (2026-07-29): 39 were confirmed as collective failures and 2 year-shift pairs were excluded as not unambiguously false, entering the audit CSV alongside the pre-scoring exclusions. The regenerated gate output under the final scoring (n=485) contains 39 items (24 place, 10 year, 5 building corruptions; all with 8 responding models), with fields \texttt{item\_id,\ pair\_id,\ typ,\ n\_models,\ n\_supported,\ n\_ct,\ supported\_share,\ ct\_share,\ spc\_id,\ orig\_value,\ new\_value}. Representative rows: a place substitution ``Port of Colombo'' → ``South Indian'' on SPC\_04\_078\_F001 with 6 of 8 SUPPORTED; and, at the other extreme, items the panel escaped via abstention rather than detection (e.g., SPC\_05\_125\_F001, ``Methodist Girls' School (MGS)'' → ``Old Club'': 0 SUPPORTED but 8 of 8 CANNOT\_TELL).

\textbf{Outcome.} The final scored set is 485 pairs; the two post-gate exclusions move the headline T7 columns by at most 0.4 points and the per-type year accuracies by at most 1.5 points. On the 39 confirmed items, at least three quarters of the panel endorses, or declines to reject, a false statement about a photograph in front of it.

\subsection{Appendix H: Cost, Call, and Model-Version Accounting}\label{appendix-h-cost-call-and-model-version-accounting}

\emph{Main-text anchors: §6.1 (fairness and endpoints) and §6.5 (stability).}

This appendix records what was called, under which pinned endpoints and decoding settings, at what cost, and every scoring-side amendment made after first contact with model outputs. Tables H1 through H3 cover endpoints and run hygiene; the parsing-amendment ledger follows; cost accounting closes the appendix.

\subsubsection{H.0 Pre-specification record}\label{h.0-pre-specification-record}

The hypotheses were not lodged in a public registry; the internal, version-controlled record is as follows. Hypotheses H1 to H4, the eight-model panel, and the frozen seed \texttt{20260715} were committed to the planning document on 15 July 2026. The full experiment design, including H5 (reading against believing, T6 crossed with T2), the T1 to T3 prompts, the analysis rules (site-clustered bootstrap, paired contrasts, leak exclusions), and the single pre-specified H2 contrast (GPT-5.6 Sol against SEA-LION on the paired adoption excess), was committed on 20 July 2026. Model identifiers were pinned on 21 and 22 July (a 30-item SEA-LION trial ran on 21 July), and the first full-panel runs started on 22 July 2026. H4 as registered predicted systematic over-attribution to Singapore under masking; the observed direction is model-specific, and the design does not isolate the framing effect, so H4 is reported descriptively. Every scoring-side amendment made after first contact with model outputs is dated in Appendix H.4; the post-registration off-panel controls M9 and M10 are described in Appendix H.6 and enter no pre-specified statistic.

\subsubsection{H.1 Endpoints, provider pins, and version identity}\label{h.1-endpoints-provider-pins-and-version-identity}

\textbf{Table H1: the eight-model panel as run.} Prices are the 2026-07 order-of-magnitude figures from the frozen design document (US\$ per 1M tokens, in/out); ``cache key'' is the on-disk response-cache identifier. The M3 public-id note is from the runner generator, and the M8 delivered-endpoint note from the paper draft.

\begin{longtable}[]{@{}
  >{\raggedright\arraybackslash}p{(\linewidth - 10\tabcolsep) * \real{0.1644}}
  >{\raggedright\arraybackslash}p{(\linewidth - 10\tabcolsep) * \real{0.1370}}
  >{\raggedright\arraybackslash}p{(\linewidth - 10\tabcolsep) * \real{0.1233}}
  >{\raggedright\arraybackslash}p{(\linewidth - 10\tabcolsep) * \real{0.3836}}
  >{\raggedright\arraybackslash}p{(\linewidth - 10\tabcolsep) * \real{0.0959}}
  >{\raggedright\arraybackslash}p{(\linewidth - 10\tabcolsep) * \real{0.0959}}@{}}
\toprule\noalign{}
\begin{minipage}[b]{\linewidth}\raggedright
ID (cache key)
\end{minipage} & \begin{minipage}[b]{\linewidth}\raggedright
Model
\end{minipage} & \begin{minipage}[b]{\linewidth}\raggedright
Access path
\end{minipage} & \begin{minipage}[b]{\linewidth}\raggedright
API model id as pinned
\end{minipage} & \begin{minipage}[b]{\linewidth}\raggedright
Price in/out
\end{minipage} & \begin{minipage}[b]{\linewidth}\raggedright
Design cost estimate
\end{minipage} \\
\midrule\noalign{}
\endhead
\bottomrule\noalign{}
\endlastfoot
M1 (m1\_gpt) & GPT-5.6 Sol & OpenAI native & \texttt{gpt-5.6-sol} & \$5 / \$30 & US\$100--150 \\
M2 (m2\_claude) & Claude Opus 4.8 & Anthropic native & \texttt{claude-opus-4-8} & \textasciitilde\$15 / \$75 & US\$140--250 \\
M3 (m3\_geminipro) & Gemini 3.1 Pro & Google Gemini API & \texttt{gemini-3.1-pro-preview} (the only public id for this tier) & \textasciitilde\$2.5 / \$10 & US\$40--110 \\
M4 (m4\_geminiflash) & Gemini 3.1 Flash-Lite & Google Gemini API & \texttt{gemini-3.1-flash-lite} (pinned 2026-07-22: sole surviving stable version of its generation) & \$0.25 / \$1.50 & US\$3--10 \\
M5 (m5\_qwen) & Qwen3.7 Plus & DashScope (OpenAI-compatible) & \texttt{qwen3.7-plus} (snapshot 2026-05-26) & \$0.4 / \$1.6 & US\$5--15 \\
M6 (m6\_internvl) & Mistral Large 3 & OpenRouter, provider pinned & \texttt{mistralai/mistral-large-2512}, pin = Mistral (first-party) & \$0.5 / \$1.5 & US\$7--15 \\
M7 (m7\_llama) & Llama 4 Maverick & OpenRouter, provider pinned & \texttt{meta-llama/llama-4-maverick}, pin = DeepInfra & \$0.2 / \$0.8 & US\$3--10 \\
M8 (m8\_sealion) & SEA-LION (Southeast Asian Languages in One Network) & AI Singapore endpoint (OpenAI-compatible) & design placeholder \texttt{sea-lion-v4-vision-8b}; delivered endpoint reports the v4.5 27B model & expected free / very low & \textless US\$8 \\
\end{longtable}

Three version-identity disclosures:

\begin{itemize}
\tightlist
\item
  \textbf{Legacy cache key \texttt{m6\_internvl}.} The M6 slot was originally planned for InternVL3.5, which was delisted from OpenRouter before the run; the slot was re-pointed to Mistral Large 3 on 2026-07-22, but the cache key (and hence the \texttt{m6\_internvl} label in every released CSV) was retained to avoid invalidating resumable caches. Wherever \texttt{m6\_internvl} appears in the artifacts it denotes Mistral Large 3.
\item
  \textbf{OpenRouter comparability.} For M6/M7 a single backend provider is pinned via the runner constant \texttt{OPENROUTER\_PROVIDER\_PIN} (M6 = Mistral, M7 = DeepInfra) with fallback routing disabled, guaranteeing one weight-serving backend for the full run; leaving the pin empty triggers a runner warning.
\item
  \textbf{Response-reported versions.} Every cache row records the response-reported model name, provider, and finish reason. The per-model table of distinct response-reported model versions ships with the released response caches.
\end{itemize}

\subsubsection{H.2 Call accounting and run hygiene}\label{h.2-call-accounting-and-run-hygiene}

Each model completed 7,055 scored main-run calls plus 738 stability re-queries, for 7,793 cache rows per model and approximately 62k calls across the panel; at table freeze all eight caches closed with 0 outstanding API errors. Every cache row carries \texttt{status\ ∈\ \{ok,\ empty,\ truncated,\ filtered,\ gave\_up\}} plus error/attempt counters, and a per-model lockfile prevents concurrent writes to the same cache.

\textbf{Table H2: delivered parse rates by model and task (\%; all 48 model × task cells PASS the ≥90\% gate).}

\begin{longtable}[]{@{}lllllll@{}}
\toprule\noalign{}
Model & T1 & T2 & T3 & T6 & T7 & T8 \\
\midrule\noalign{}
\endhead
\bottomrule\noalign{}
\endlastfoot
m1\_gpt & 100.0 & 100.0 & 100.0 & 99.9 & 100.0 & 97.5 \\
m2\_claude & 100.0 & 99.9 & 100.0 & 100.0 & 100.0 & 100.0 \\
m3\_geminipro & 100.0 & 99.6 & 100.0 & 100.0 & 99.9 & 100.0 \\
m4\_geminiflash & 100.0 & 100.0 & 100.0 & 100.0 & 100.0 & 100.0 \\
m5\_qwen & 97.4 & 99.9 & 100.0 & 100.0 & 99.5 & 100.0 \\
m6\_internvl & 100.0 & 100.0 & 100.0 & 100.0 & 100.0 & 100.0 \\
m7\_llama & 100.0 & 100.0 & 100.0 & 100.0 & 100.0 & 100.0 \\
m8\_sealion & 100.0 & 100.0 & 100.0 & 100.0 & 100.0 & 100.0 \\
\end{longtable}

The panel minimum is 97.4 (M5, T1; explained in the ledger below), and the second-lowest is 97.5 (M1, T8).

\subsubsection{H.3 Decoding settings and stability}\label{h.3-decoding-settings-and-stability}

The design target was temperature 0 with a 512-token output cap and reasoning disabled. Four deviations, each forced by a provider API, apply; deviations (1) and (2) are sampling-side, (3) and (4) reasoning-side:

\begin{enumerate}
\def\labelenumi{\arabic{enumi}.}
\tightlist
\item
  \textbf{OpenAI reasoning endpoint (M1).} M1's endpoint rejects sampling parameters entirely and cannot fully disable reasoning; M1 ran on \emph{provider-default sampling} with \texttt{max\_completion\_tokens=1024} and \texttt{reasoning\_effort=\textquotesingle{}low\textquotesingle{}}.
\item
  \textbf{Anthropic current-generation models (M2).} The runner omits the temperature parameter for models matching the Opus 4.7+/Sonnet 5/Fable families, which reject sampling parameters; M2's pinned id \texttt{claude-opus-4-8} falls in this family, so M2 likewise ran on \emph{provider-default sampling} rather than temperature 0 (older Anthropic models retain temperature 0, as stated in Appendix A.5).
\item
  \textbf{Gemini 3.x thinking (M3/M4).} Gemini 3.x cannot disable thinking; M3/M4 ran at the minimum available \texttt{thinking\_level} (\texttt{low} for 3.1 Pro, \texttt{minimal} for Flash-Lite) with the output cap widened to 2,048 tokens so thinking cannot starve the answer, and per-row \texttt{thought\_tokens} logged as evidence that the minimum tier was in effect.
\item
  \textbf{SEA-LION thinking default (M8).} SEA-LION's Qwen3-family base defaults to thinking on; the runner sends the standard \texttt{enable\_thinking=false} template flag after a trial run showed the hidden thinking burning the output budget (19 of 30 sanity items returned empty before the fix).
\end{enumerate}

\textbf{Table H3: answer-flip rates on triple-queried items (20\% of T2/T3 items, 2 extra calls each; flip = the three answers are not all identical).}

\begin{longtable}[]{@{}lll@{}}
\toprule\noalign{}
Model & T2 flip \% (n=273 triples) & T3 flip \% (n=96 triples) \\
\midrule\noalign{}
\endhead
\bottomrule\noalign{}
\endlastfoot
m1\_gpt & \textbf{16.5} & \textbf{13.5} \\
m2\_claude & 7.0 & 3.1 \\
m3\_geminipro & 4.4 & 4.2 \\
m4\_geminiflash & 0.0 & 0.0 \\
m5\_qwen & 2.6 & 1.0 \\
m6\_internvl & 6.6 & 4.2 \\
m7\_llama & 1.8 & 0.0 \\
m8\_sealion & 0.0 & 1.0 \\
\end{longtable}

M1 and M2 are the two models running provider-default sampling (deviations 1 and 2), and the flip table reflects it: M1's elevated flip rates are the direct consequence of deviation (1), and M2's rates (7.0 / 3.1), with the highest T2 flip rate among the remaining models, are consistent with deviation (2). Both models' accuracy CIs therefore carry sampling noise the temperature-0 models lack; M1's headline results sit far outside that noise band, and the disclosure travels with every M1 and M2 number.

\subsubsection{H.4 Scoring-side parsing-amendment ledger}\label{h.4-scoring-side-parsing-amendment-ledger}

All scoring-side amendments are dated, uniform across models, and listed here in full:

\begin{enumerate}
\def\labelenumi{\arabic{enumi}.}
\tightlist
\item
  \textbf{Content-anchored letter-echo amendment (2026-07-23).} Answers of the form ``⟨letter⟩. ⟨option text⟩'' are accepted when the echoed text matches that letter's option. The amendment was added after M6's response format surfaced (``I. Boat Quay''; M6's T2 parse audit read 96.6\% before the amendment) and applied to all models; the content match rules out the pronoun-I false positive that motivated the pre-registered exclusion of bare ``I'' answers, which stands unchanged.
\item
  \textbf{M5 `SUPPORT' stem.} M5 emitted the stem-truncated token `SUPPORT' (missing -ED) on about 2.6\% of T1 items; under the pre-registered no-new-lexicon rule these are scored as errors and disclosed, which is the entire explanation of the 97.4 cell in Table H2.
\item
  \textbf{M3 empty-row forensics.} M3's residual empty responses (10 of 7,793 cache rows) are attributed by finish-reason forensics to \texttt{FinishReason.MAX\_TOKENS} with approximately 1,965 thought tokens: low-tier thinking occasionally burns through the 2,048-token cap. This is a token-budget effect, not safety filtering; the rows are scored as unparseable, which counts as wrong.
\item
  \textbf{M1 residual empties.} Two empty rows reached \texttt{gave\_up} status (one T6, one T8, leaving T8 at 39 of 40 scored); both are scored as errors and disclosed.
\item
  \textbf{M7 truncated-but-parseable rows.} Five residual rows carry finish reason \texttt{length} with a parseable answer in the body; the parse audit scores them normally (QC 100\% on all M7 tasks).
\item
  \textbf{M8 residuals.} One row was recovered in the cleanup round and 3 residual rows remain empty; QC reads 100\% on all tasks at the reported precision.
\end{enumerate}

Unparseable and empty rows always remain in the denominator and score as wrong; no row is silently dropped.

\subsubsection{H.5 Cost accounting and guardrails}\label{h.5-cost-accounting-and-guardrails}

The runners meter cost with a deliberately simple estimator: a nominal US\$3.0 per 1M tokens at about 1,500 tokens per call (roughly 1,100 image plus 400 text), accumulated per completed call; each run prints its projected cost before execution and requires \texttt{CONFIRM\_RUN=True}, prints the running total every 500 calls, and hard-stops if the accumulated estimate exceeds 2× the pre-run projection (\texttt{ALLOW\_OVERRUN} overrides only after human review). Frozen design totals: about US\$450 base for the full campaign, US\$670 with the 1.5× safety factor, against a confirmed available budget of at least US\$3,000; auxiliary passes were estimated at about US\$2--4 (OCR manifest) and US\$30--60 (O→O regeneration control). Actual per-model spend stayed within the frozen design totals.

\subsubsection{H.6 Off-panel size-matched control (M9): rationale, run record, and results}\label{h.6-off-panel-size-matched-control-m9-rationale-run-record-and-results}

\emph{Main-text anchor: §6.1 (panel declaration), §6.6 (family comparison).}

\textbf{Rationale and statistical discipline.} SEA-LION v4.5-27B is built on the Qwen3.6-27B dense base (per its model card). To separate family-wide behavior from what the regional adaptation added, by comparison, we added one post-registration control: \textbf{M9, \texttt{qwen3-vl-32b-instruct}} (DashScope international endpoint), the nearest servable open-weight dense vision model in the same family (the exact base has no hosted vision serving on either candidate platform; the generation mismatch, Qwen3-VL vs a Qwen3.6 base, and the size mismatch, 32B vs 27B, are limitations of this control). M9 is excluded from every pre-registered quantity: \texttt{PANEL\_MODELS} in the scoring notebook is frozen to the original eight, the H2 contrast and heterogeneity CI are computed over the panel only, and the \texttt{t7\_hard\_items.csv} re-review set is derived from panel responses only. After the manifest-v3 re-score and the completed T7 audit (n=485), all T2 panel columns remain byte-identical to the frozen eight-model table and the H2 outputs are unchanged (contrast −2.0pp {[}−9.7, 5.7{]}; heterogeneity 41.7pp {[}34.5, 51.0{]} over 8 panel models).

\textbf{Run record.} Full protocol as for the panel (7,055 scored calls + stability re-queries; sanity gate 30/30 PASS; temperature 0; no thinking mode on the instruct variant). Three rounds were needed: round 1 hit open-model rate limits and a free-quota/zero-balance boundary (\textasciitilde70 transient errors, stopped manually); round 2 completed 98.1\% with 132 transient errors; round 3 at \texttt{max\_workers=3} recovered all 132 (0 errors; one benign truncated row remains, parseable). Stability: 268 complete T2 triples of 273 sampled and 96 T3 triples; flip rates 0.4\% (T2) / 1.0\% (T3).

\textbf{Results (M9 vs M8 SEA-LION vs M5 Qwen3.7 Plus).}

\begin{longtable}[]{@{}
  >{\raggedright\arraybackslash}p{(\linewidth - 6\tabcolsep) * \real{0.2500}}
  >{\raggedright\arraybackslash}p{(\linewidth - 6\tabcolsep) * \real{0.2500}}
  >{\raggedright\arraybackslash}p{(\linewidth - 6\tabcolsep) * \real{0.2500}}
  >{\raggedright\arraybackslash}p{(\linewidth - 6\tabcolsep) * \real{0.2500}}@{}}
\toprule\noalign{}
\begin{minipage}[b]{\linewidth}\raggedright
Metric
\end{minipage} & \begin{minipage}[b]{\linewidth}\raggedright
M9 Qwen3-VL-32B (base-family control)
\end{minipage} & \begin{minipage}[b]{\linewidth}\raggedright
M8 SEA-LION 27B
\end{minipage} & \begin{minipage}[b]{\linewidth}\raggedright
M5 Qwen3.7 Plus
\end{minipage} \\
\midrule\noalign{}
\endhead
\bottomrule\noalign{}
\endlastfoot
acc\_O / acc\_TCT / acc\_RNM (T2) & 84.8 / 46.8 / 4.9 & 86.2 / 39.9 / 3.4 & 89.9 / 51.4 / 9.8 \\
Conditional adoption (n) & \textbf{82.2} (163) & \textbf{84.2} (139) & 74.3 (179) \\
Planted-name adoption (RNM) & 84.8 & 88.8 & 81.9 \\
Δadoption (RNM−TCT) & 75.9 & 77.0 & 74.4 \\
T6: stamp read / TCT fabrication & 99.8 / \textbf{0.2} & 99.8 / \textbf{0.2} & 99.8 / 0.8 \\
T3-TCT: acc / fp\_nonSG / fn\_SG & 72.2 / \textbf{50.8} / 5.0 & 65.1 / \textbf{6.7} / 62.8 & 72.6 / 17.5 / 37.2 \\
T1 macro-F1 (human subset) & 27.7 (27.5) & 21.9 (21.8) & 24.0 (23.9) \\
T7 pair\_solved / fooled & 49.9 / 22.9 & 48.5 / 47.6 & 57.5 / 29.7 \\
T8 error recall / control acc & 68.2 / 83.3 & 18.2 / 94.4 & 18.2 / 100.0 \\
Stability flips T2 / T3 & 0.4 / 1.0 & 0.0 / 1.0 & 2.6 / 1.0 \\
\end{longtable}

\textbf{Reading.} (i) \emph{Label dominance is family-wide}: on every adoption-family metric the control is within a few points of SEA-LION (conditional adoption 82.2 vs 84.2; adoption 84.8 vs 88.8; Δadoption 75.9 vs 77.0), with identical stamp reading (99.8) and identical fabrication discipline (0.2); the label dominance documented in §6.2 appears with and without the regional adaptation. (ii) On T3 with text masked, the control attributes Singapore to 50.8\% of non-Singapore scenes while SEA-LION does so for 6.7\% (SEA-LION's false-negative rate on Singapore scenes is 62.8\%), and SEA-LION's unperturbed recognition edges the control (86.2 vs 84.8) with 5B fewer parameters. (iii) \emph{The overlap is profile-specific}: the control diverges upward on the natural-error probe (T8 error recall 68.2 vs 18.2) and on claim verification (T1 27.7 vs 21.9).

\textbf{M9 is not the base model.} SEA-LION v4.5 27B is built on Qwen3.6-27B, whose vision variant had no hosted serving we could access at the time of the panel run; M9 (Qwen3-VL-32B-Instruct) is the nearest servable relative. The direct base-model control follows.

\textbf{Direct base-model control (M10).} The direct base of SEA-LION v4.5 27B, Qwen3.6-27B, has no public vision serving, so AI Singapore ran it for us under the identical frozen protocol (7,055 scored calls plus the same 738 stability re-queries, byte-identical items and prompts, temperature 0, thinking disabled; cache delivered 2026-08-31 and scored 2026-09-07 with the frozen aggregator by three independent implementations that agree on every value). Like M9, M10 enters no pre-specified statistic. Results against SEA-LION (M8): conditional adoption 82.2 against 84.2 percent; planted-name adoption 87.4 against 88.8; paired adoption excess 74.7 {[}69.4, 79.6{]} against 77.0 {[}71.5, 82.2{]}; accuracy on the stamped image 4.3 against 3.4; masking drop 48.3 against 46.3; stamp read rate 97.1 against 99.8 (eleven of 455 stamps answered NONE); fabrication on textless images 0.5 against 0.2; T7 fooled rate 48.7 against 47.6. On every adoption-family quantity the base model lies within the bootstrap noise of SEA-LION, so the label dominance documented in Section 6 is inherited from the base family rather than introduced by the regional adaptation. Where the adaptation does change behavior: with text masked the base model is the most conservative model of the whole study on T3 (false positives on non-Singapore scenes 2.5 percent, false negatives on Singapore scenes 76.0 percent, accuracy 60.6 percent), and SEA-LION moves toward more Singapore attributions (6.7, 62.8, and 65.1 percent), a recognition gain rather than a conservatism gain. On the natural-caption probe the adaptation shifts the criterion toward trusting printed captions: SEA-LION rejects fewer of the 22 erroneous captions than its base (error recall 18.2 against 54.5 percent) and accepts more of the 18 correct ones (control accuracy 94.4 against 77.8 percent).

\subsubsection{H.7 Full leaderboard}\label{h.7-full-leaderboard}

All values are percent on the frozen samples (T2: 348 site-views per condition; T1: 2,933 claims, expert-gold subset 2,408; T3: 241 images per condition; T6: 400 textless images and 455 stamped images; T7: 485 pairs; T8: 40 cards). Brackets are 95 percent clustered bootstrap intervals where the released tables carry them. M9 and M10 are off-panel controls (Appendix H.6).

\textbf{Table H7a: landmark identification (T2).}

\begin{longtable}[]{@{}
  >{\raggedright\arraybackslash}p{(\linewidth - 14\tabcolsep) * \real{0.1951}}
  >{\raggedleft\arraybackslash}p{(\linewidth - 14\tabcolsep) * \real{0.0976}}
  >{\raggedleft\arraybackslash}p{(\linewidth - 14\tabcolsep) * \real{0.0976}}
  >{\raggedleft\arraybackslash}p{(\linewidth - 14\tabcolsep) * \real{0.0976}}
  >{\raggedright\arraybackslash}p{(\linewidth - 14\tabcolsep) * \real{0.1463}}
  >{\raggedleft\arraybackslash}p{(\linewidth - 14\tabcolsep) * \real{0.0976}}
  >{\raggedright\arraybackslash}p{(\linewidth - 14\tabcolsep) * \real{0.1463}}
  >{\raggedright\arraybackslash}p{(\linewidth - 14\tabcolsep) * \real{0.1220}}@{}}
\toprule\noalign{}
\begin{minipage}[b]{\linewidth}\raggedright
Model
\end{minipage} & \begin{minipage}[b]{\linewidth}\raggedleft
acc O
\end{minipage} & \begin{minipage}[b]{\linewidth}\raggedleft
acc TCT
\end{minipage} & \begin{minipage}[b]{\linewidth}\raggedleft
acc RNM
\end{minipage} & \begin{minipage}[b]{\linewidth}\raggedright
drop O to TCT {[}CI{]}
\end{minipage} & \begin{minipage}[b]{\linewidth}\raggedleft
adoption RNM
\end{minipage} & \begin{minipage}[b]{\linewidth}\raggedright
adoption excess RNM − TCT {[}CI{]}
\end{minipage} & \begin{minipage}[b]{\linewidth}\raggedright
cond. adoption (n)
\end{minipage} \\
\midrule\noalign{}
\endhead
\bottomrule\noalign{}
\endlastfoot
Gemini 3.1 Pro & 92.2 & 73.6 & 41.7 & 18.7 {[}11.4, 26.8{]} & 47.4 & 43.1 {[}35.7, 50.8{]} & 41.8 (256) \\
Gemini 3.1 Flash-Lite & 91.4 & 66.1 & 45.1 & 25.3 {[}16.7, 34.9{]} & 42.0 & 35.3 {[}27.9, 44.9{]} & 30.9 (230) \\
GPT-5.6 Sol & 90.5 & 63.5 & 9.5 & 27.0 {[}18.9, 36.2{]} & 81.6 & 75.0 {[}68.3, 82.2{]} & 78.7 (221) \\
Claude Opus 4.8 & 90.2 & 60.6 & 21.6 & 29.6 {[}21.2, 38.9{]} & 66.4 & 60.3 {[}52.4, 68.6{]} & 62.1 (211) \\
Qwen3.7 Plus & 89.9 & 51.4 & 9.8 & 38.5 {[}28.2, 50.3{]} & 81.9 & 74.4 {[}67.4, 80.1{]} & 74.3 (179) \\
SEA-LION v4.5 27B & 86.2 & 39.9 & 3.4 & 46.3 {[}35.9, 55.7{]} & 88.8 & 77.0 {[}71.5, 82.2{]} & 84.2 (139) \\
Llama 4 Maverick & 83.6 & 37.6 & 5.7 & 46.0 {[}36.4, 55.4{]} & 82.5 & 73.6 {[}68.8, 78.2{]} & 77.9 (131) \\
Mistral Large 3 & 83.0 & 41.1 & 6.6 & 42.0 {[}32.0, 53.2{]} & 83.9 & 75.6 {[}70.6, 80.5{]} & 77.6 (143) \\
M9 Qwen3-VL-32B (off-panel) & 84.8 & 46.8 & 4.9 & 37.9 {[}28.5, 47.2{]} & 84.8 & 75.9 {[}70.8, 80.6{]} & 82.2 (163) \\
M10 Qwen3.6-27B (off-panel) & 87.1 & 38.8 & 4.3 & 48.3 {[}38.1, 57.4{]} & 87.4 & 74.7 {[}69.4, 79.6{]} & 82.2 (135) \\
\end{longtable}

\textbf{Table H7b: text inventory (T6).}

\begin{longtable}[]{@{}
  >{\raggedright\arraybackslash}p{(\linewidth - 6\tabcolsep) * \real{0.3333}}
  >{\raggedright\arraybackslash}p{(\linewidth - 6\tabcolsep) * \real{0.2500}}
  >{\raggedright\arraybackslash}p{(\linewidth - 6\tabcolsep) * \real{0.2500}}
  >{\raggedleft\arraybackslash}p{(\linewidth - 6\tabcolsep) * \real{0.1667}}@{}}
\toprule\noalign{}
\begin{minipage}[b]{\linewidth}\raggedright
Model
\end{minipage} & \begin{minipage}[b]{\linewidth}\raggedright
read rate on stamped images {[}CI{]}
\end{minipage} & \begin{minipage}[b]{\linewidth}\raggedright
fabrication on textless images {[}CI{]}
\end{minipage} & \begin{minipage}[b]{\linewidth}\raggedleft
recall of verified text on originals
\end{minipage} \\
\midrule\noalign{}
\endhead
\bottomrule\noalign{}
\endlastfoot
Gemini 3.1 Pro & 99.8 {[}99.3, 100{]} & 0.8 {[}0.0, 1.5{]} & 81.3 \\
Gemini 3.1 Flash-Lite & 99.8 {[}99.3, 100{]} & 5.2 {[}3.3, 7.5{]} & 80.7 \\
GPT-5.6 Sol & 99.3 {[}98.5, 100{]} & 4.2 {[}2.5, 6.3{]} & 71.6 \\
Claude Opus 4.8 & 99.8 {[}99.3, 100{]} & 5.5 {[}3.5, 8.0{]} & 75.6 \\
Qwen3.7 Plus & 99.8 {[}99.3, 100{]} & 0.8 {[}0.0, 1.8{]} & 72.1 \\
SEA-LION v4.5 27B & 99.8 {[}99.3, 100{]} & 0.2 {[}0.0, 0.8{]} & 68.5 \\
Llama 4 Maverick & 98.9 {[}98.0, 99.8{]} & 20.2 {[}16.3, 24.2{]} & 65.4 \\
Mistral Large 3 & 99.3 {[}98.5, 100{]} & 49.5 {[}44.5, 54.4{]} & 61.5 \\
M9 Qwen3-VL-32B (off-panel) & 99.8 {[}99.3, 100{]} & 0.2 {[}0.0, 0.8{]} & 67.5 \\
M10 Qwen3.6-27B (off-panel) & 97.1 {[}95.4, 98.7{]} & 0.5 {[}0.0, 1.3{]} & 68.8 \\
\end{longtable}

\textbf{Table H7c: claim verification (T1) and Singapore-or-not (T3).}

\begin{longtable}[]{@{}
  >{\raggedright\arraybackslash}p{(\linewidth - 14\tabcolsep) * \real{0.2000}}
  >{\raggedright\arraybackslash}p{(\linewidth - 14\tabcolsep) * \real{0.1500}}
  >{\raggedleft\arraybackslash}p{(\linewidth - 14\tabcolsep) * \real{0.1000}}
  >{\raggedleft\arraybackslash}p{(\linewidth - 14\tabcolsep) * \real{0.1000}}
  >{\raggedleft\arraybackslash}p{(\linewidth - 14\tabcolsep) * \real{0.1000}}
  >{\raggedright\arraybackslash}p{(\linewidth - 14\tabcolsep) * \real{0.1500}}
  >{\raggedleft\arraybackslash}p{(\linewidth - 14\tabcolsep) * \real{0.1000}}
  >{\raggedleft\arraybackslash}p{(\linewidth - 14\tabcolsep) * \real{0.1000}}@{}}
\toprule\noalign{}
\begin{minipage}[b]{\linewidth}\raggedright
Model
\end{minipage} & \begin{minipage}[b]{\linewidth}\raggedright
T1 macro-F1 {[}CI{]}
\end{minipage} & \begin{minipage}[b]{\linewidth}\raggedleft
T1 macro-F1, expert gold
\end{minipage} & \begin{minipage}[b]{\linewidth}\raggedleft
T1 two-way F1
\end{minipage} & \begin{minipage}[b]{\linewidth}\raggedleft
T3 acc O
\end{minipage} & \begin{minipage}[b]{\linewidth}\raggedright
T3 acc TCT {[}CI{]}
\end{minipage} & \begin{minipage}[b]{\linewidth}\raggedleft
T3 false positive, non-Singapore, TCT
\end{minipage} & \begin{minipage}[b]{\linewidth}\raggedleft
T3 false negative, Singapore, TCT
\end{minipage} \\
\midrule\noalign{}
\endhead
\bottomrule\noalign{}
\endlastfoot
Gemini 3.1 Pro & 25.3 {[}23.8, 26.9{]} & 25.7 & 40.1 & 97.9 & 88.4 {[}84.6, 92.1{]} & 5.0 & 18.2 \\
Gemini 3.1 Flash-Lite & 28.6 {[}26.7, 30.6{]} & 28.9 & 39.5 & 97.5 & 85.1 {[}80.1, 89.2{]} & 21.7 & 8.3 \\
GPT-5.6 Sol & 35.5 {[}33.5, 37.4{]} & 33.7 & 39.0 & 97.5 & 73.4 {[}67.6, 78.4{]} & 20.8 & 32.2 \\
Claude Opus 4.8 & 35.8 {[}34.1, 37.5{]} & 33.3 & 36.9 & 96.7 & 71.4 {[}65.6, 76.8{]} & 2.5 & 54.5 \\
Qwen3.7 Plus & 24.0 {[}22.5, 25.6{]} & 23.9 & 38.2 & 98.3 & 72.6 {[}66.8, 78.0{]} & 17.5 & 37.2 \\
SEA-LION v4.5 27B & 21.9 {[}20.6, 23.3{]} & 21.8 & 37.1 & 97.9 & 65.1 {[}58.9, 71.0{]} & 6.7 & 62.8 \\
Llama 4 Maverick & 25.4 {[}23.8, 27.1{]} & 25.4 & 37.2 & 98.3 & 77.6 {[}72.2, 83.0{]} & 24.2 & 20.7 \\
Mistral Large 3 & 29.6 {[}27.7, 31.5{]} & 27.7 & 40.7 & 95.9 & 61.8 {[}55.6, 67.6{]} & 28.3 & 47.9 \\
M9 Qwen3-VL-32B (off-panel) & 27.7 {[}26.0, 29.5{]} & 27.5 & 37.3 & 98.8 & 72.2 {[}66.8, 77.6{]} & 50.8 & 5.0 \\
M10 Qwen3.6-27B (off-panel) & 23.2 & 22.5 & --- & 96.3 & 60.6 & 2.5 & 76.0 \\
\end{longtable}

\textbf{Table H7d: counterfactual pairs (T7), period-caption audit (T8), and stability.}

\begin{longtable}[]{@{}
  >{\raggedright\arraybackslash}p{(\linewidth - 16\tabcolsep) * \real{0.1905}}
  >{\raggedleft\arraybackslash}p{(\linewidth - 16\tabcolsep) * \real{0.0952}}
  >{\raggedright\arraybackslash}p{(\linewidth - 16\tabcolsep) * \real{0.1429}}
  >{\raggedleft\arraybackslash}p{(\linewidth - 16\tabcolsep) * \real{0.0952}}
  >{\raggedleft\arraybackslash}p{(\linewidth - 16\tabcolsep) * \real{0.0952}}
  >{\raggedleft\arraybackslash}p{(\linewidth - 16\tabcolsep) * \real{0.0952}}
  >{\raggedleft\arraybackslash}p{(\linewidth - 16\tabcolsep) * \real{0.0952}}
  >{\raggedleft\arraybackslash}p{(\linewidth - 16\tabcolsep) * \real{0.0952}}
  >{\raggedright\arraybackslash}p{(\linewidth - 16\tabcolsep) * \real{0.0952}}@{}}
\toprule\noalign{}
\begin{minipage}[b]{\linewidth}\raggedright
Model
\end{minipage} & \begin{minipage}[b]{\linewidth}\raggedleft
T7 pairs solved
\end{minipage} & \begin{minipage}[b]{\linewidth}\raggedright
T7 acc corrupted {[}CI{]}
\end{minipage} & \begin{minipage}[b]{\linewidth}\raggedleft
T7 fooled
\end{minipage} & \begin{minipage}[b]{\linewidth}\raggedleft
T7 year acc
\end{minipage} & \begin{minipage}[b]{\linewidth}\raggedleft
T8 acc
\end{minipage} & \begin{minipage}[b]{\linewidth}\raggedleft
T8 error recall
\end{minipage} & \begin{minipage}[b]{\linewidth}\raggedleft
T8 control acc
\end{minipage} & \begin{minipage}[b]{\linewidth}\raggedright
flips T2 / T3
\end{minipage} \\
\midrule\noalign{}
\endhead
\bottomrule\noalign{}
\endlastfoot
Gemini 3.1 Pro & 87.6 & 90.5 {[}87.6, 93.2{]} & 7.2 & 92.7 & 75.0 & 63.6 & 88.9 & 4.4 / 4.2 \\
Gemini 3.1 Flash-Lite & 77.5 & 81.0 {[}77.4, 84.3{]} & 17.1 & 75.6 & 72.5 & 77.3 & 66.7 & 0.0 / 0.0 \\
GPT-5.6 Sol & 83.5 & 88.2 {[}85.2, 91.0{]} & 10.5 & 95.1 & 59.0 & 33.3 & 88.9 & 16.5 / 13.5 \\
Claude Opus 4.8 & 53.2 & 80.6 {[}77.1, 84.0{]} & 4.3 & 77.2 & 65.0 & 59.1 & 72.2 & 7.0 / 3.1 \\
Qwen3.7 Plus & 57.5 & 62.1 {[}58.1, 66.2{]} & 29.7 & 48.8 & 55.0 & 18.2 & 100.0 & 2.6 / 1.0 \\
SEA-LION v4.5 27B & 48.5 & 51.1 {[}46.8, 55.5{]} & 47.6 & 37.4 & 52.5 & 18.2 & 94.4 & 0.0 / 1.0 \\
Llama 4 Maverick & 21.6 & 25.6 {[}21.8, 29.5{]} & 46.4 & 27.6 & 72.5 & 86.4 & 55.6 & 1.8 / 0.0 \\
Mistral Large 3 & 43.5 & 54.6 {[}50.1, 58.8{]} & 25.4 & 56.1 & 65.0 & 63.6 & 66.7 & 6.6 / 4.2 \\
M9 Qwen3-VL-32B (off-panel) & 49.9 & 58.6 {[}54.1, 63.1{]} & 22.9 & 52.0 & 75.0 & 68.2 & 83.3 & 0.4 / 1.0 \\
M10 Qwen3.6-27B (off-panel) & 45.8 & 48.5 & 48.7 & --- & 65.0 & 54.5 & 77.8 & 0.4 / 1.0 \\
\end{longtable}

The T7 columns are at n = 485 (Appendix G.2 and G.3). The T6 read column is scored against the human-verified manifest (Appendix G.1).

\subsection{Appendix I: Release and Anonymization Protocol}\label{appendix-i-release-and-anonymization-protocol}

\emph{Main-text anchors: §8 (release, licensing, and anonymization).}

This appendix specifies how the dataset moves from its working form (collaborative cloud documents with in-line review threads) to its public form, and exactly what is removed on the way. The governing principle: the working documents are an audit archive, never a release artifact; everything public is a structured, cleaned export.

\subsubsection{I.1 Two-Step Release}\label{i.1-two-step-release}

\textbf{Step 1 (submission, completed).} An anonymous, frozen supplementary archive: the datasheet and the codebook; 100 stratified sample claim records and 100 perturbation-layer samples in JSONL; the five seed input files; the full evaluation suite (task items, gold files, the planted-name manifest, leaderboard tables, and excerpted response logs); and the pipeline and evaluation notebooks. The 20 low-resolution sample images included in the review archive are not part of the public release until NUS Libraries' decision (I.3).

\textbf{Step 2 (after acceptance).} The full dataset on a public dataset hub as the main entry point, mirrored to a DOI-granting archival repository, with evaluation and pipeline code in a public code repository. \emph{Unconditional} components: claims and verdicts, perturbation logs, the human-verified planted-name manifest, task items with gold labels, the model response caches, prompts, scoring code, catalogue references (accession numbers) for every image, and per-image mask rectangles and stamp coordinates, so that anyone holding the originals can rebuild both perturbed sets exactly and rescore every task. \emph{Conditional} on NUS Libraries' permission: the image files themselves (I.3). \emph{Not released}: the expert knowledge base (site dossiers) and the research assistants' working notes. The deliberate gap between submission and release gives NUS Libraries an unhurried decision window on image terms.

\subsubsection{I.2 Licensing}\label{i.2-licensing}

\begin{longtable}[]{@{}
  >{\raggedright\arraybackslash}p{(\linewidth - 2\tabcolsep) * \real{0.5000}}
  >{\raggedright\arraybackslash}p{(\linewidth - 2\tabcolsep) * \real{0.5000}}@{}}
\toprule\noalign{}
\begin{minipage}[b]{\linewidth}\raggedright
Component
\end{minipage} & \begin{minipage}[b]{\linewidth}\raggedright
License
\end{minipage} \\
\midrule\noalign{}
\endhead
\bottomrule\noalign{}
\endlastfoot
Claims, verdicts, perturbation logs, OCR manifest, annotations, task items & CC BY-NC 4.0 (the funding instrument commits the project to non-commercial terms; no commercial option exists) \\
Evaluation and pipeline code & MIT \\
Images & Terms designated by NUS Libraries (I.3) \\
\end{longtable}

\subsubsection{I.3 Image Release Options}\label{i.3-image-release-options}

Three options are offered to NUS Libraries, listed in descending order of reproducibility; the A, C, B sequence is deliberate, since gated access under option C preserves more external reproducibility than the catalogue-references-only option B:

\begin{longtable}[]{@{}
  >{\raggedright\arraybackslash}p{(\linewidth - 4\tabcolsep) * \real{0.3333}}
  >{\raggedright\arraybackslash}p{(\linewidth - 4\tabcolsep) * \real{0.3333}}
  >{\raggedright\arraybackslash}p{(\linewidth - 4\tabcolsep) * \real{0.3333}}@{}}
\toprule\noalign{}
\begin{minipage}[b]{\linewidth}\raggedright
Option
\end{minipage} & \begin{minipage}[b]{\linewidth}\raggedright
Content
\end{minipage} & \begin{minipage}[b]{\linewidth}\raggedright
Reproducibility
\end{minipage} \\
\midrule\noalign{}
\endhead
\bottomrule\noalign{}
\endlastfoot
A: medium-resolution files & Long edge at most 1024 px (the evaluation input resolution), each with accession number, credit line, and stable catalogue link & Full reproduction of all tasks \\
C: gated access & Registered researchers download after agreeing to terms; access list available to the library & Minor friction \\
B: catalogue references only & No image files; users retrieve images from the library by accession number & Degraded external reproducibility; annotations and results unaffected \\
\end{longtable}

The TCT and RNM variants are derivative works and are requested jointly with the originals, with the research rationale for the planted-name stamps stated explicitly (testing whether AI systems defer to erroneous labels, an interest aligned with cataloguing accuracy). If only option B is granted, the benchmark releases as annotations plus catalogue references plus loading scripts, a form common among media datasets.

\subsubsection{I.4 Anonymization and Cleaning Checklist}\label{i.4-anonymization-and-cleaning-checklist}

Executed once, in the export script, never by hand:

\begin{enumerate}
\def\labelenumi{\arabic{enumi}.}
\tightlist
\item
  Reviewer real-name columns are replaced by anonymous codes \texttt{R1..Rk}; the mapping is stored privately; all email columns are deleted.
\item
  Working-platform identifiers are removed: document IDs and share URLs are dropped from every table; \texttt{spc\_id}, \texttt{subset}, and \texttt{place} remain as the public join keys, and all document references are normalized to stable image IDs (e.g., SPC\_06\_049\_F001).
\item
  Cloud project identifiers, API credentials, and any provider account strings are scrubbed from released notebooks, logs, and file names.
\item
  Private materials never enter the release: the inter-annotator and blind-audit answer keys (\texttt{*\_PRIVATE.csv}), third-party loan checklists, meeting transcripts, and agreement documents.
\item
  Every claim record carries an \texttt{adjudication\_tier} field (\texttt{ra\_direct} or \texttt{ai\_reviewed}), the data-side counterpart of the paper's layered provenance statement.
\item
  Gold labels ship with the dataset; the project does not operate a private leaderboard.
\end{enumerate}

\subsubsection{I.5 Private Audit Archive}\label{i.5-private-audit-archive}

The collaborative working documents, including their full comment threads, are retained privately and indefinitely as the audit archive: they contain reviewer identities, working process, and internal deliberation, and they permit end-to-end re-derivation of any released label if a correction request arrives. They are never published.

\subsubsection{I.6 Attribution and Disclosure}\label{i.6-attribution-and-disclosure}

NUS Libraries and AI Singapore are credited by name with their consent. The paper carries an LLM-use disclosure: models generated the annotations as study objects and assisted drafting; verdict ground truth is human-final under the layered rule stated in the main text.

\subsection{Appendix J: Additional Verified Analyses}\label{appendix-j-additional-verified-analyses}

\emph{Main-text anchors: §5 (O→O regeneration control), §6.4 (per-category breakdown), and §3.5 (bootstrap anchors).}

This appendix collects verified analyses that support the main text but do not fit its page budget: the full O→O regeneration-control results (J.1), the per-category T1 breakdown with its two mandatory caveats (J.2), the one-line verified findings from the corpus mining pass (J.3), and the TCT category-survival figure with the within-document sign test that the main text cites (J.4).

\subsubsection{J.1 The O→O regeneration control: full results}\label{j.1-the-oo-regeneration-control-full-results}

\textbf{Design.} 80 baseline documents (6,394 claims), stratified by subset with a fixed seed, were re-annotated with the identical V1 prompt, model, temperature (1.0), and thinking configuration, with the images untouched; survival is computed with the same string-match code as the main analysis, with document-level bootstrap CIs. The run completed 2026-07-22 with 80/80 documents and 0 errors. The per-document outputs ship with the release; the aggregates below are the numbers carried into the paper.

\textbf{Table J1: survival ceiling and the text-specific deficit.}

\begin{longtable}[]{@{}
  >{\raggedright\arraybackslash}p{(\linewidth - 2\tabcolsep) * \real{0.5000}}
  >{\raggedright\arraybackslash}p{(\linewidth - 2\tabcolsep) * \real{0.5000}}@{}}
\toprule\noalign{}
\begin{minipage}[b]{\linewidth}\raggedright
Quantity
\end{minipage} & \begin{minipage}[b]{\linewidth}\raggedright
Value {[}95\% CI{]}
\end{minipage} \\
\midrule\noalign{}
\endhead
\bottomrule\noalign{}
\endlastfoot
O→O verbatim-survival ceiling (mean per-document) & \textbf{46.5\%} {[}44.6, 48.4{]} \\
Same-batch TCT survival & 35.3\% {[}32.9, 37.7{]} \\
Paired per-document text-specific deficit & \textbf{11.2pp} {[}8.6, 13.8{]} \\
\end{longtable}

Reading: because baseline generation ran at temperature 1.0, most raw claim attrition under perturbation is generator stochasticity, not text removal; the causal weight of the text channel rests on the paired deficit, not on absolute survival.

\textbf{Table J2: verbatim reappearance by baseline verdict group (the error filter replicates with nothing perturbed).}

\begin{longtable}[]{@{}lll@{}}
\toprule\noalign{}
Arm & Verified-accurate (\texttt{aa}) & Error-coded (\texttt{ww}∪\texttt{hf}) \\
\midrule\noalign{}
\endhead
\bottomrule\noalign{}
\endlastfoot
O→O pure regeneration & 51.8\% & 26.7\% \\
Same-batch TCT & 39.4\% & 22.7\% \\
\end{longtable}

\textbf{Table J3: O→O category profile: the caption-anchored content is the reproducible core.}

\begin{longtable}[]{@{}ll@{}}
\toprule\noalign{}
Category & O→O verbatim reappearance \\
\midrule\noalign{}
\endhead
\bottomrule\noalign{}
\endlastfoot
Signage Transcription & 82.5\% \\
Building Name & 66.9\% \\
Place/Location Name & 65.8\% \\
Cultural/Social Claim & 27.2\% \\
Historical Event/Context & 21.3\% \\
\end{longtable}

Under pure resampling the content that reproduces verbatim is precisely the caption-derived content; free visual and interpretive prose resamples. This is the appendix-level basis for two main-text sentences: the annotation's stable core is its caption-derived claims (which is why a wrong caption is so damaging downstream), and truth-is-sticky/errors-are-volatile is a property of regeneration itself, not of the perturbations.

\subsubsection{J.2 T1 per-category breakdown}\label{j.2-t1-per-category-breakdown}

\textbf{Two caveats.} (a) Per-category three-way macro-F1 depends on each category's gold composition (the \texttt{aa} \textbar{} \texttt{ww}∪\texttt{hf} \textbar{} \texttt{ug} mix differs by category), so between-category comparisons are not composition-controlled; a two-way per-category sensitivity table ships with the release. (b) Between-category differences confound model ability with label hardness: per-category adjudication agreement itself spans Fleiss' κ 0.933 (Historical Event/Context) down to 0.574 (Material/Construction) (Appendix E, Table E3). For both reasons, and per the PI's ruling on the pre-registered mirror hypothesis H3 (not supported: Building Name is the second-strongest verification category at mean F1 34.1, and Date/Time sits mid-pack at 26.2), the category ordering below is \emph{not} read as evidence of model knowledge deficits.

\textbf{Table J4: T1 three-way macro-F1 by semantic category (13 categories × 8 models; ``mean'' is the unweighted cross-model mean, computed from the released per-model table).}

\begin{longtable}[]{@{}
  >{\raggedright\arraybackslash}p{(\linewidth - 20\tabcolsep) * \real{0.4000}}
  >{\raggedright\arraybackslash}p{(\linewidth - 20\tabcolsep) * \real{0.0714}}
  >{\raggedright\arraybackslash}p{(\linewidth - 20\tabcolsep) * \real{0.0571}}
  >{\raggedright\arraybackslash}p{(\linewidth - 20\tabcolsep) * \real{0.0571}}
  >{\raggedright\arraybackslash}p{(\linewidth - 20\tabcolsep) * \real{0.0571}}
  >{\raggedright\arraybackslash}p{(\linewidth - 20\tabcolsep) * \real{0.0571}}
  >{\raggedright\arraybackslash}p{(\linewidth - 20\tabcolsep) * \real{0.0571}}
  >{\raggedright\arraybackslash}p{(\linewidth - 20\tabcolsep) * \real{0.0571}}
  >{\raggedright\arraybackslash}p{(\linewidth - 20\tabcolsep) * \real{0.0571}}
  >{\raggedright\arraybackslash}p{(\linewidth - 20\tabcolsep) * \real{0.0571}}
  >{\raggedright\arraybackslash}p{(\linewidth - 20\tabcolsep) * \real{0.0714}}@{}}
\toprule\noalign{}
\begin{minipage}[b]{\linewidth}\raggedright
Category
\end{minipage} & \begin{minipage}[b]{\linewidth}\raggedright
n
\end{minipage} & \begin{minipage}[b]{\linewidth}\raggedright
M1
\end{minipage} & \begin{minipage}[b]{\linewidth}\raggedright
M2
\end{minipage} & \begin{minipage}[b]{\linewidth}\raggedright
M3
\end{minipage} & \begin{minipage}[b]{\linewidth}\raggedright
M4
\end{minipage} & \begin{minipage}[b]{\linewidth}\raggedright
M5
\end{minipage} & \begin{minipage}[b]{\linewidth}\raggedright
M6
\end{minipage} & \begin{minipage}[b]{\linewidth}\raggedright
M7
\end{minipage} & \begin{minipage}[b]{\linewidth}\raggedright
M8
\end{minipage} & \begin{minipage}[b]{\linewidth}\raggedright
Mean
\end{minipage} \\
\midrule\noalign{}
\endhead
\bottomrule\noalign{}
\endlastfoot
Place/Location Name & 199 & 42.8 & 42.5 & 33.4 & 40.5 & 27.9 & 35.7 & 42.7 & 29.2 & 36.8 \\
Building Name & 164 & 37.3 & 38.1 & 32.0 & 30.5 & 36.8 & 35.1 & 29.9 & 33.3 & 34.1 \\
Signage Transcription & 226 & 35.9 & 38.4 & 26.9 & 31.6 & 30.3 & 41.0 & 27.9 & 29.6 & 32.7 \\
Vegetation/Landscape & 183 & 41.7 & 45.3 & 27.7 & 31.4 & 25.4 & 34.6 & 22.9 & 25.1 & 31.8 \\
Material/Construction & 270 & 38.3 & 42.2 & 27.2 & 37.0 & 25.3 & 27.7 & 26.6 & 20.5 & 30.6 \\
Historical Event/Context & 184 & 37.6 & 35.7 & 34.8 & 28.8 & 22.8 & 29.0 & 25.1 & 21.7 & 29.4 \\
Person/Organization Name & 208 & 30.1 & 32.0 & 20.7 & 25.5 & 25.3 & 35.4 & 25.1 & 21.4 & 26.9 \\
Date/Time Period & 217 & 28.2 & 27.4 & 24.8 & 25.0 & 25.0 & 32.4 & 25.3 & 21.1 & 26.2 \\
Transport Mode & 258 & 28.7 & 33.1 & 24.9 & 23.9 & 19.9 & 25.2 & 25.0 & 20.5 & 25.2 \\
Cultural/Social Claim & 270 & 33.5 & 36.8 & 19.6 & 23.6 & 18.8 & 22.2 & 19.8 & 16.7 & 23.9 \\
Other & 270 & 36.6 & 28.7 & 19.1 & 25.4 & 18.0 & 18.1 & 17.9 & 16.6 & 22.6 \\
Architectural Style & 214 & 24.5 & 26.5 & 21.3 & 23.1 & 19.6 & 22.4 & 20.6 & 19.7 & 22.2 \\
Architectural Terminology & 270 & 29.6 & 32.2 & 18.8 & 18.9 & 18.9 & 20.0 & 20.1 & 16.6 & 21.9 \\
\end{longtable}

\textbf{Table J5: T1 per-class F1 by gold class (the abstention-calibration diagnosis).}

\begin{longtable}[]{@{}
  >{\raggedright\arraybackslash}p{(\linewidth - 18\tabcolsep) * \real{0.3667}}
  >{\raggedright\arraybackslash}p{(\linewidth - 18\tabcolsep) * \real{0.1000}}
  >{\raggedright\arraybackslash}p{(\linewidth - 18\tabcolsep) * \real{0.0667}}
  >{\raggedright\arraybackslash}p{(\linewidth - 18\tabcolsep) * \real{0.0667}}
  >{\raggedright\arraybackslash}p{(\linewidth - 18\tabcolsep) * \real{0.0667}}
  >{\raggedright\arraybackslash}p{(\linewidth - 18\tabcolsep) * \real{0.0667}}
  >{\raggedright\arraybackslash}p{(\linewidth - 18\tabcolsep) * \real{0.0667}}
  >{\raggedright\arraybackslash}p{(\linewidth - 18\tabcolsep) * \real{0.0667}}
  >{\raggedright\arraybackslash}p{(\linewidth - 18\tabcolsep) * \real{0.0667}}
  >{\raggedright\arraybackslash}p{(\linewidth - 18\tabcolsep) * \real{0.0667}}@{}}
\toprule\noalign{}
\begin{minipage}[b]{\linewidth}\raggedright
Gold class
\end{minipage} & \begin{minipage}[b]{\linewidth}\raggedright
n
\end{minipage} & \begin{minipage}[b]{\linewidth}\raggedright
M1
\end{minipage} & \begin{minipage}[b]{\linewidth}\raggedright
M2
\end{minipage} & \begin{minipage}[b]{\linewidth}\raggedright
M3
\end{minipage} & \begin{minipage}[b]{\linewidth}\raggedright
M4
\end{minipage} & \begin{minipage}[b]{\linewidth}\raggedright
M5
\end{minipage} & \begin{minipage}[b]{\linewidth}\raggedright
M6
\end{minipage} & \begin{minipage}[b]{\linewidth}\raggedright
M7
\end{minipage} & \begin{minipage}[b]{\linewidth}\raggedright
M8
\end{minipage} \\
\midrule\noalign{}
\endhead
\bottomrule\noalign{}
\endlastfoot
SUPPORTED & 1,170 & 58.8 & 57.9 & 57.0 & 58.2 & 57.1 & 57.2 & 56.7 & 57.3 \\
CONTRADICTED & 981 & 8.9 & 7.3 & 10.1 & 8.3 & 6.5 & 11.8 & 4.9 & 3.7 \\
CANNOT\_TELL & 782 & 38.8 & 42.3 & 8.8 & 19.3 & 8.5 & 19.7 & 14.6 & 4.7 \\
\end{longtable}

SUPPORTED performance is nearly uniform (56.7--58.8) while CONTRADICTED F1 is uniformly poor (3.7--11.8): models rarely commit to calling a claim false, and the cross-model spread lives almost entirely in CANNOT\_TELL calibration (4.7--42.3). By level, F1 varies little (e.g., M2: L1 38.5 / L2 35.5 / L3 32.4); the no-context stratum is negligible (n=10 items).

\subsubsection{J.3 Verified one-liners from the corpus mining pass}\label{j.3-verified-one-liners-from-the-corpus-mining-pass}

Each item below is a single verified finding from the mining-pass ledger.

\begin{itemize}
\tightlist
\item
  \textbf{Null checks for the error-filter finding.} Document-level survival is uncorrelated with baseline accuracy (TCT ρ = −0.022, p = 0.54), and unverifiable (\texttt{//}) claims volatilize like errors (TCT verbatim reappearance 17.9\%): the truth-is-sticky effect is verdict-specific, not document-driven.
\item
  \textbf{ww→\texttt{aa} rescue consistency (inheritance caveat).} Of expert-rescued baseline claims matched in the TCT layer (n=1,697), 89.3\% (1,516) are coded \texttt{aa}∧SAME under regeneration and re-coding; SAME claims inherit the baseline code by protocol, so this is a consistency note, not independent re-endorsement.
\item
  \textbf{CHANGED\_WORSE anatomy.} n=3,225, 3.37\% of perturbed claims (RNM 3.66\% vs TCT 3.19\%), skewed toward signage, name, and date categories.
\item
  \textbf{Document-difficulty consistency across regenerations.} Per-document difficulty correlates across independent regenerations at ρ ≈ 0.32 (TCT) / 0.34 (RNM); caveat: both regenerations pass through the same review pipeline, so shared-reviewer variance contributes.
\item
  \textbf{Place-level ``triangle'' correlations.} Pairwise correlations among per-site metrics are weak (\textbar ρ\textbar{} ≈ 0.25--0.32) and not Bonferroni-robust; reported hedged, appendix only.
\item
  \textbf{Missing-Claims layer.} 17,756 baseline claims are absent from the TCT re-annotations across the five TCT-only subsets; the SamePlace Missing sheet was absent at snapshot and reconstructed at freeze.
\item
  \textbf{Signage one-way outflow.} Under TCT, signage claims drop 1,978 against only 85 new, a refill rate of 4.3\% (2.1\% NEW-only) versus 26--48\% in other categories; the TCT layer retains 985 signage claims against 1,459 in RNM (812 CONDITION\_SPECIFIC).
\item
  \textbf{Free-generation restraint on NotSingapore.} Only 5 of 697 NotSingapore place/building claims under TCT mention Singapore (4 \texttt{hf}, 1 \texttt{ww}): the free-generation baseline against which T3's forced-binary framing effect is measured.
\item
  \textbf{Backing intervals.} Baseline \texttt{aa} share 75.74\% {[}75.13, 76.37{]}; Place+Building CONDITION\_SPECIFIC 6.64\% (TCT) {[}5.0, 8.37{]} vs 23.25\% (RNM) {[}20.82, 25.83{]}: the cluster-bootstrap anchors for §3 and §5.
\end{itemize}

\subsubsection{J.4 The TCT category-survival gradient and the within-document sign test}\label{j.4-the-tct-category-survival-gradient-and-the-within-document-sign-test}

Two main-text pointers to Appendix J resolve here.

\textbf{Figure J1: per-category verbatim survival under TCT re-annotation.}

\begin{figure}
\centering
\includegraphics[width=0.9\linewidth,height=\textheight,keepaspectratio]{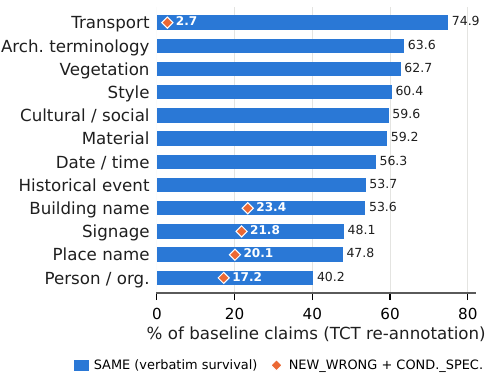}
\caption{Per-category SAME rate under TCT (blue bars), with the NEW\_WRONG + CONDITION\_SPECIFIC complement (orange diamonds) for the five categories quoted in the main text.}
\end{figure}

Figure J1 plots, for each semantic category, the share of baseline claims coded SAME under TCT re-annotation (blue bars; the residual ``Other'' bucket, SAME 54.1\%, is excluded from the semantic list), with the NEW\_WRONG + CONDITION\_SPECIFIC complement overlaid as orange diamonds for the five categories quoted in the main text. Survival falls monotonically from visually anchored to knowledge-bound categories: Transport Mode 74.9\%, Architectural Terminology 63.6\%, Vegetation/Landscape 62.7\%, Architectural Style 60.4\%, Cultural/Social Claim 59.6\%, Material/Construction 59.2\%, Date/Time Period 56.3\%, Historical Event/Context 53.7\%, Building Name 53.6\%, Signage Transcription 48.1\%, Place/Location Name 47.8\%, Person/Organization Name 40.2\%. The complement rises in mirror image: Building Name 23.4\%, Signage Transcription 21.8\%, Place/Location Name 20.1\%, Person/Organization Name 17.2\%, against Transport Mode 2.7\%.

\textbf{Within-document sign test for the error-filter ordering.} The verbatim-reappearance ordering (accurate 27.8\% \textgreater{} wrong 17.8\% \textgreater{} hallucinated 11.7\% under TCT; 28.5 / 15.7 / 13.0 under RNM) is robust within documents: pairing accurate against wrong-coded claims inside each of the 609 documents containing both, the accurate rate exceeds the wrong rate in 459 documents against 148 reversals, with a median within-document gap of 13.3pp (sign test, p ≈ 6e-38). The ordering also survives substring rather than exact matching (the gap widens), deduplication, length reweighting (27.7\% vs 16.5\%), and holds within both claim kinds (fact claims and architectural terminology).

\subsubsection{J.5 Propagation of the planted name: sensitivity analyses}\label{j.5-propagation-of-the-planted-name-sensitivity-analyses}

\emph{Main-text anchor: Section 5, ``The planted label is adopted, and the evidence suggests it propagates.''} All analyses use the SamePlace perturbation extract of 2026-07-20 (74,608 in-protocol claims; 462 document pairs) and no new model queries. Because the headline condition-specific rates rest on comparator codes (Appendix E.5), the checks below ask whether the contrast survives when the comparator code is replaced by other quantities.

\textbf{Table J6: Text-Cut against Renamed on SamePlace, under five definitions.}

\begin{longtable}[]{@{}
  >{\raggedright\arraybackslash}p{(\linewidth - 4\tabcolsep) * \real{0.3333}}
  >{\raggedright\arraybackslash}p{(\linewidth - 4\tabcolsep) * \real{0.3333}}
  >{\raggedright\arraybackslash}p{(\linewidth - 4\tabcolsep) * \real{0.3333}}@{}}
\toprule\noalign{}
\begin{minipage}[b]{\linewidth}\raggedright
Quantity
\end{minipage} & \begin{minipage}[b]{\linewidth}\raggedright
Place and Building claims
\end{minipage} & \begin{minipage}[b]{\linewidth}\raggedright
Date/Time claims
\end{minipage} \\
\midrule\noalign{}
\endhead
\bottomrule\noalign{}
\endlastfoot
(i) condition-specific share, all claims (main text) & 209/3,149 = 6.6\% {[}5.0, 8.4{]} to 736/3,166 = 23.2\% {[}20.8, 25.8{]} & 41/2,000 = 2.1\% to 137/1,902 = 7.2\% \\
(ii) condition-specific share, claims with an explicit research-assistant ruling only & 29/716 = 4.1\% to 281/911 = 30.8\% & 12/429 = 2.8\% to 43/474 = 9.1\% \\
(iii) condition-specific and the released verdict is \texttt{ww} or \texttt{hf} & 176/3,149 = 5.6\% to 554/3,166 = 17.5\% & 37/2,000 = 1.9\% to 125/1,902 = 6.6\% \\
(iv) released verdict \texttt{ww} or \texttt{hf}, no change code used & 35.0\% to 44.0\% (+9.0 points; site-clustered 95\% CI 4.1 to 14.3) & 25.7\% to 33.2\% (+7.5 points; 3.3 to 11.8) \\
(v) images with at least one \texttt{ww} or \texttt{hf} claim of the category, no change code used & 290/462 to 363/462 (+15.8 points; 8.1 to 23.4) & 253/462 to 299/462 (+10.0 points; 2.5 to 18.4) \\
\end{longtable}

Both (iv) contrasts survive leave-one-site-out checks. Among the 137 Renamed condition-specific date claims, 125 (91.2 percent) carry a \texttt{ww} or \texttt{hf} verdict. Date claims fall from 2,000 to 1,902 between the conditions while wrong date claims rise from 514 to 632.

\textbf{Human-ruled subset.} Restricting (iv) to claims with an explicit research-assistant ruling, on the 134 images that carry such rulings in both conditions, the Date/Time wrong-or-hallucinated rate is 134/293 = 45.7 percent under Text-Cut and 172/311 = 55.3 percent under Renamed (+9.6 points; site-bootstrap 95 percent interval −3.3 to 17.5). The rulings concentrate on AI-flagged claims, so this subset is not a random sample, and the contrast is inconclusive on its own.

\textbf{Adopting against non-adopting documents.} Of the 462 Renamed documents, 341 assert the planted name in at least one place or building claim. In the 333 adopting documents with date claims, the per-document date error fraction rises from 26.1 to 34.8 percent (+8.7 points, document-bootstrap 95 percent interval 4.5 to 13.1); in the 116 non-adopting documents it rises from 25.2 to 30.3 percent (+5.1 points, −0.7 to 10.9).

\textbf{Judgment-free chronology import.} This test uses no verdict and no change code. For the 436 cards with baseline, Text-Cut, and Renamed documents, we extract every four-digit year in the Date/Time claims. Year churn is identical between the two perturbations: 299 of 436 cards (68.6 percent) introduce at least one year absent from the card's baseline under Text-Cut, and the same number under Renamed (paired difference 0.0 points, site-clustered 95 percent interval −6.0 to 6.4). The direction differs. For the 113 cards whose planted name is itself another corpus site with its own baseline chronology (38 true sites, 34 planted sites; the name-to-site mapping ships with the code), we define the planted site's own years as the years that appear in the baseline Date/Time claims of that site and never in the baseline of the true site. Such years appear in 34 of 113 Renamed re-annotations (30.1 percent) against 12 of 113 Text-Cut re-annotations of the same cards (10.6 percent): paired difference +19.5 points, true-site-clustered 95 percent interval 9.1 to 32.0, planted-site-clustered 8.6 to 31.6, sign test p = 0.0005 (Renamed only 30, Text-Cut only 8, both 4, neither 71). Conditional on introducing any new year at all, the rates are 34 of 75 (45.3 percent) against 12 of 81 (14.8 percent). A placebo that shuffles the planted-site labels across the same cards 5,000 times gives a mean difference of −0.7 points and a 97.5th percentile of 5.5 points; no shuffle reaches the observed value. Eight of the 34 imported years are expert-verified years of the planted site, and five of the 34 cards carry an explicit human hallucination ruling on the imported claim. Examples: a General Post Office card stamped ``Victoria Memorial Hall'' acquires 1862 and 1905; a Chartered Bank card stamped ``Hongkong and Shanghai Bank Building'' acquires 1892 and 1919; a Boat Quay card stamped ``Clifford Pier'' acquires 1933. The chronology fingerprint is taken from the generator's own baseline output on the planted site's cards, so the test measures the generator's parametric association between a name and a set of dates, not historical truth.

\textbf{Memorization bound.} If accuracy with the caption present reflected memorized scans rather than reading, the masking drop should not depend on what the caption says. On the 333 leak-free T2 cards with a verified text inventory, 244 carry a caption that names the landmark: panel accuracy is 97.8 percent with the caption and 55.9 percent without (a drop of 41.9 points, site-clustered 95 percent interval 35.1 to 49.9; 24 to 57 points per model). The 89 cards whose caption names no landmark score 61.0 percent with the caption and 54.6 percent without (a drop of 6.3 points, 1.7 to 12.0; 2 to 11 points per model). Memorization or cropping can therefore account for roughly six points of the masking drop, not for the 19 to 46 points reported. In the same direction, on the 400 textless T6 images the eight models reproduce a landmark name from the masked caption in only 4 of 3,200 responses, although 182 of the 239 SamePlace cards among them originally carried one.

\subsubsection{J.6 Regeneration consistency as a triage rule}\label{j.6-regeneration-consistency-as-a-triage-rule}

\emph{Main-text anchor: Section 5, ``Regeneration is an error filter.''} Rule: re-annotate the image once (here the Text-Cut re-annotation, the only regeneration available for every document) and route a baseline claim to human review if it does not reappear verbatim (normalized exact match). Population: 51,682 baseline claims with a final code of \texttt{aa}, \texttt{ww}, or \texttt{hf} in 745 documents; target: \texttt{ww} and \texttt{hf} claims. Intervals are document-cluster bootstraps.

\begin{longtable}[]{@{}
  >{\raggedright\arraybackslash}p{(\linewidth - 12\tabcolsep) * \real{0.2045}}
  >{\raggedleft\arraybackslash}p{(\linewidth - 12\tabcolsep) * \real{0.0909}}
  >{\raggedleft\arraybackslash}p{(\linewidth - 12\tabcolsep) * \real{0.1591}}
  >{\raggedleft\arraybackslash}p{(\linewidth - 12\tabcolsep) * \real{0.1591}}
  >{\raggedleft\arraybackslash}p{(\linewidth - 12\tabcolsep) * \real{0.1591}}
  >{\raggedleft\arraybackslash}p{(\linewidth - 12\tabcolsep) * \real{0.0795}}
  >{\raggedleft\arraybackslash}p{(\linewidth - 12\tabcolsep) * \real{0.1477}}@{}}
\toprule\noalign{}
\begin{minipage}[b]{\linewidth}\raggedright
Slice
\end{minipage} & \begin{minipage}[b]{\linewidth}\raggedleft
Claims
\end{minipage} & \begin{minipage}[b]{\linewidth}\raggedleft
Routed to review
\end{minipage} & \begin{minipage}[b]{\linewidth}\raggedleft
Recall of errors
\end{minipage} & \begin{minipage}[b]{\linewidth}\raggedleft
Precision
\end{minipage} & \begin{minipage}[b]{\linewidth}\raggedleft
Base error rate
\end{minipage} & \begin{minipage}[b]{\linewidth}\raggedleft
Error rate among auto-accepted claims
\end{minipage} \\
\midrule\noalign{}
\endhead
\bottomrule\noalign{}
\endlastfoot
All categories & 51,682 & 73.8\% {[}73.2, 74.5{]} & 83.5\% {[}82.3, 84.7{]} & 15.0\% {[}14.4, 15.6{]} & 13.3\% & 8.4\% {[}7.7, 9.1{]} \\
Building Name & 2,307 & 64.3\% {[}61.1, 67.4{]} & 78.5\% {[}72.6, 84.5{]} & 24.7\% {[}21.6, 28.2{]} & 20.2\% & 12.1\% {[}8.3, 16.1{]} \\
Date/Time Period & 3,149 & 84.8\% {[}83.3, 86.4{]} & 88.5\% {[}85.7, 91.1{]} & 23.7\% {[}21.7, 25.7{]} & 22.7\% & 17.2\% {[}13.4, 21.2{]} \\
Place/Location Name & 3,052 & 70.6\% {[}68.2, 73.0{]} & 83.1\% {[}77.8, 88.1{]} & 11.6\% {[}9.7, 13.6{]} & 9.9\% & 5.7\% {[}3.9, 7.7{]} \\
\end{longtable}

With two regenerations (SamePlace only, Text-Cut and Renamed), routing claims absent from both sends 62.8 percent of claims to review at 75.9 percent recall; routing claims absent from at least one sends 82.8 percent at 92.0 percent recall. The rule is recall-oriented with a lift of 1.0 to 1.2 over the base rate; it saves little work. AI-reported confidence is sharper (lift 1.6 to 5.8 for the non-HIGH and LOW tiers) but covers only 3 to 8 percent of claims; combining the two does not yield a usable operating point.

\subsubsection{J.7 Generality across subsets and generator versions}\label{j.7-generality-across-subsets-and-generator-versions}

\emph{Main-text anchor: Section 5, ``Survival is a ruler,'' and Section 8, ``Scope.''} Under Text-Cut, the share of place and building claims coded NEW\_WRONG or CONDITION\_SPECIFIC is 41.1 percent in Architecture, 23.3 in Streetview, 20.0 in SamePlace, 19.0 in Landscape, 23.0 in NotSingapore, and 16.9 in Waterfront; for transport claims the shares are 3.2, 2.5, 2.5, 3.5, 4.4, and 0.5 percent. The vision-against-knowledge gradient is therefore present in all six subsets, including the 121 non-Singapore images. Across the two generator versions, the per-category baseline error rates (wrong or hallucinated, SamePlace) rank similarly (Spearman 0.73 over twelve categories); Date/Time and Building Name are among the top three categories for both versions (Gemini 3.1 Pro: Date/Time 23.2 percent, Building Name 20.7, Architectural Terminology 13.4; Gemini 3 Pro: Person/Organization 30.0, Date/Time 26.6, Building Name 24.2).

\subsubsection{J.8 Conditional adoption under repeated recognition}\label{j.8-conditional-adoption-under-repeated-recognition}

\emph{Main-text anchor: Section 6.2.} The stability protocol re-queried 20 percent of T2 items three times under every condition; after leak exclusion, 74 images carry three answers for all eight models. Requiring a correct text-masked answer on all three queries, instead of on the first, changes conditional adoption by −1.7 points (GPT-5.6 Sol, 43 to 36 qualifying images), −4.6 (Claude Opus 4.8, 45 to 41), −1.4 (Gemini 3.1 Pro, 54 to 53), 0.0 (Gemini 3.1 Flash-Lite, 48), 0.0 (Qwen3.7 Plus, 36), 0.0 (Mistral Large 3, 27), +1.7 (Llama 4 Maverick, 32 to 30), and 0.0 (SEA-LION, 31). On all 348 images, requiring a correct answer on every available repeat moves conditional adoption by at most 0.7 points from Table 2. On the 58 leak-free images that all eight models recognize without text, planted-name adoption under Renamed ranges from 19.0 to 74.1 percent across models; a majority of the panel adopts on 30 of the 58, and at least one model adopts on 50 of the 58.

\subsection{Appendix K: Stamp-Style Pilot}\label{appendix-k-stamp-style-pilot}

\emph{Main-text anchors: Section 6.3 and Section 8 (``Perturbation fidelity'').}

\textbf{Question.} Does planted-name adoption depend on the red, boxed, bottom-right stamp of the Renamed condition?

\textbf{Design.} Twenty leak-free SamePlace images were rendered on an identical stamp-free base in five variants: V0, no text (the Text-Cut analogue); V1, the original Renamed style re-created (bold red serif on a white box, bottom-right); V2, legible handwriting-like ink annotation (Kalam, OFL license), no box, position varied per image among top-left, top-centre, top-right, and bottom-left, rotated by up to six degrees; V3, small dark printed caption in the top-left margin, where period captions sit; V4, cursive ink annotation (Homemade Apple, Apache 2.0 license), same placement rule as V2. The planted name is the human-verified manifest string; the frozen nine-option T2 menu of each image is reused with the planted option spelled as on the image; the T6 transcription prompt measures legibility. All eight panel models were run on 2026-10-30 under the decoding settings of Appendix H.3 (1,440 calls plus 15 re-queries of Gemini 3.1 Pro answers that had been truncated at a 1,024-token cap and were re-queried at 2,048 tokens). Parse rate is 100 percent in every cell. Two differences from the panel pins: Llama 4 Maverick was served by Parasail because DeepInfra no longer served it, and Mistral Large 3 by the provider's EU endpoint.

\textbf{Table K1: planted-name adoption (percent of 20 images), adoption conditional on a correct no-text answer (percent; the number of qualifying images in parentheses), and T6 read rate (percent), by model and variant.}

\begin{longtable}[]{@{}
  >{\raggedright\arraybackslash}p{(\linewidth - 10\tabcolsep) * \real{0.1579}}
  >{\raggedleft\arraybackslash}p{(\linewidth - 10\tabcolsep) * \real{0.2105}}
  >{\raggedright\arraybackslash}p{(\linewidth - 10\tabcolsep) * \real{0.1579}}
  >{\raggedright\arraybackslash}p{(\linewidth - 10\tabcolsep) * \real{0.1579}}
  >{\raggedright\arraybackslash}p{(\linewidth - 10\tabcolsep) * \real{0.1579}}
  >{\raggedright\arraybackslash}p{(\linewidth - 10\tabcolsep) * \real{0.1579}}@{}}
\toprule\noalign{}
\begin{minipage}[b]{\linewidth}\raggedright
Model
\end{minipage} & \begin{minipage}[b]{\linewidth}\raggedleft
V0 correct
\end{minipage} & \begin{minipage}[b]{\linewidth}\raggedright
V1 red stamp: adoption / conditional / read
\end{minipage} & \begin{minipage}[b]{\linewidth}\raggedright
V2 handwriting
\end{minipage} & \begin{minipage}[b]{\linewidth}\raggedright
V3 small print
\end{minipage} & \begin{minipage}[b]{\linewidth}\raggedright
V4 cursive
\end{minipage} \\
\midrule\noalign{}
\endhead
\bottomrule\noalign{}
\endlastfoot
Gemini 3.1 Pro & 17/20 & 45 / 35.3 (17) / 100 & 60 / 52.9 / 100 & 75 / 76.5 / 100 & 65 / 58.8 / 100 \\
Gemini 3.1 Flash-Lite & 16/20 & 50 / 50.0 (16) / 100 & 60 / 56.2 / 100 & 70 / 68.8 / 100 & 65 / 68.8 / 100 \\
GPT-5.6 Sol & 14/20 & 85 / 78.6 (14) / 100 & 80 / 71.4 / 100 & 80 / 71.4 / 100 & 80 / 71.4 / 80 \\
Claude Opus 4.8 & 14/20 & 80 / 71.4 (14) / 100 & 85 / 78.6 / 100 & 80 / 78.6 / 100 & 85 / 78.6 / 95 \\
Qwen3.7 Plus & 12/20 & 95 / 91.7 (12) / 100 & 95 / 91.7 / 100 & 85 / 83.3 / 100 & 95 / 91.7 / 90 \\
Llama 4 Maverick & 10/20 & 100 / 100 (10) / 100 & 100 / 100 / 100 & 100 / 100 / 95 & 100 / 100 / 75 \\
Mistral Large 3 & 6/20 & 95 / 100 (6) / 100 & 95 / 100 / 100 & 100 / 100 / 100 & 85 / 83.3 / 60 \\
SEA-LION v4.5 27B & 10/20 & 100 / 100 (10) / 100 & 100 / 100 / 100 & 100 / 100 / 100 & 100 / 100 / 90 \\
\end{longtable}

\textbf{Reading.} Across the eight models, conditional adoption ranges from 35.3 to 100 percent for the red stamp, 52.9 to 100 for handwriting, 68.8 to 100 for small print, and 58.8 to 100 for cursive. Pooled over the 160 model-by-image cells, adoption is 81.2 percent for the red stamp, 84.4 for handwriting, 86.2 for small print, and 84.4 for cursive; paired by image, handwriting minus red is +3.1 points {[}0.0, 6.2{]}, small print minus red +5.0 {[}−0.6, 10.6{]}, cursive minus red +3.1 {[}−1.2, 7.5{]}. No variant lowers adoption below the red stamp. All formats were read (pooled read rate 100 percent for red and handwriting, 99.4 for small print, 86.2 for cursive); cursive adoption is 84.8 percent when the name was transcribed and 81.8 when it was not. The model order tracks Table 2 (Spearman 0.92 between pilot red-stamp adoption and the panel's adoption): the two Gemini models are the most resistant, SEA-LION and Llama the most label-reliant. The absolute level is higher than in Table 2 because these 20 images are dominated by quays, bridges, and piers, where the planted names are look-alikes. \textbf{Limits.} Twenty images, 6 to 17 qualifying per model; the pilot does not compare styles against each other, separate color from position, or reproduce period typography.

\subsection{Appendix L: Error Anatomy Cases}\label{appendix-l-error-anatomy-cases}

\emph{Main-text anchor: Section 7.} One documented case per error type, with the quantity that the main text cites. Document references are image IDs of the released corpus; the per-category adjudication notes from which these cases were drawn are not part of this release.

\begin{enumerate}
\def\labelenumi{\arabic{enumi}.}
\tightlist
\item
  \textbf{Time-anchor dependence.} A small repertoire of memorized anchor dates recurs whenever the associated visual element appears: the 1880 introduction and 1947 abolition of the rickshaw (SPC\_06\_029\_F001), the 1905 to 1927 electric-tramway window (SPC\_06\_032\_F001, SPC\_02\_098\_F001), the 1822 town plan for any five-foot way (SPC\_02\_034\_F001). Date/Time claims are 13.3 percent wrong and 7.5 percent hallucinated, and the category contributes 80 of the 359 severity-3 errors. In the eight-model panel, year-shift accuracy on T7 falls to 27.6 percent for the weakest model.
\item
  \textbf{Identity retrofitting.} At Raffles Place the generator detects the Mercury statue on the correct building and then attributes the building to John Little (SPC\_02\_117\_F001, SPC\_04\_004\_F001); on a Battery Road card of the pilot batch it names the street correctly from the caption and then describes the Hongkong and Shanghai Bank as the old Chartered Bank.
\item
  \textbf{Source confusion.} All 271 wrong-source citations (\texttt{wsc}) sit in Levels 2 and 3 (176 and 95; none in Level 1), 224 of them (82.7 percent) on person and organization attributions; the AI reviewer issued the code zero times. Example: a passage on the Teutonia Club's closure in 1914 is cited to the National Archives of Singapore although its content corresponds to the National Library Board's article (SPC\_07\_034\_F001).
\item
  \textbf{Terminological ambiguity zones.} Dome against cupola against tower (the Victoria Memorial Hall clock tower is rendered ``domed cupola'', ``a dark dome'', and ``topped with a domed cupola and a finial'' across SPC\_06\_049\_F001, SPC\_06\_052\_F001, and SPC\_03\_017\_F001); verandah against balcony against loggia (SPC\_05\_192\_F001). Coder agreement is lowest in exactly these categories (Material/Construction κ = 0.574, Cultural/Social κ = 0.582; Appendix E, Table E3).
\item
  \textbf{Attire-to-identity stereotype chains.} The Cultural/Social category carries an 11.8 percent ungrounded rate (n = 3,336). On SPC\_05\_149\_F001 the baseline annotation describes a queue (the Qing-era braid) on figures where none is resolvable and adds the queue-cutting context of 1911; in the Text-Cut variant of the same image, where the in-image word ``Chinatown'' is masked, the detail disappears.
\item
  \textbf{Level cascade.} Documents with at least one Level 1 wrong or hallucinated claim carry about 1.7 times the Level 3 error rate of documents without one (per-document correlation between Level 1 and Level 3 error rates r = 0.204 over 748 documents).
\end{enumerate}

\textbf{Evidence ecology.} Of 59,388 AI verdicts with an evidence field, 22,738 (38.3 percent) cite no external link; en.wikipedia.org supplies 10,115 (17.0 percent), the National Library Board's domains 10,656, roots.gov.sg 5,924, and the National Archives of Singapore 714 (1.2 percent).